\documentclass[10pt,twocolumn,letterpaper]{article}

\usepackage[pagenumbers]{cvpr}

\usepackage{cuted}
\usepackage{currfile}
\usepackage{caption}

\usepackage{times}
\usepackage{epsfig}
\usepackage{graphicx}
\usepackage{amsmath}
\usepackage{amssymb}
\usepackage{booktabs}
\usepackage{multirow}
\usepackage{comment}
\usepackage{xcolor}
\usepackage{array}
\usepackage{tikz}
\usepackage{xspace}
\usepackage[breakable,skins,listings]{tcolorbox}

\usepackage{titletoc}

\makeatletter
\AddToHook{cmd/appendix/before}{%
  \crefalias{chapter}{appendix}%
  \crefalias{section}{appendix}%
  \crefalias{subsection}{appendix}%
  \crefalias{subsubsection}{appendix}%
}
\makeatother

\newif\iftodonotes
\todonotestrue

\newif\ifshowcomments
\showcommentstrue

\ifshowcomments
    
  \iftodonotes
    \usepackage[textwidth=1.5cm]{todonotes}
    \newcommand{\WP}[1]{{\todo[color=cyan!40]{Weikun: #1}}}
    \newcommand{\AXC}[1]{{\todo[color=orange!40]{Angel: #1}}}
    \newcommand{\DI}[1]{{\todo[color=violet!40]{Denys: #1}}}
    \newcommand{\RF}[1]{{\todo[color=blue!40]{Rao: #1}}}

  \else
    \newcommand{\todo}[1]{{\color{red}#1}}
    \newcommand{\WP}[1]{{\color{cyan}[Weikun: #1]}}
    \newcommand{\AXC}[1]{{\color{orange}[Angel: #1]}}
    \newcommand{\DI}[1]{{\color{violet}[Denys: #1]}}
    \newcommand{\RF}[1]{{\color{blue}[Rao: #1]}}

  \fi
\else
    
    \newcommand{\DI}[1]{#1}
    \newcommand{\RF}[1]{#1}
    \newcommand{\WP}[1]{#1}
    \newcommand{\AXC}[1]{#1}

    \newcommand{\DI}[1]{}
    \newcommand{\RF}[1]{}
    \newcommand{\WP}[1]{}
    \newcommand{\AXC}[1]{}
    
    \newcommand{\todo}[1]{{\color{red}#1}}
\fi

\definecolor{stageRep}{HTML}{695F50}
\definecolor{stageGrasp}{HTML}{32588B} 
\definecolor{stageBody}{HTML}{894F1B}
\definecolor{stageData}{HTML}{505C73}
\definecolor{stageHand}{HTML}{3B7144}

\newcommand{\fade}{65}
\colorlet{stageRepSub}{stageRep!\fade}
\colorlet{stageGraspSub}{stageGrasp!\fade}
\colorlet{stageBodySub}{stageBody!\fade}
\colorlet{stageDataSub}{stageData!\fade}
\colorlet{stageHandSub}{stageHand!\fade}

\usepackage{microtype}

\newcommand{\mypara}[1]{\noindent\textbf{#1}}
\newcommand{\mysubpara}[1]{\noindent\textit{#1}}
\newcommand{\denselist}{\itemsep 0pt\parsep=0pt\partopsep 0pt}

\newcommand{\pipeline}{{FullDexArt}\xspace}
\newcommand{\pipelinebf}{\textbf{{FullDexArt}}\xspace}
\newcommand{\dataset}{{FullDexArt-Synth}\xspace}
\newcommand{\datasetbf}{{\textbf{FullDexArt-Synth}}\xspace}
\newcommand{\ourdatahours}{6.8\xspace}
\newcommand{\ourdatahoursarticulated}{3.4\xspace}
\newcommand{\ourdatatrajectories}{3950\xspace}
\newcommand{\ourdatainteractions}{3950\xspace}
\newcommand{\ourdataparts}{3369\xspace}
\newcommand{\ourdatarooms}{829\xspace}
\newcommand{\ourdataobjects}{2566\xspace}
\newcommand{\ourdatacategories}{36\xspace}

\usepackage{pifont}%
\newcommand{\cmark}{\textcolor{ForestGreen}{\ding{51}}}%
\newcommand{\xmark}{\textcolor{pink}{\ding{55}}}%

\DeclareMathOperator*{\argmax}{arg\,max}

\expandafter\def\expandafter\normalsize\expandafter{%
    \normalsize%
    \setlength\abovedisplayskip{2pt}%
    \setlength\belowdisplayskip{2pt}%
    \setlength\abovedisplayshortskip{-8pt}%
    \setlength\belowdisplayshortskip{2pt}%
}

\definecolor{cvprblue}{rgb}{0.21,0.49,0.74}
\usepackage[pagebackref,breaklinks,colorlinks,allcolors=cvprblue]{hyperref}

\def\confName{CVPR}
\def\confYear{2027}

\newcommand{\titleshift}{\vspace{-20pt}}
\title{\titleshift FullDexArt: Full-Body Dexterous Manipulation of Articulated Objects}

\author{
Denys Iliash$^1$ \quad Weikun Peng$^1$ \quad Qirui Wu$^1$ \quad Sicheng He$^2$ \quad Unnat Jain$^2$ \quad Rao Fu$^3$ \\
Manolis Savva$^1$ \quad Angel X. Chang$^{1,4}$ \\
$^1$Simon Fraser University \quad $^2$University of California, Irvine \quad $^3$University of California, Berkeley \\
$^4$Canada-CIFAR AI Chair, Amii \\
\href{https://3dlg-hcvc.github.io/fulldexart/}
{\tt\small 3dlg-hcvc.github.io/fulldexart/}
}

\begin{document}
\maketitle
\renewcommand{\titleshift}{}
\begin{strip}
\centering
\vspace{-44pt}
\includegraphics[width=\linewidth]{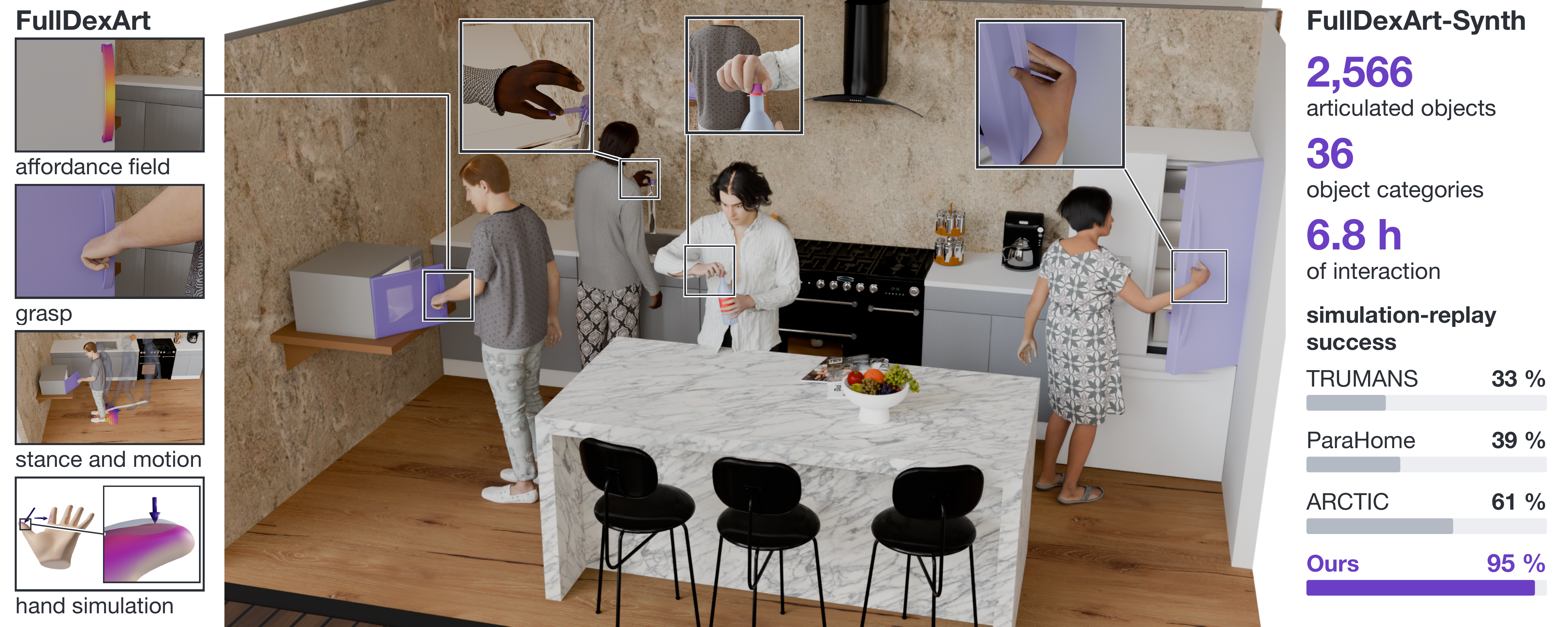}
\captionsetup{hypcap=false}
\captionof{figure}{
We present \pipelinebf, a pipeline synthesizing full-body dexterous interactions with articulated objects in furnished scenes.
The figure shows four synthesized interactions with various types and sizes of articulated objects.
Grasp taxonomy supplies grasp candidates, and an analytical \textit{articulation-aware affordance field} identifies a suitable grasp placement.
A learned \textit{wrist comfort model} guides grasp orientation and body stance.
Then, we plan key poses with a \textit{pose prior} and generate full-body trajectories using a \textit{motion prior}.
Finally, we simulate a \textit{deformable hand model} for fine-grained contacts and force-driven part motion.
Using our pipeline, we create \datasetbf, a dataset with more articulated objects and higher open-loop simulation replay success rate than previous datasets.
}
\captionsetup{hypcap=true}
\label{fig:teaser}
\vspace{-10pt}
\end{strip}

\begin{abstract}
\par\vspace{-8pt}\noindent
Synthesizing human-object interactions with articulated objects is a challenging task due to the need to coordinate whole-body motion with dexterous manipulation of moving object parts.
We present \pipelinebf, a pipeline for full-body dexterous manipulation of articulated objects in furnished scenes.
Our approach combines an analytical grasp search, guided by an articulation-aware affordance field and a learned wrist comfort model, with learned body pose and motion priors and a deformable hand model simulation for realistic forces and contacts during manipulation. 
On ParaHome, our pipeline almost triples simulation replay success, achieving 87\% compared to 30\% with the best baseline.
Using our pipeline, we generate a synthetic dataset \dataset with \ourdatahours hours of interactions spanning \ourdataobjects objects across \ourdatacategories categories and show that it is useful as training data on downstream tasks.
Finally, we demonstrate that our grasp synthesis can be adapted to real-world robot grasp planning.
\vspace{-12pt}
\end{abstract}

\section{Introduction}
\label{sec:intro}

Modeling full-body human motion is of interest in many domains, including animation, embodied AI, and robotics~\cite{peng2018deepmimic,cheng2024exbody}.
However, generation of human-object interaction (HOI) motion remains challenging.
Existing work either focuses on pick-and-place tasks with small rigid objects~\cite{taheri2022goal,braun2024physically,leonardi2026egointeract} or rearrangement of large objects~\cite{zhang2025force,xu2025interact,xu2023interdiff,diller2024cghoi}, with few works considering HOI motion generation with 
articulated objects~\cite{pi2026coda,zhang2026giraf,huang2026arthoi}. 

Everyday human activities involve interaction with articulated objects.
Opening an oven door, for example, requires a person to approach the oven, lean forward, grasp the handle, and pull the door while adjusting the body pose to the door swinging open.
This movement requires tightly coordinated full-body motion and fine-grained grasping to remain compatible with the moving articulated part and the surrounding environment, kinematically and physically. 

The common strategy for HOI generation treats grasp and human body motion synthesis as separate problems.
Several methods explicitly coordinate hand and body.
FLEX~\cite{tendulkar2023flex} combines learned hand and body priors through optimization to synthesize full-body grasping poses, while CoDA~\cite{pi2026coda} composes body and hand diffusion models through joint denoising to generate articulated-object interactions.
This separation into two subproblems is in part due to a significant data challenge.
While body models benefit from large motion capture datasets~\cite{mahmood2019amass,bonesseed}, articulated object interaction data remains limited in scale and diversity~\cite{fan2023arctic}.
Moreover, tracked articulated HOI data often exhibits poor hand-object alignment, with only 33\% to 61\% of captured interactions being replayable in physical simulation (\cref{tab:datasets}).
Analytical grasp synthesis methods~\cite{wang2023dexgraspnet,chen2025dexonomy} do not require training data, but target only small rigid objects with a free-floating hand.
Together, these limitations motivate a systematic framework that coordinates grasping, body motion, and contact across diverse articulated objects.

We propose \pipelinebf, a pipeline that
synthesizes full-body interactions with articulated objects in furnished scenes (see \cref{fig:teaser}).
We start from taxonomy-defined human grasp shapes, and search for their placement and orientation under the coupled environment and full-body constraints of each interaction leveraging analytical and learned modules.

Concretely, we formulate an \emph{articulation-aware grasp affordance field} over the geometry of manipulated part to constrain the search space of grasp placement.
To connect grasp selection with full-body feasibility,
we introduce a learned \textit{wrist comfort model} that scores the compatibility of grasp placement and body stance, following the intuition that humans naturally reduce anticipated grasp awkwardness~\cite{rosenbaum1990awkwardness}.
This wrist comfort model combined with other geometry-informed placement cost functions allows for efficient search over body positions and grasp placements.
To coordinate the body with the scene and the moving part, we introduce a learned \emph{pose prior} to optimize collision-free key poses, and a \emph{motion prior} to generate full-body trajectories. 
This is in contrast to prior work which learns body pose models~\cite{lu2025dposer,pavlakos2019smplx} that cannot directly provide likelihoods, and motion models~\cite{rempe2026kimodo,xie2024omnicontrol} that cannot be precisely controlled.
Finally, we leverage a \emph{deformable hand model} to simulate the forces applied by the hand on the moving object part to accurately model fine-grained contacts.

\begin{table*}[t]
    \centering
    \caption{
        Human-object interaction datasets.
        We evaluate the quality of the MoCap datasets by measuring various body-object collisions, the fraction of frames where the hand is on the part during manipulation ($\leq1.5\text{cm}$), and the success of replaying the hand-part interaction in simulation.
        We find that all prior datasets have low success rates of replay in simulation.
        See \cref{supp:sec:prior_data_analysis} for an extended discussion.
    }
    \setlength{\tabcolsep}{4pt}
    \resizebox{\textwidth}{!}{
    \begin{tabular}{@{\extracolsep{\fill}}l cc cc cc ccc c cc@{}}
    \toprule
    & \multicolumn{2}{c}{Length (h)} & \multicolumn{2}{c}{Articulated} & & & \multicolumn{3}{c}{Penetration (mm) $\downarrow$} & Kinematic (\%) & \multicolumn{2}{c}{Simulation (\%)} \\
    \cmidrule(lr){2-3} \cmidrule(lr){4-5} \cmidrule(lr){8-10} \cmidrule(lr){11-11} \cmidrule(l){12-13}
    Dataset & Total & Artic. & Objects & Parts & Hand & Scene & Hand--part & Body--scene & Floor & On part $\uparrow$ & Success $\uparrow$ & TE $\downarrow$ \\
    \midrule
    ARCTIC~\cite{fan2023arctic} & 2.0 & 1.5 & 11 & 11 & MoCap & \xmark & 3.9 & - & - & 99 & 61 & 17.2 \\
    TRUMANS~\cite{jiang2024trumans} & 12.4 & 0.6 & 13 & 13 & MoCap & \cmark & 3.3 & 9.9 & 49.6 & 75 & 33 & 30.7 \\
    ParaHome~\cite{kim2025parahome} & 8.1 & 1.9 & 8 & 12 & Gloves & \cmark & 3.7 & 11.5 & 20.8 & 95 & 39 & 24.5 \\
    ParaHome~\cite{kim2025parahome} + remeshed & 8.1 & 1.9 & 8 & 12 & Gloves & \cmark & 3.8 & 11.7 & 20.8 & 95 & 40 & 24.0 \\
    \midrule
     \dataset & \ourdatahours & \ourdatahoursarticulated & \ourdataobjects & \ourdataparts & Synthetic & \cmark & 0.6 & 0.9 & 10.2 & 100 & 95 & 2.3 \\
    \bottomrule
    \end{tabular}
    }
    \label{tab:datasets}
\vspace{-1em}
\end{table*}

We deploy our pipeline on HSSD scenes~\cite{khanna2024hssd} populated with Artiverse objects~\cite{iliash2026artiverse} to produce the \datasetbf dataset, with \ourdatahours hours of \ourdatatrajectories HOI trajectories spanning \ourdataobjects objects across \ourdatacategories categories.
Each trajectory is paired with rendered egocentric and exocentric RGB, depth and segmentation videos, including views through a simulated Aria fisheye lens~\cite{engel2023aria}.

We evaluate the quality of generated sequences on ParaHome~\cite{kim2025parahome}. 
\pipeline achieves 87\% simulation replay success, compared to 30\% for the best baseline.
We demonstrate the utility of \dataset for the downstream tasks of egocentric pose estimation and hand contact estimation.
Finally, we show how our pipeline can be adapted to robot grippers for real-world manipulation.

\noindent In summary, our contributions are:
\begin{itemize}\denselist
\item \pipeline, a systematic pipeline that coordinates grasp synthesis, body pose and motion, and deformable hand simulation for manipulation of articulated objects in furnished scenes
    \item Introducing an \emph{articulation-aware grasp affordance field} and a learned \emph{wrist comfort model}, and using them for search and optimization-based grasp synthesis
    \item Introducing an interpretable static body \emph{pose prior} outputting exact likelihoods and a \emph{motion prior} that can be conditioned with required joint configurations and follows them exactly
    \item Synthesizing the \dataset dataset and showing its usefulness in downstream applications
\end{itemize}

\section{Related Work}
\label{sec:related}

\mypara{Grasp synthesis.}
Grasp synthesis can be divided into analytical and learned approaches.
Analytical approaches first appeared alongside grasp taxonomies as expert systems~\cite{cutkosky1989grasp,iberall1987planning}.
Later works began to use physical measures to evaluate and select the grasps~\cite{ferrari1992planning,prats2007taskpreshape}, leveraging the concepts of wrench space and force closure.
More recently, some works proposed using force closure as a differentiable optimization objective~\cite{liu2022forceclosure}.
Such approaches have found an application in synthetic grasp dataset construction~\cite{wang2023dexgraspnet}, including using grasp taxonomy for seeding the grasps~\cite{chen2025dexonomy}.
These works target grasps for picking up small to medium-sized objects and are not suitable for grasps that dexterously manipulate articulated object parts in coordination with full-body motion, which is our focus.

Learning-based approaches require training on datasets featuring hand-object interaction~\cite{fu2025gigahands,taheri2020grab,kwon2021h2o,banerjee2025hot3d,chao2021dexycb,cho2024hograspnet}, with some featuring contact labels~\cite{song2025opentouch,brahmbhatt2019contactdb} and part-level affordances~\cite{jian2023affordpose}.
Few of these datasets feature articulated objects~\cite{fan2023arctic,liu2022hoi4d,kim2025parahome}.
A typical approach is to learn an intermediate representation of affordance maps or contact points~\cite{jiang2021grasptta,liu2023contactgen,lee2026dexter}, including for articulated objects~\cite{zheng2023cams, zhang2025manidext,zhang2025bimart,mo2021where2act}.
Other work uses reinforcement learning~\cite{zhang2024artigrasp}, especially for robotics tasks~\cite{yin2026mana,yang2026artmanip}.
All these approaches struggle to generalize due to relying on learning from limited data.
Our approach also leverages an intermediate affordance map representation but we compute it analytically from geometry features and articulation parameters to directly identify grasping regions.

\mypara{Human-object interaction.}
There is much work for general human-object interaction generation.
Some works which specifically target full-body grasping produce bodies with hand grasping objects but without modeling the motion~\cite{tendulkar2023flex}.
The grasp and body are harmonized via joint optimization over separate learned priors.
In contrast, we inject human anatomy--informed preferences to directly coordinate the body pose and the grasp through the wrist comfort model.

Another line of work targets learning full-body grasping motion for small rigid objects~\cite{taheri2022goal,wu2022saga}.
However, in these works the motion ends once the object is grasped.
There is also work targeting full-body manipulation or large objects~\cite{li2023omomo,diller2024cghoi,xu2023interdiff} (\eg, rearrangement), which considers more general object-body contact but does not model grasping with the hands.
EgoInteract~\cite{leonardi2026egointeract} introduces a pipeline for producing human-object interactions in furnished scenes but is limited to pick-and-place tasks.
Our problem setting requires a body model that follows the given hand trajectory exactly.
State of the art general human body motion models~\cite{xie2024omnicontrol,rempe2026kimodo} do not consider the scene context and miss provided conditions by centimeters which can be highly detrimental to fine-grained grasping.
This motivates our motion prior which can be reliably and flexibly conditioned.

Few works have addressed the problem of human articulated object interaction.
CoDA~\cite{pi2026coda} learns separate diffusion models for the hands and the body from datasets for each modality, which limits generalization.
GIRAF~\cite{zhang2026giraf} learns a single model for the body and hands from a few object categories.
ArtHOI~\cite{huang2026arthoi} avoids relying on limited data for supervision, reconstructing the interaction from the generated video, but this produces poor contacts and hallucinations.
Data availability and quality remain a challenge for learning-based approaches (see \Cref{tab:datasets}), which motivates our hybrid analytical and learned approach.

\begin{figure*}[t]
\centering
\includegraphics[width=\textwidth]{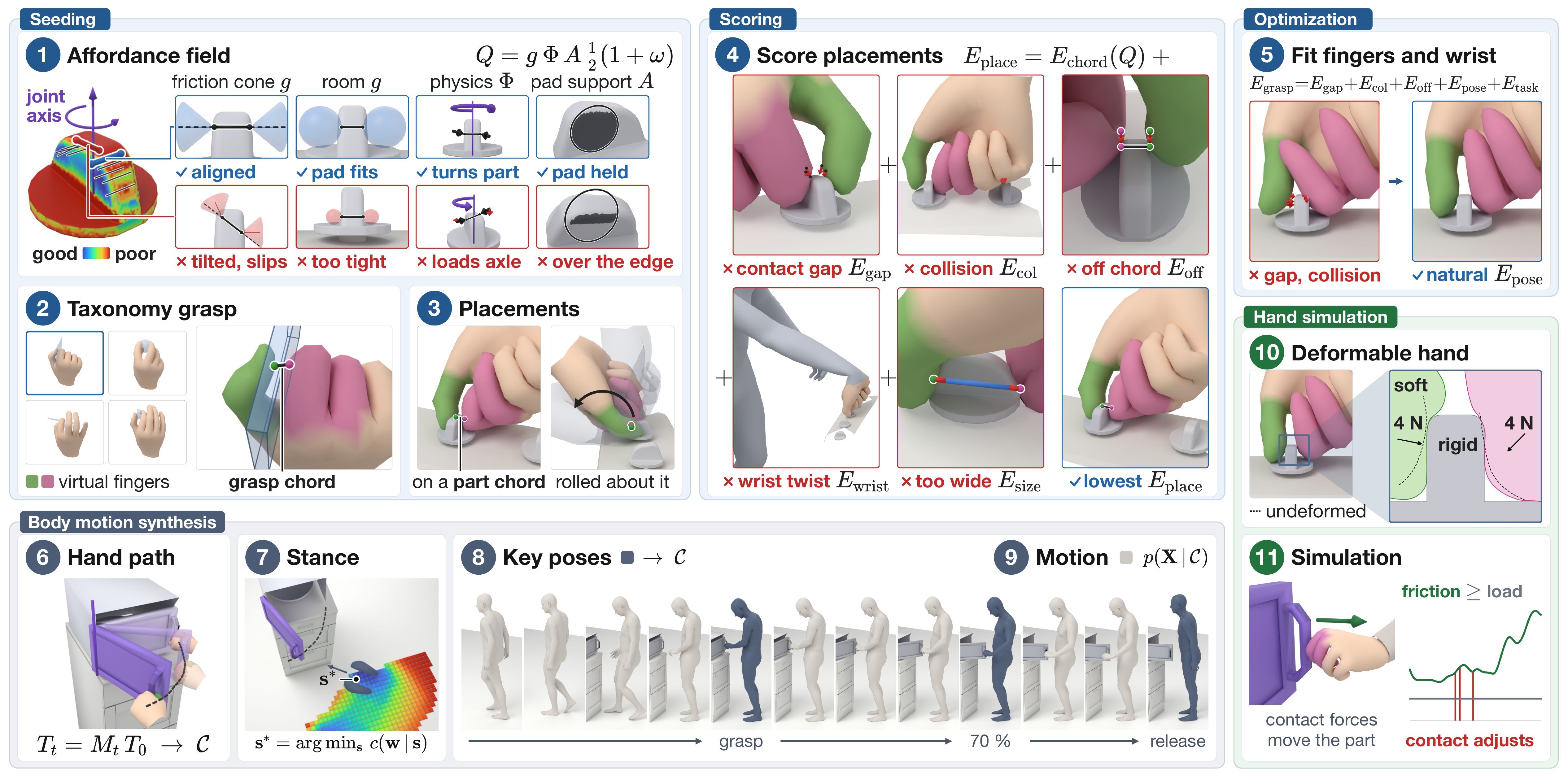}
\caption{
\textbf{\pipeline} synthesizes human-articulated-object interactions by searching for a grasp (\cref{sec:methodology:grasp_synthesis}) and synthesizing full-body motion using learned priors (\cref{sec:methodology:body_motion_synthesis}).
(1) The \textit{articulation-aware affordance field} identifies plausible locations for the squeeze of the grasp.
(2-4) Grasps from the taxonomy are placed on the high quality chords and scored.
(5) The best grasps are then optimized onto the part's geometry.
(6-8) Given the hand path and a stance obtained from the wrist comfort model, we produce key body poses using the pose prior.
(9) We generate the motion of human approaching and manipulating the object from the key poses using the motion prior.
(10-11) Finally, we simulate the deformable hand model to obtain realistic contacts (\cref{sec:methodology:hand_simulation}).
\vspace{-1em}
}
\label{fig:grasp_figure}
\end{figure*}

\section{Methodology}
\label{sec:methodology}

\pipeline generates full-body interactions with articulated objects in furnished scenes.
The input is a scene containing an articulated object and a tuple indicating the action, object id, object part and its articulated joint parameters.
We retrieve the corresponding interaction schema specifying the grasps admissible for the given action.
The output is a SMPL-X body~\cite{pavlakos2019smplx} trajectory of walking to the object, reaching, grasping, manipulating the part and releasing it, together with the motion of the part and the contact and forces of the hand.
We break down the task into generating the hand trajectory via analytical grasp synthesis (\cref{sec:methodology:grasp_synthesis}) and full-body motion generation (\cref{sec:methodology:body_motion_synthesis}) given the generated wrist trajectory.
Finally, we simulate a deformable hand, resulting in force-driven part motion (\cref{sec:methodology:hand_simulation}).
\Cref{fig:grasp_figure} shows the full synthesis pipeline.

\mypara{Representation.} To model grasps we use the concept of \textit{virtual fingers}~\cite{arbib1985virtualfingers} -- parts of the hand that act together as a unit by applying force in the same direction.
\textit{Prehensile } grasps seize the object stably within the hand~\cite{napier1956prehensile}, and their basic building blocks are \textit{oppositions}~\cite{iberall1987oppositions} -- pairs of virtual fingers opposed to each other.
\textit{Non-prehensile} hand configurations act on the object via pushing or pulling without grasping.
We represent hand configurations computationally as \textit{grasp templates}, consisting of a MANO~\cite{romero2017mano} hand holding a parametric primitive within a size range, and annotations describing the semantics of the grasp: contact regions, virtual finger assignments and oppositions.
Our taxonomy extends the GRASP taxonomy~\cite{feix2015grasp} with 20 hand configurations observed in egocentric videos~\cite{peng2026egofun3d,grauman2024egoexo4d}, including 6 non-prehensile, for a total of 52 grasp types.
An \textit{interaction schema} specifies the set of admissible grasps for each interaction type (\eg., `open oven door'), as well as a high-level interaction plan.
See \cref{supp:sec:representation_details} for details.

\subsection{Grasp Synthesis}
\label{sec:methodology:grasp_synthesis}

We set up grasp synthesis as an informed search.
The core component is the computation of an articulation-aware grasp affordance field indicating where a hand can squeeze an object part and how well each squeeze drives the motion (\cref{sec:methodology:grasp_affordances}).
To quickly filter out awkward wrist poses, we introduce a wrist comfort model that outputs a likelihood of the wrist position and orientation given a pelvis position and heading (\cref{sec:methodology:wrist_modeling}).
We then place the grasp templates at the best locations and score each placement (\cref{sec:methodology:grasp_placement}).
Finally, we close the fingers of the best grasps via optimization (\cref{sec:methodology:grasp_optimization}).
\Cref{fig:grasp_figure} panels 1-5 illustrate this procedure.

\subsubsection{Articulation-Aware Grasp Affordance Field}
\label{sec:methodology:grasp_affordances}

The \emph{articulation-aware grasp affordance field} $Q:\mathcal{S} \rightarrow [0, 1]$ assigns each point $\mathbf{p}$ on the surface $\mathcal{S}$ a score for the quality of the grasp achievable with one of the contacts at $\mathbf{p}$.
A good grasp is achievable at $\mathbf{p}$ if the hand can hold the part and drive the part's joint well.
The field is computed from geometry and the joint of the part, before placing any hand on the object to facilitate cheap search.
We define the field separately for prehensile grasps, which squeeze the part between the opposed contact points, and non-prehensile configurations which act through a single point.
In the main paper, we focus on the affordance field for prehensile grasps.
See \cref{supp:sec:method:affordance_field} for more details.

\mypara{Chords. } 
To define the affordance field at a point $\mathbf{p}$, we first introduce two \textit{chord}s with the grasp: i) the \textit{part chord} on the object geometry -- a line segment connecting two opposed regions on the part; and ii) the \textit{grasp chord} -- a corresponding segment between the opposed virtual fingers of the hand.
During the `squeeze', the \textit{part chord} is aligned with the \textit{grasp chord}.  
For each point $\mathbf{p}$, we select a point $\mathbf{q}$ via raycasting within a small cone and selecting the best point via the geometric score $g$, defined below.
The line segment between $\mathbf{p}$ and $\mathbf{q}$ becomes a part chord.

\mypara{Prehensile affordance field.}
We formulate the field as a product of four terms.
The \textit{geometric score} $g$ 
models whether two fingers can be placed at the ends of the part chord: whether they fit, are within the span of the hand, and do not slip.
The \textit{physics score} $\Phi$ 
models how effectively a squeeze at a part chord drives the motion.
The \textit{pad support} $A$ 
models how much of the contact area is possible at the ends of the part chord.
The \textit{wrap} $\omega$ models whether wrap-like grasps with continuous contacts around the part are possible.
For a point $\mathbf{p}$ and chord landing at $\mathbf{q}$, the affordance field is:
\begin{equation}
\begin{aligned}
Q(\mathbf{p}) = g(\mathbf{p}, \mathbf{q})\,\Phi(\mathbf{p},\mathbf{q})\,A(\mathbf{p},\mathbf{q})\,\tfrac12(1+\omega(\mathbf{p}, \mathbf{q}))
\end{aligned}
\label{eq:chord_quality}
\end{equation}
See \Cref{fig:grasp_figure}, panel 1 for visualization of the terms and \cref{supp:sec:method:affordance_field} for formulation.
We compute the affordance field on subdivided triangle meshes to ensure each vertex is at most a few millimeters apart from the closest neighbor.

\subsubsection{Wrist Comfort Modeling}
\label{sec:methodology:wrist_modeling}

Prior works targeting full-body grasping~\cite{pi2026coda, tendulkar2023flex} jointly optimize the solution given separate body and wrist priors, whereas we inject the body context during the grasp search.
A valid grasp that fits the part can require unrealistic poses from the body (\eg, a twisted wrist or colliding with the scene).
As running inverse kinematics (IK) for every candidate during search is prohibitively expensive, we introduce a learned wrist comfort model to quickly score the wrist's position and orientation relative to the pelvis's position and heading, as well as find the body position for manipulation during body motion synthesis (\cref{sec:methodology:key_poses}).

\mypara{Stance.}
The body \emph{stance} $\mathbf{s}=(\mathbf{x}_s,R_s)$ is defined by the position of the pelvis above the floor point $\mathbf{x}_s$ and rotation $R_s$.
For each candidate hand, we select stances that lie on a circle that is arm's length away and facing the wrist.
We discard stances that collide with the scene or the volume swept by the part motion.
We further filter down to stances that face the object's front most directly.

\mypara{Wrist term.}
The wrist term acts as a proxy for the comfort of the body pose without running IK during the grasp placement.
For a wrist $\mathbf{w} = (\mathbf{x}_w, R_w)$ at position $\mathbf{x}_w$ with orientation $R_w$, we train a \textit{wrist comfort model} to predict the wrist comfort cost as the negative log-likelihood of the wrist given the body stance $\mathbf{s}$. 
\begin{equation}
c(\mathbf{w}\mid\mathbf{s}) = -\log p_{\theta}\big(R_s^{\top}(\mathbf{x}_w-\mathbf{x}_s),\ R_s^{\top}R_w \bigm| \mathbf{b}\big),
\label{eq:comfort}
\end{equation}
where $\mathbf{b}$ are the body's proportions and the stance is used to set the frame of the wrist.  See \cref{supp:sec:method:wrist_cost} for details.

When articulating the part, the hand is moved with the part.  For the total wrist cost for the movement, we use an average of the cost at the initial grasp $(\mathbf{w}_0)$ and the end wrist pose $(\mathbf{w}_e)$.
We normalize by subtracting out the cost of the optimal wrist orientation at the same position $c^*$
\begin{equation}
E_{\text{wrist}} = \tfrac{1}{2}\Big((c(\mathbf{w_0\mid\mathbf{s}})-c^*)
+ \big[c(\mathbf{w}_e\mid\mathbf{s})-c^*\big]_+\Big).
\label{eq:wrist}
\end{equation}

\subsubsection{Grasp Placement and Scoring}
\label{sec:methodology:grasp_placement}

As grasp optimization is expensive, we want to reduce the search space while keeping high quality candidates.
To do so, we identify a small number of seed grasps (see \cref{supp:sec:method:grasp_position_sampling}) which we score using the wrist term (\cref{eq:wrist}),  and then perform the more expensive grasp placement scoring.

\mypara{Grasp Placement Scoring.} 
We score each placement by closing the fingers on the part to obtain coarse contact.
We close the fingers by rescaling the grasp chord to the part chord, and  minimizing the \emph{placement energy} (\cref{fig:grasp_figure}, panel~4):
\begin{equation}
E_{\text{place}} = {} E_{\text{chord}} + E_{\text{wrist}}  
 + E_{\text{gap}} + E_{\text{col}}
 + E_{\text{off}} + E_{\text{size}}
\label{eq:place_energy}
\end{equation}
The first term scores the part chord as a function of the affordance field $Q$ (\cref{eq:chord_quality}) and pad support $A$ (\cref{supp:sec:method:affordance_field}), and the second term is the wrist energy  (\cref{eq:wrist}).
The other terms penalize the gap between contact regions ($E_{\text{gap}}$), collisions of the hand with the scene ($E_{\text{col}}$), drift of the grasp chord from the part chord ($E_{\text{off}}$), and violation of the annotated grasp size range ($E_{\text{size}}$).  See \cref{supp:sec:method:grasp_placement_scoring} for details.
We discard placements that penetrate deeply, whose opposition squeezes no material, or whose contact points face away from the part.
We select the top 4 remaining placements.

\subsubsection{Grasp Optimization}
\label{sec:methodology:grasp_optimization}

Given the top 4 placements, we use gradient-based optimization for finer contact.
Our objective follows common contact- and penetration-based optimization~\cite{wang2023dexgraspnet}, replacing the force closure term~\cite{liu2022forceclosure} with task-specific energy.
Starting from the placement's final hand configuration, we optimize:
\begin{equation}
\min_{\theta,\,\theta_g,\,t}\; E_{\text{grasp}} =  E_{\text{gap}} + E_{\text{col}} + E_{\text{off}} + E_{\text{pose}} + E_{\text{task}},
\label{eq:fit}
\end{equation}
with respect to the finger pose $\theta$, wrist orientation $\theta_g$ and translation $t$.
The first three terms follow the intuition of their counterparts in the placement energy (\cref{eq:place_energy}) but are reformulated to be differentiable.
$E_{\text{pose}}$ keeps the fingers near the template's pose, under a MANO pose prior regularizer, within joint limits and free of self-intersection.
$E_{\text{task}}$ requires the contacts to be able to drive the part's motion.
See \cref{supp:sec:method:grasp_optimization} for details.

\subsection{Body Motion Synthesis}
\label{sec:methodology:body_motion_synthesis}

Once the candidate grasps are produced, we generate the body motion that conforms to the candidate grasps, consisting of \textit{walking towards the object}, \textit{reaching and grasping}, \textit{manipulating the part}, and \textit{releasing the part}.
First, we plan the interaction, \ie, where to stand, the length and trajectory of manipulation (\cref{sec:methodology:planning}).
Next, we generate a set of key body poses (\cref{sec:methodology:key_poses}) using a pose prior (\cref{sec:methodology:static_prior}).
Finally, we use the motion prior (\cref{sec:methodology:dynamic_prior}) to generate human motion given the key poses as shown in
\Cref{fig:grasp_figure} panels 6-9.

\subsubsection{Planning the Interaction}
\label{sec:methodology:planning}
Given a candidate grasp, we move it rigidly along the motion trajectory of the part producing the initial hand path $\{T_t = M_t T_0\}_{t=0}^{N-1}$ (\cref{fig:grasp_figure}, panel 6).
We then plan the stance, \ie, the body pose where the human stands when manipulating the part.
To produce natural stances throughout the interaction, 
we evaluate the wrist comfort model (\cref{eq:comfort}) along the hand path using candidate stances surrounding the hand.
We keep the stances that face the grasps, face the object and are collision-free, and select the stance $\mathbf{s}^*$ and a corresponding grasp with the lowest mean comfort cost (\cref{fig:grasp_figure}, panel 7).

\subsubsection{Pose Prior}
\label{sec:methodology:static_prior}

Our pipeline relies on an objective of the body pose realism: a differentiable objective when generating the key poses and correcting the generated motion, and as a score for filtering out unnatural key poses.
Recent works modeling static poses most often output a VAE latent code~\cite{pavlakos2019smplx} or a diffusion score~\cite{lu2025dposer}.
Neither provides an exact likelihood.
We model the density of a body pose $\mathbf{x}$ given body proportions $\mathbf{b}$, with the pose split into 16 blocks of joints $\mathbf{x}_{1:16}$:
\begin{equation}
-\log p(\mathbf{x}\mid\mathbf{b})=\sum_{k=1}^{16}-\log p(\mathbf{x}_k\mid\mathbf{x}_{<k},\mathbf{b}).
\label{eq:static_prior}
\end{equation}
We train the transformer~\cite{vaswani2017attention} network on random orders of blocks to enable scoring any subset of blocks in any order at inference time and calibrate scores to percentiles on held-out poses, making them interpretable.
See \cref{supp:sec:method:pose_prior_details} for more details and evaluation.

\subsubsection{Key Body Poses}
\label{sec:methodology:key_poses}

Before generating the body motion, we produce a set of key body poses to condition the motion prior for collision-free manipulation. 
To this end, we solve six whole-body key poses: arrival, initial grasping, at 40\%, 70\%, 100\% of the part motion, and standing still after release.
The poses are optimized to minimize $E = E_{\text{hand}} + E_{\text{feet}} + E_{\text{prior}} + E_{\text{col}} + E_{\text{bal}} + E_{\text{post}}$.
$E_{\text{hand}}$ pulls the wrists to the given positions along the trajectory.
$E_{\text{feet}}$ keeps the soles on the floor and close to their stance location.
$E_{\text{prior}}$ is the pose prior term (\cref{eq:static_prior}).
$E_{\text{col}}$ penalizes the collisions of the body with the scene, intersections with the volume swept by the part and self-penetrations.
$E_{\text{bal}}$ keeps the center of mass over the feet.
$E_{\text{post}}$ is a combination of behavioral preferences and anatomical biases (\eg, explicit joint limits, control of the free arm, continuity of the poses). See \cref{supp:sec:method:key_pose_details} for details.

\subsubsection{Motion Prior and Generation}
\label{sec:methodology:dynamic_prior}

We generate full-body motion given known wrist poses and carefully planned, scene-collision-free full-body key poses.
To support this, we introduce an autoregressive prior, allowing us to inject the conditions exactly into the token sequence.
Our prior follows a two-stage design. 
First, the \textit{plan model}, given two keyframes and body proportions as input, produces the motion plan for key joints: the pelvis position, height and orientation, positions of wrists and ankles, and the feet orientation.
Next, the \textit{decoder} fills in the missing joints given the plan, any additional conditions and body proportions.
We draw several candidates per frame and reject those with limbs that cannot reach their targets, joints leaving their range of motion, or where the body penetrates the scene.
Both stages are transformers trained by maximum likelihood on $194\text{h}$ of filtered motion capture data.
See \cref{supp:sec:method:motion_prior_details} for more details.

\mypara{Generation.} We begin by sampling the starting point within a few meters from the object, solving for a collision-free path using A*.
We condition our motion prior with sparse pelvis keyframes along the path, spaced to maintain the walking speed.
From the key poses, we solve the trajectories for arm reaching and head to maintain gaze.
The motion prior generates eight candidates given the above conditions.
Samples that involve collisions with the scene and anatomical violations are resampled.
The best sample is kept.

\subsection{Deformable Hand Simulation}
\label{sec:methodology:hand_simulation}

To make manipulation physically consistent with realistic contacts, we introduce a \textit{deformable hand model}: a volumetric finite-element model built under the MANO surface~\cite{romero2017mano}.
The model starts with the MANO parametrization $\Theta = (\beta, \theta_g, \theta, t, s)$ and adds deformation modeling based on soft tissue tied to the bones by collagen fibers.
Since full FEM simulation is expensive, we train a graph network~\cite{pfaff2021learning} on FEM solutions to predict skin deformation and contact forces from the hand pose, contact geometry, and skin sliding. See \cref{supp:sec:method:hand_simulation} for details.

\section{\dataset}
\label{sec:dataset:hoi_synthesis}

We use our pipeline to generate a synthetic dataset of interaction trajectories \dataset.
Given HSSD scenes~\cite{khanna2024hssd}, we use GPT-6.1 Sol to insert Artiverse~\cite{iliash2026artiverse} objects into the scenes.
We select \ourdatacategories Artiverse object categories, and place \ourdataobjects objects in \ourdatarooms rooms.
We generate \ourdatainteractions interactions with 
\ourdataparts parts.
We render RGB, depth and the instance maps for ego- and two exo-centric views
using two camera models: a regular pinhole camera and simulating Aria glasses~\cite{engel2023aria} fisheye lens and distortions.
In total, the dataset spans \ourdatahours hours of data, with \ourdatahoursarticulated hours of articulated object manipulation.
During the dataset construction, trajectories that fail in simulation are resampled if another good grasp exists in the pool.
The resulting dataset achieves 95\% simulation replayability.
See \cref{supp:sec:dataset_details} for details.

We also support bimanual manipulation such as picking up and unscrewing a bottle cap, and complex grasping behaviors such as picking up a spray bottle and pushing the handle.
Planning interactions for such episodes is done via interaction schemas triggering custom modules produced by a Claude Opus 5.5 agent.
This paradigm allows easy extension to other object categories and interactions.

\section{Experiments}
\label{sec:experiments}
We compare our pipeline against the baselines (\cref{sec:exp:pipeline_eval}), ablate its components (\cref{sec:exp:ablations}), train models for downstream tasks on \dataset (\cref{sec:exp:downstream_tasks}) and deploy our grasp synthesis on a robot (\cref{sec:exp:robot_demo}).

\begin{table*}[!t]
    \centering
    \caption{
    We compare \pipeline against the baselines on ParaHome.
    We report penetration, the percentage of frames with the hand on the part for the kinematic trajectory and after replay in simulation, and the success and trajectory error (TE) of the replay.
    }
    \small
    \setlength{\tabcolsep}{4pt}
    \begin{tabular*}{\textwidth}{@{\extracolsep{\fill}}lccccccccc@{}}
    \toprule
    & \multicolumn{5}{c}{Penetration (mm) $\downarrow$} & Kinematic (\%) & \multicolumn{3}{c}{Physics Simulation (\%)} \\
    \cmidrule(lr){2-6} \cmidrule(lr){7-7} \cmidrule(l){8-10}
    Method & Hand--part & Body--part & Hand--scene & Body--scene & Floor & On part $\uparrow$ & Success $\uparrow$ & On part $\uparrow$ & TE $\downarrow$ \\
    \midrule
    GT & 4.3 & 4.4 & 1.4 & 6.0 & 18.5 & 91 & 38 & 64 & 26.8 \\
    \midrule
    CoDA~\cite{pi2026coda} & 6.2 & 6.3 & 2.4 & 7.0 & 18.4 & 98 & 19 & 58 & 36.4 \\
    GPT-6 Astra (low) & 2.7 & 3.1 & 1.4 & 6.0 & 7.4 & 98 & 14 & 51 & 39.1 \\
    GPT-6 Astra (high) & \textbf{0.3} & \textbf{0.4} & 0.2 & 2.4 & 2.1 & \textbf{100} & 30 & 58 & 31.1 \\
    \pipeline & 1.0 & 1.0 & \textbf{0.0} & \textbf{0.1} & \textbf{1.3} & 99 & \textbf{87} & \textbf{95} & \textbf{9.5} \\
    \bottomrule
    \end{tabular*}
    \label{tab:pipeline_results}
\vspace{-1em}
\end{table*}

\subsection{Pipeline Evaluation}
\label{sec:exp:pipeline_eval}
We measure trajectory quality with penetration, contact and simulation metrics (\cref{sec:exp:pipeline_eval:quant_analysis}) and conduct a user study on naturalness (\cref{sec:exp:pipeline_eval:user_study}).

\subsubsection{Quantitative Analysis}
\label{sec:exp:pipeline_eval:quant_analysis}
\mypara{Data.} We use a subset of ParaHome~\cite{kim2025parahome} trajectories for evaluation. 
We take interactions from the held-out set (excluding those acting on multiple articulated parts or with moving base), and sample 3 trajectories for each interaction.  Since the original ParaHome data is noisy (\eg, meshes  missing important geometric details such as handles, unrealistic jittering of objects), we remove jitter from humans and objects and apply Opus 5.5 to improve the meshes.
See \cref{supp:sec:experiments:pipeline_details} for more details.

\mypara{Baselines.} We use CoDA~\cite{pi2026coda} and GPT-6 Astra as our baselines.
CoDA is a representative specialized method that learns models for body and each hand. 
At inference time, body and hand models are tightly coupled via joint noise optimization, allowing to generate trajectories that follow a natural human motion distribution.
CoDA does not consider the scene context and does not output the initial body pose, so we provide it with the first frame of the ground truth trajectory during evaluation.
GPT-6 Astra is a representative general model. 
It has access to geometry and tools and hence composes grasps and motion analytically.
We use a minimal prompt and similarly provide the GT body pose from the first frame and the part trajectory as input.
\pipeline receives no dense trajectory, only the start and end states as well as an interaction schema as input.

\mypara{Metrics.} Our metrics are divided into two categories: (1) measuring the quality of the synthesized full-body motion with respect to the input part trajectory and the context of the scene, and (2) measuring the quality of the hand-part interaction trajectories replayed in physics-based simulation.

For the first category, we measure average hand-part and body-part collisions against the articulated part in millimeters.
Hand-scene and body-scene collisions are measured similarly against the rest of the scene.
Additionally, we measure floor penetration. 
Finally, we measure the percentage of frames where the hand is on the part (\ie, within $1.5\text{cm}$ of the part's surface while the part is moving).

We use SuperDex~\cite{metasuperdex} for computing simulation-based metrics (see \cref{supp:sec:experiments:pipeline_details} for details).
Similarly to the kinematic setup, we measure the percentage of frames with the hand on part.
We also measure the success of the interaction.
Interaction counts as a success if its final state is within 90-110\% of the ground truth state.
Finally, we measure \textit{trajectory error} (TE): the error of the simulated joint state against the ground truth, as a percentage of the range of the ground truth motion, averaged over all timesteps.

\mypara{Results.}
\label{sec:exp:pipeline_eval:results}
We report evaluation results in \Cref{tab:pipeline_results}.

\mysubpara{Kinematics and penetration.} We find that GPT-6 most commonly places the grasp rigidly on the part (sometimes not well-aligned), and then generates body motion via simple inverse kinematics with some rare simple body shifts to provide clearance.
This results in significant violations of anatomical constraints.
GPT-6 (with high reasoning effort) achieves the lowest penetration with the part but that is largely due to the simple motions it generates and the grasps being analytically produced from the geometry.
\pipeline scores slightly worse on hand-part and body-part penetration metrics compared to GPT-6 Astra, while improving on scene and floor penetration.
To more holistically quantify issues with motion naturalness we conduct a user study (\cref{sec:exp:pipeline_eval:user_study}).

\mysubpara{Physics simulation.} We find our pipeline achieves 87\% success in simulation replay as compared to 30\% for GPT-6 Astra, 19\% for CoDA and 38\% for the ground truth (GT).
Reasoning effort influences GPT-6 results significantly (simulation success of $14\%$ for low vs $30\%$ for high).
We find that GT scores are low in simulation due to the issues with MoCap hand-object alignment.
The simulation replay success for CoDA is low.
Hands frequently cannot grasp the part, or end up pushing the part during reaching before grasping is attempted.
Another artifact inherited from the ground truth is significant jitter of the fingers from the sensor noise in gloves. 
Although our method receives only the start and end state, we find our trajectory error to be lower than CoDA and GPT-6, which both take trajectories as input. See \cref{supp:sec:experiments:qualitative_results}, and the supplementary video for qualitative results.

\mysubpara{Runtime.} The median runtime of GPT-6 Astra is $3.7$ and $13.6$ minutes for low and high reasoning efforts, respectively.
CoDA takes $15$ minutes.
The median runtime of our pipeline is $70$ minutes: 14 minutes for grasp synthesis, 34 for body motion, 19 for hand simulation and 3 for data preparation.
The runtime of our pipeline can be reduced by adjusting search parameters, the reported setting is tuned for the highest quality.
See \cref{supp:sec:experiments:pipeline_compute_cost} for an extended discussion.

\subsubsection{User Study}
\label{sec:exp:pipeline_eval:user_study}
We conduct a user study to evaluate the naturalness of the trajectories.
We select 12 trajectories from ParaHome, one for each part sampled randomly.
Users first rank methods by the realism of the full-body motion, and, seeing the hands only, by the grasp quality.
See \cref{supp:sec:experiments:user_study_details} for details.
 
\mypara{Results.} We collect 14 responses: \pipeline ranks 1.83 for the body realism and 1.64 for the grasp quality on average, CoDA 2.04 and 2.61, GPT-6 Astra (high) 2.49 and 2.22 and (low) 3.64 and 3.53.
Overall, \pipeline is ranked best.
CoDA also captures realistic body motion but exhibits body-scene and -part collisions.
While the grasps GPT-6 produces are somewhat plausible kinematically in isolation, they are not well-coordinated with the body.

\subsection{Ablations}
\label{sec:exp:ablations}
We conduct ablations on the pipeline components for 92 interactions in HSSD scenes with Artiverse objects unless specified otherwise.
See \cref{supp:sec:ablation_details} for more details.

\textit{Articulation awareness}, \ie, the physics score $\Phi$ (\cref{eq:chord_quality}) and $E_\text{task}$ (\cref{eq:fit}), increases the share of the grasps that drive the part by pushing instead of relying on friction from 17\% to 28\%.
Placing the hand on \textit{part chords} instead of random locations on the part increases the share of valid grasps from 77\% to 91\%.
Using our extended taxonomy instead of GRASP increases the share of interactions with valid grasps from 88\% to 100\%.
Using our \textit{wrist comfort model} during search produces grasps where far fewer frames have excess rotation of the wrist (from 10.6\% to 0.9\%).
Our \textit{pose prior} discriminates unregularized key poses (\ie, $E_{prior}$ removed) from captured human poses in ParaHome better than DPoser-X~\cite{lu2025dposer} with AUROC of 0.79 compared to 0.58.
Our \textit{motion prior} follows the wrist conditions closer than Kimodo~\cite{rempe2026kimodo}, achieving $0.2\text{mm}$ compared to $23.2\text{mm}$.
Finally, \textit{simulating the deformable hand} with a learned contact model increases the simulation replay success from 36\% to 65\%.

\subsection{Downstream Tasks}
\label{sec:exp:downstream_tasks}

To show the utility of the \dataset dataset, we train models on two downstream tasks: egocentric pose estimation and hand contact estimation.  

\mypara{Egocentric pose estimation.}
Egocentric pose estimation is concerned with estimating the full-body pose given an egocentric video. 
ReViV~\cite{lyu2026reviv} estimates full-body and hand poses from $2\text{s}$ chunks of egocentric videos.
We fine-tune it on \dataset and evaluate on Aria Digital Twin~\cite{pan2023aria} which is held-out from training, following the original paper.
We report the mean joint position error after alignment with a single transformation (GA) and per-frame alignment (PA).
We find that fine-tuning on our synthetic data reduces GA from $149.4$ to $124.0\text{mm}$ and PA from $124.7$ to $111.4\text{mm}$.

\mypara{Hand contact estimation.}
Hand contact estimation is concerned with predicting which regions of the hand are in contact with an object.
HACO~\cite{jung2026learning} predicts dense contacts on vertices of the MANO hand mesh from an image.
We fine-tune it on \dataset and evaluate on a held-out OpenTouch dataset~\cite{song2025opentouch}.
OpenTouch includes egocentric videos from Aria glasses~\cite{engel2023aria} and full-hand contact captured from gloves.
We map the predicted per-vertex contact onto the pressure sensors of the glove and measure the area under the ROC curve (AUROC), representing how well the predicted contact probabilities separate the sensors in contact from the ones that are not, as well as F1 score of the predicted contact vertices.
We find that fine-tuning on our synthetic data improves the AUROC from $0.596$ to $0.676$ and the vertex F1 from $0.260$ to $0.306$.

\subsection{Robotic Grasping Deployment Demonstration}
\label{sec:exp:robot_demo}

\begin{figure}[t]
\centering
\includegraphics[width=\linewidth]{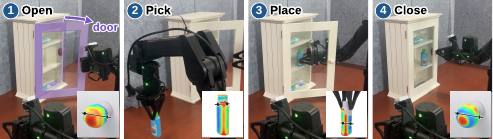}
\caption{
Given a digital twin of the scene and high-level plan from a VLM agent, we adapt our grasp synthesis to the robot's parallel gripper and use motion planning to generate the arm motion.
The demo shows complex interactions -- bimanual, multi-step, and multi-object manipulation.
\vspace{-1em}
}
\label{fig:robot_demo_figure}
\end{figure}

We demonstrate the application of our pipeline adapted to a robot platform.
We experiment with a setup of two YAM arms with parallel grippers.
Starting from scanning the tabletop scene, we use Claude Opus 5.5 to reconstruct the objects aligned to the scan with high-quality meshes and articulation parameters.
We adapt our pipeline to the new end effectors (\eg, pad area, maximum span, etc.) as well as the kinematics of the robot arms replacing the human body (\eg, wrist comfort replaced by IK cost, etc.).
Given a high-level plan produced by Claude Opus 5.5 that includes the order and states of interactions (\ie, an interaction schema), 
our pipeline synthesizes a manipulation trajectory in MuJoCo~\cite{todorov2012mujoco}.
The trajectory is then executed on the robot platform in real world: robot opens the door, picks up and transfers the bottle to the other gripper, puts it into the cabinet and closes the cabinet (\Cref{fig:robot_demo_figure}).
We find that our pipeline can be adapted to various end effectors and, given a high-level plan produced by an agent, is capable of producing more complex, bimanual, multi-stage interactions. Sim2real transfer is enabled via our physics-based grasp synthesis and high quality of reconstructed meshes.

\section{Conclusion}
\label{sec:conclusion}
In this work, we introduced \pipeline\ -- a pipeline for full-body dexterous manipulation of articulated objects.
Our pipeline leverages a taxonomy of human grasps, an articulation-aware affordance field and a wrist comfort model for the grasp search, pose and motion priors for the body motion, and deformable hand simulation for realistic hand-object contacts and force-driven motion.
Our experiments show that our method achieves better success of replaying the motion in simulation.
Using our pipeline, we generate a synthetic dataset \dataset and showcase its utility for the downstream applications.

\mypara{Limitations and future work.}
Both grasp search and body trajectory synthesis are time-consuming and while we inject body-awareness during the grasp search, occasionally the grasps end up being unnatural.
We believe that both can be solved via tighter coupling of body and hand synthesis.
Relying on the grasp taxonomy helps us to restrict the search space, but does not cover all the possible grasps.
Even within the supported grasps, there is hand shape variation which is not yet modeled.
Moreover, the current pipeline admits a limited amount of in-hand motion, contact slipping and hand adjustment as the part moves.
Finally, support for categories (\ie, specifying interaction schemas) happens completely offline and the interactions follow the same simple recipe of approaching and manipulating the object; producing more complex, multi-step interactions (e.g., as in our robot demo) with agentic components is left to future work.

\subsubsection*{Acknowledgments}
This work was funded in part by a CIFAR AI Chair, a Canada Research Chair, and NSERC Discovery grants, ICS School at UC Irvine, and enabled by support from the Digital Research Alliance of Canada.
We thank Ivan Tam and Arya Faghihy for helpful discussions.

{
    \small
    \bibliographystyle{ieeenat_fullname}
    \bibliography{main}
}

\clearpage
\renewcommand{\dblfloatpagefraction}{0.8}

\iftodonotes
  \setuptodonotes{inline}
\fi

\appendix

\section*{Appendix (Table of Contents)}
\startcontents[appendix]
\printcontents[appendix]{}{1}{\setcounter{tocdepth}{2}}

\clearpage
\clearpage

\section*{Appendix}
In the appendix, we provide additional background on grasps and prior work (\cref{supp:sec:background}), and describe our grasp representation and taxonomy (\cref{supp:sec:representation_details}).
We also provide details on our methodology 
(affordance field in \cref{supp:sec:method:affordance_field}, grasp synthesis in \cref{supp:sec:method:grasp_synthesis},  body motion synthesis in \cref{supp:sec:method:body_motion_synthesis}, and deformable hand model in 
\cref{supp:sec:method:hand_simulation}), 
dataset statistics (\cref{supp:sec:dataset_details}), 
experimental details (\cref{supp:sec:experiment_details}), additional experiments (\cref{supp:sec:additional_experiments}), and our annotation interfaces (\cref{supp:sec:annotation_interfaces}).

\mypara{Notation.} In this supplement, we provide details of various energy terms (typically denoted by $E$) and loss formulations. We provide a summary of commonly used symbols below.

\begin{tabular}{c|c}
\midrule
  $\mathbf{n}(\mathbf{x})$ & normal at point $\mathbf{x}$ \\
  $\angle(\mathbf{a},\mathbf{b})$ & angle between $\mathbf{a}$ and $\mathbf{b}$\\ 
  $[v]_+ = \max(0,v)$ &  the positive part of $v$\\
  $\|\mathbf{a}\|$ &  the L2 norm of $\mathbf{a}$\\
\bottomrule
\end{tabular}

During optimization, we use the hinge loss or the squared hinge loss to penalize violation of inequalities (\eg loss of $[f(a)-b]_+$ for upper bounding $f(a) \le b$).  The   squared hinge loss (\eg $[f(a)-b]_+^2$) provides a smoother, differentiable objective that is more well suited for use with gradient-based optimizers such as AdamW.
We use regular squared error loss for equality constraints (\eg $\|f(\mathbf{a}) - \mathbf{b}\|^2$ for optimizing $f(\mathbf{a}) = \mathbf{b}$).

\section{Background and Prior Work}
\label{supp:sec:background}

\subsection{Prior Datasets Analysis}
\label{supp:sec:prior_data_analysis}
ARCTIC is better due to specifics of object capturing (e.g., tabletop setup).
While TRUMANS is also captured in occlusion-free scenes, the objects in real world during capture do not match the models in released scenes, which is indicated by low on part percentage.
We find that ParaHome meshes are low quality.
After applying agentic remeshing, metrics remain similar, while allowing to serve as a higher quality ground truth geometry for the baselines.

\subsection{Grasp modeling}
\label{supp:sec:grasp_modeling}

There is a rich body of work on taxonomizing grasps~\cite{Schlesinger1919,napier1956prehensile,cutkosky1989grasp}.
The GRASP taxonomy~\cite{feix2015grasp} compiles the prior taxonomies in the shared hierarchy, as it is the most complete to date, we initialize our taxonomy from it.
Alongside taxonomies, some works concentrated on grasp abstraction.
For instance, using virtual fingers~\cite{arbib1985virtualfingers} and oppositions between them~\cite{iberall1987oppositions} to characterize commonalities in constructing the grasps.
Our work adapts these concepts and shows that they are sufficiently powerful to be incorporated in analytical grasp synthesis.

\section{Representation Details}
\label{supp:sec:representation_details}

Our pipeline relies on a taxonomy of and structural abstractions of grasps to constrain the search and optimization space, similar to Dexonomy~\cite{chen2025dexonomy}.
In particular, we follow the categorization of the grasps and the structural elements identified by the prior work, instantiating them computationally as \textit{grasp templates}.
We \textit{expand the taxonomy} with grasps commonly observed in egocentric videos but missing from prior taxonomies.
Finally, we specify the grasps admissible for each interaction in \textit{interaction schema}.

\mypara{Grasps.} 
To model grasps we use the concept of \textit{virtual fingers}~\cite{arbib1985virtualfingers}: parts of the hand (e.g., phalanx, regions of the palm) that act together as a unit by applying force in the same direction.
We differentiate between \textit{prehensile} and \textit{non-prehensile} hand configurations.
\textit{Prehensile} grasps seizes the object stably within the hand~\cite{napier1956prehensile}.
In contrast, 
\textit{non-prehensile} hand configurations act on the object via pushing or pulling without grasping.
The basic building blocks of prehensile grasps are \textit{oppositions}~\cite{iberall1987oppositions} -- pairs of virtual fingers opposed to each other.
This requires contact points on the surface of the object to be antipodal, \ie, the line between contacts lies within the friction cones~\cite{nguyen1988forceclosure}.
Non-prehensile configurations do not feature oppositions as they do not require seizing the object.

\begin{figure*}[t]
\centering
\includegraphics[width=\textwidth]{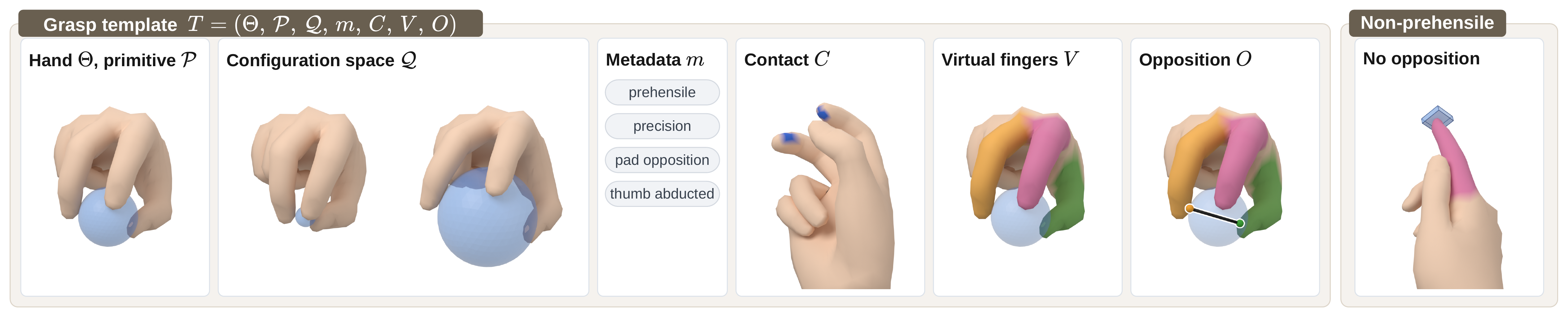}
\caption{\textbf{Grasp template.} We use a grasp template $T$ to represent grasps. Each grasp template $T = (\Theta, \mathcal{P}, \mathcal{Q}, m, C, V, O)$ specifies the hand shape $\Theta$, primitive shape $\mathcal{P}$, a configuration space of the grasp $\mathcal{Q}$ (specifying how the grasp accommodate shape and size variations in the part being grasp), taxonomic metadata $m$, and annotations describing the semantics of the grasp: contact geometry $C$, virtual finger assignments $V$, and oppositions $O$.
Note that for non-prehensile hand configurations, there are no oppositions of virtual fingers.
}
\label{fig:representation_figure}
\end{figure*}

\mypara{Grasp templates.} 
We represent hand configurations computationally as \emph{grasp templates}, consisting of a hand shape $\Theta$, primitive shape $\mathcal{P}$, a configuration space of the grasp  $\mathcal{Q}$, taxonomic metadata $m$, and annotations describing the semantics of the grasp: contact geometry $C$, virtual finger assignments $V$, and oppositions $O$:
\[T = (\Theta, \mathcal{P}, \mathcal{Q}, m, C, V, O).\] 
We instantiate $\Theta$ with a MANO~\cite{romero2017mano} hand shape. 
Other hand shapes such as a dexterous robot hands or parallel grippers can be used instead (\cref{sec:exp:robot_demo}).
Additionally, we provide grasp templates retargeted to CRAFT~\cite{lin2026craft} hand.

Following the common practice of defining the grasps against the primitives~\cite{feix2015grasp}, we define a primitive $\mathcal{P} \in \{\texttt{cuboid}, \texttt{sphere}, \texttt{cylinder}\}$.
Our primitives are parametric, which allows us to define the size ranges for the primitive and corresponding grasp configurations are derived via optimization to the resized primitive. 
This constitutes the grasp's configuration space $\mathcal{Q}$.
The taxonomic metadata $m$ holds the information about prehension status, thumb positioning (\ie, abducted or adducted).

\mypara{Grasp Taxonomy.} We build a taxonomy of grasps with corresponding grasp templates that we use for synthesis.
Our taxonomy includes a computational representation of grasps using grasp templates, egocentric video frames observing the grasps, specification of the action taking place in the frames, and categorization of the grasps following prior works~\cite{feix2015grasp,liu2014actiontaxonomy}.
See \cref{supp:sec:taxonomy_details} for details.

Our taxonomy extends the GRASP taxonomy~\cite{feix2015grasp} with a set of new grasps we observe in egocentric videos~\cite{peng2026egofun3d,grauman2024egoexo4d}.
The GRASP taxonomy~\cite{feix2015grasp} systematically analyzed 22 grasp taxonomies from prior work to identify 33 grasp types (we include 32 in our taxonomy).
We find that GRASP does not include common hand configurations observed in real egocentric videos from EgoFun3D~\cite{peng2026egofun3d} and EgoExo4D~\cite{grauman2024egoexo4d}.
We expand the taxonomy with 20 additional observed hand configurations, including 6 non-prehensile, for a total of 52 grasp types.
For each grasp type, we fit a MANO hand model interacting with a primitive.
See \cref{supp:sec:taxonomy_construction_details} for details.  

We further enhance the taxonomy by linking annotated video snippets with example interactions to the grasp types.
To do so, we annotate keyframes from egocentric videos~\cite{peng2026egofun3d,grauman2024egoexo4d} with the grasp being performed.
We annotate the action taking place, the object category and part (using  Artiverse~\cite{iliash2026artiverse} labels), to obtain an interaction schema mapping (e.g., `opening the oven door').
See \cref{supp:sec:video_annotation} for details.
In total, we annotate 201 keyframes, covering 32 of 52 grasps in the taxonomy, across 16 object categories and 34 distinct parts.

\mypara{Interaction schema.} For grasping specific object parts, we need to develop a schema that indicates for each interaction type (e.g., `open furniture door', `close oven door') what grasps are typical.
We call these \textit{interaction schemas}.
We populate the admissible grasps from the annotated keyframes for the interaction, borrow from related interactions or assign them manually.
We implement each interaction schema as a graph of the code modules that specifies the set of admissible grasps and the high-level plan for motion. 
The interaction schema serves as a reusable skill that can be called during articulation synthesis based on object category, part type and action.
See \cref{supp:sec:interaction_schema_details} for details.

\subsection{Taxonomy details}
\label{supp:sec:taxonomy_details}
\begin{figure*}[t]
\centering
\includegraphics[width=\textwidth]{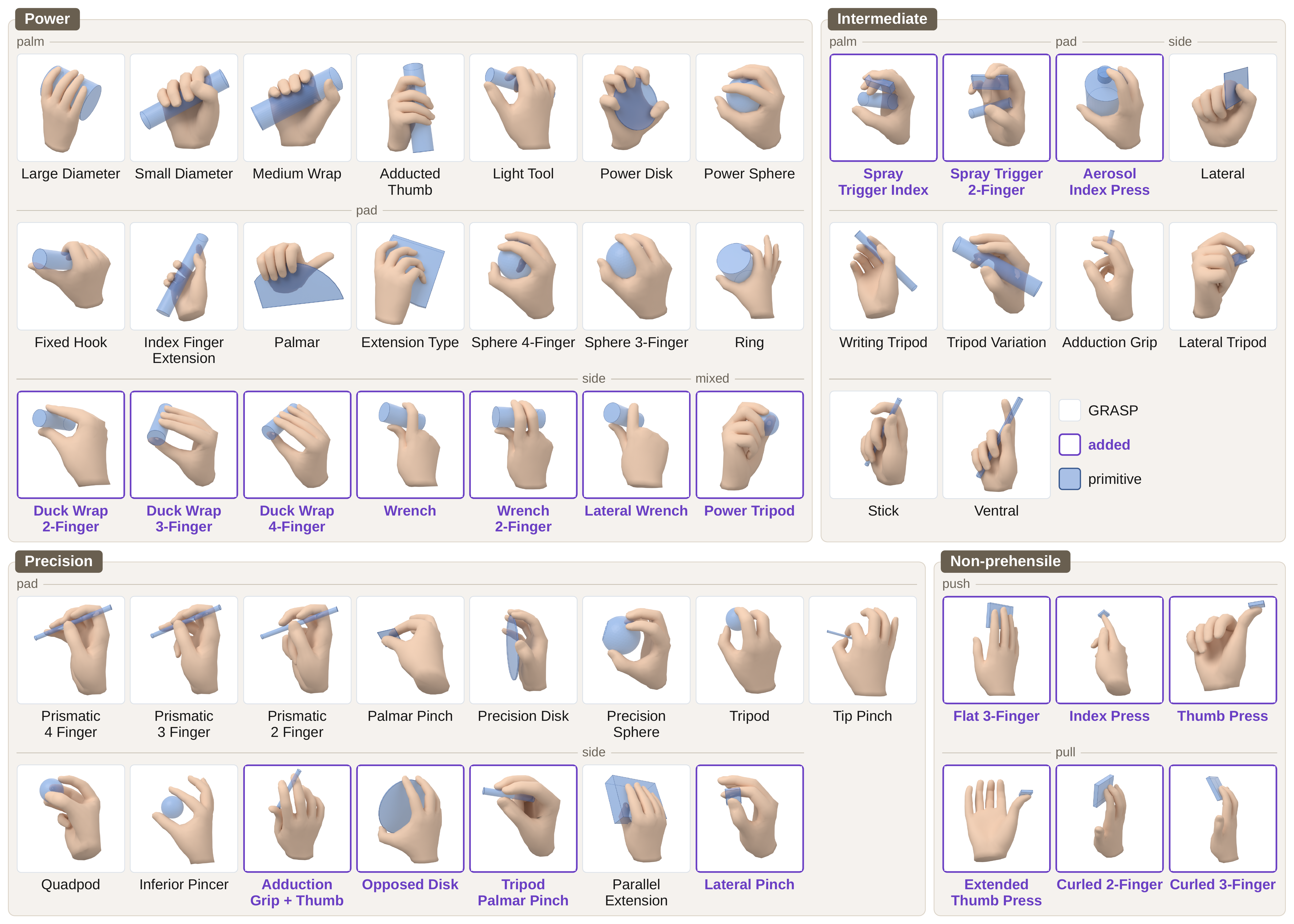}
\caption{\textbf{Our Grasp Taxonomy.} We start with 32/33 of the grasp types identified in GRASP~\cite{feix2015grasp}, and augment it with 20 additional grasp types (purple) we identify in egocentric videos~\cite{grauman2024egoexo4d,peng2026egofun3d} of interactions with common articulated objects.  The grasps are categorized based on the coarse grasp type (power, intermediate, precision) for prehensile grasps, and we add 6 non-prehensile grasps.  Each of the grasps in our taxonomy is associated with a MANO hand mesh~\cite{romero2017mano} interacting with a primitive (blue).}
\label{fig:taxonomy_figure}
\end{figure*}

The grasps in the GRASP taxonomy are categorized based on the coarse grasp type (power, intermediate, precision), virtual fingers, thumb position (abduction, adduction), and opposition type.
For our taxonomy, we omit the \texttt{Distal Type} grasp which is specialized for scissors, and keep the other 32 grasp types.
As our taxonomy also features non-prehensile configurations, we categorize them into press or pull, based on the force direction relative to the shoulder, following prior work~\cite{liu2014actiontaxonomy}.
We show our full grasp taxonomy in \cref{fig:taxonomy_figure}.

\subsection{Taxonomy construction details.}
\label{supp:sec:taxonomy_construction_details}
For each grasp type in GRASP, we take the original released meshes\footnote{\url{http://grasp.xief.net/documents/Grasps_2015_sorted.rar}} of sample hand-primitive interaction with available hand-primitive segmentation.
We fit MANO hand models to the hand meshes and parameters to the primitives via differentiable optimization.
The optimization may result in mismatch between the hand size and shape after optimization.
We correct the hand shapes manually to ensure proper contact. 
Finally, we label each hand-primitive interaction with the semantic components of our grasp template (virtual finger $V$, contact geometry $C$, opposition pairs $O$) using a custom interface  (see \cref{supp:sec:grasp_templates_annotation}).

We find that GRASP taxonomy does not include all common hand configurations observed in real egocentric videos from EgoFun3D~\cite{peng2026egofun3d} and EgoExo4D~\cite{grauman2024egoexo4d}.
We expand the taxonomy with 20 additional observed hand configurations, including 6 non-prehensile.
Whenever a new grasp is observed, we first register the hand in the frame using Aria Machine Perception Services~\cite{engel2023aria} or HaWoR~\cite{zhang2025hawor} and pick whichever is better.
Then, we copy the MANO parameters and initialize a new template in our grasp annotation interface: adding a primitive, refining the finger positions, taxonomizing and annotating grasp abstraction parameters.

\subsection{Interaction schema details}
\label{supp:sec:interaction_schema_details}

\begin{figure*}[t]
\centering
\includegraphics[width=\textwidth]{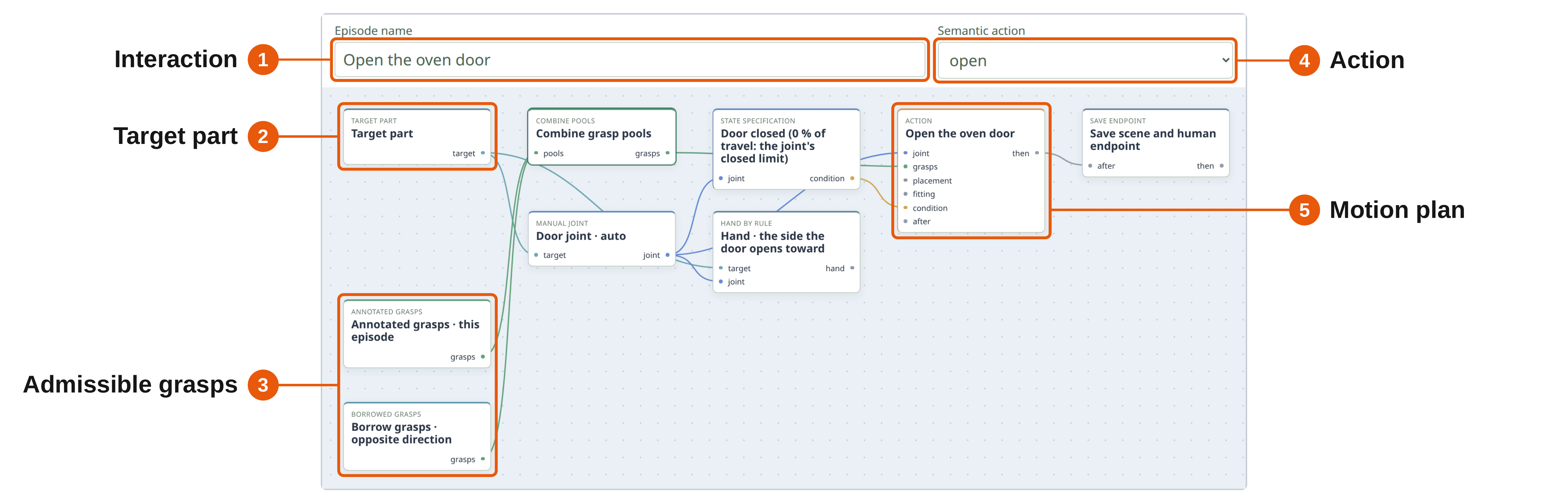}
\caption{\textbf{Interaction schema annotation.}  We use a visual programming interface to specify interaction schemas. Through the interface, we specify the interaction name (1), the target part (2), the set of admissible grasps (3), the action verb (4), and the motion plan (5) that breaks down the motion into a sequence of steps. 
The schema can be manually added by a person, or specified by an agent.}
\label{fig:interaction_schema_figure}
\end{figure*}

Interaction schemas specify how to execute the trajectories.
They are defined per interaction, per part type of each category with a few exceptions.
Each scheme is represented a graph of reusable modules of our pipeline, where each module supplies a piece of information about the interaction, \eg, which grasps are admissible, how far to move then part, order of movements.
At inference time of our pipeline, an appropriate interaction schema is retrieved and a single interpreter runs the schema on a given object.
\Cref{fig:interaction_schema_figure} is an example schema for opening an oven door.
This section details the components of the schema, their creation and summarizes the schema library.

\mypara{Target part. } The target part is the part that the interaction moves, given by its Artiverse~\cite{iliash2026artiverse} label.
A schema can additionally include geometric and kinematic heuristics classifying the subtype of the part (\eg, knob-like or lever-like faucet switch), which condition the types of admissible grasps.
Schemas are allowed to be defined for a range of target parts.
For example, all furniture categories share the same schema for opening the door.

\mypara{Admissible grasps. } Admissible grasps specify which grasps do people use for interacting with a particular part.
These grasps come from three sources: the keyframes annotated from the egocentric videos (\cref{supp:sec:video_annotation}), grasps borrows from related interactions (\ie, same part and opposite action or from related categories), and the grasps assigned manually relying on the common knowledge.

\mypara{Action. } The action specifies the joint to be moved, the state at the start of manipulation and the amount to move.
For most schemas, the amount of motion is a range, from which we sample uniformly for each interaction. 
For example, we open revolute furniture doors to $30$--$90^\circ$, pull drawers to $40$--$100\%$ of their travel, and turn knobs by $30$--$90^\circ$.
Parts with two states, such as switches and lids that lift off, move over their full range.

\mypara{Motion plan. } The motion plan is the sequence of steps the body performs.
For most of the objects we use the same plan of approaching the object, reaching, grasping, manipulating the part and releasing it.
A schema can replace this default plan with a custom module.
For example, in the schema for opening a bottle the left hand picks up and holds a bottle, while the right hand unscrews the cap in several rotations and moves the cap away.
Such custom plans also specify particular key pose requirements and trigger the pipeline in the required order (\ie, running grasp synthesis multiple times).

\mypara{Adding new schemas. } Adding new schemas can be done manually using the interface (\cref{fig:interaction_schema_figure}), or by an agent.
In case the existing modules are not sufficient, agents are used to extend the modules library. 

\mypara{Schema library. } We use a total of 65 schemas to generate \dataset.
The furniture categories share a total of 4 schemas (opening and closing the doors and drawers).
Admissible grasps can come from multiple sources per schema, as such: 26 use grasps from annotated keyframes, 18 borrowed grasps and 47 use manually assigned grasps.

\section{Affordance field}
\label{supp:sec:method:affordance_field}

\begin{figure*}[t]
\centering
\includegraphics[width=\textwidth]{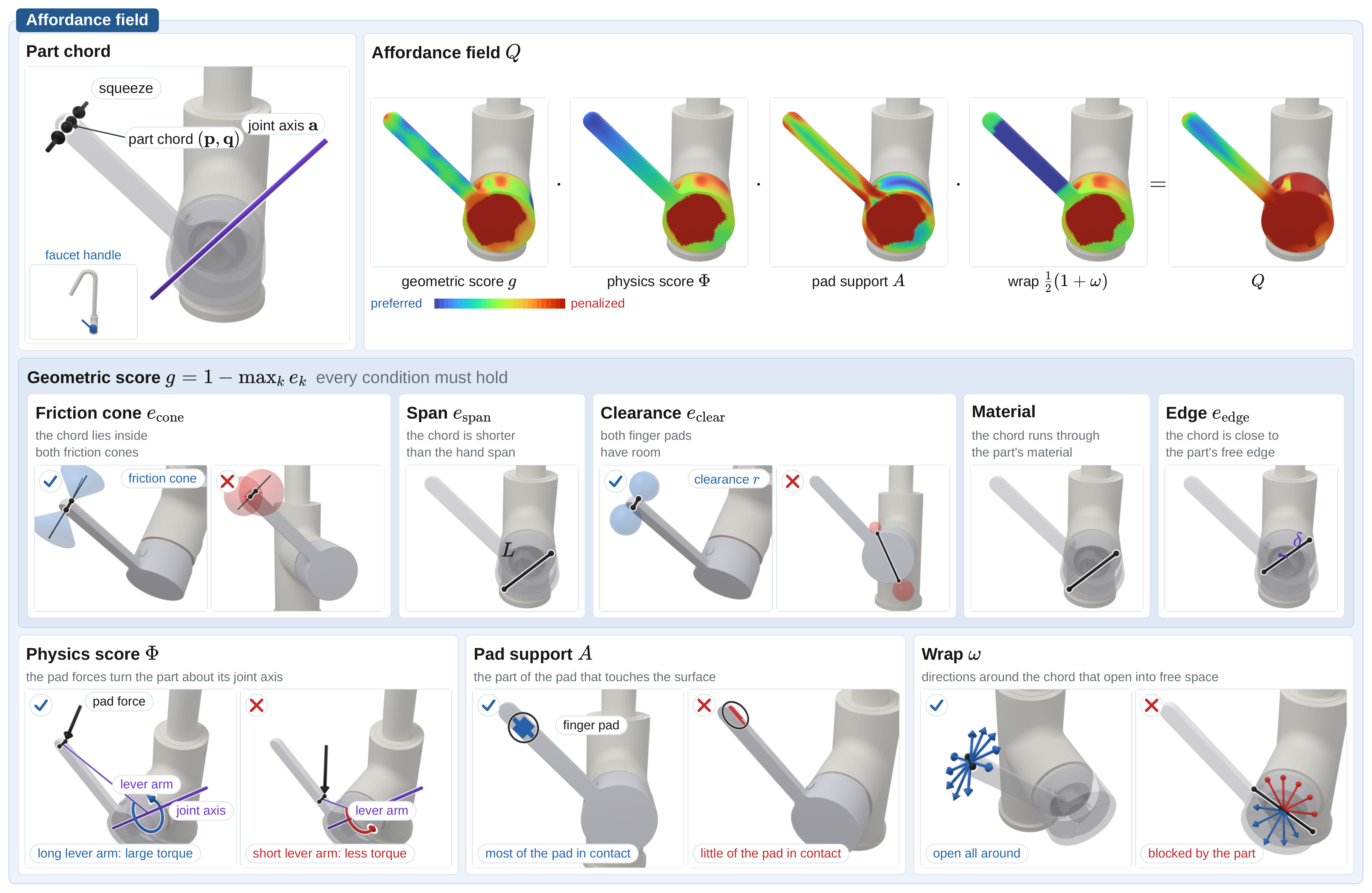}
\caption{\textbf{Affordance field.} The affordance field $Q$ scores the part chords $(\mathbf{p}, \mathbf{q})$ of a part, here a faucet handle with joint axis $\mathbf{a}$, by combining the geometric score $g$, the physics score $\Phi$, the pad support $A$ and the wrap $\omega$ (top).
The geometric score requires a chord to satisfy five conditions (middle).
For each term, we show a chord that satisfies it and a chord that violates it.
The fields are colored by the rank over the chords of the part, from preferred (blue) to penalized (red).}
\label{fig:affordance_field_figure}
\end{figure*}

\begin{figure*}[t]
\centering
\includegraphics[width=\textwidth]{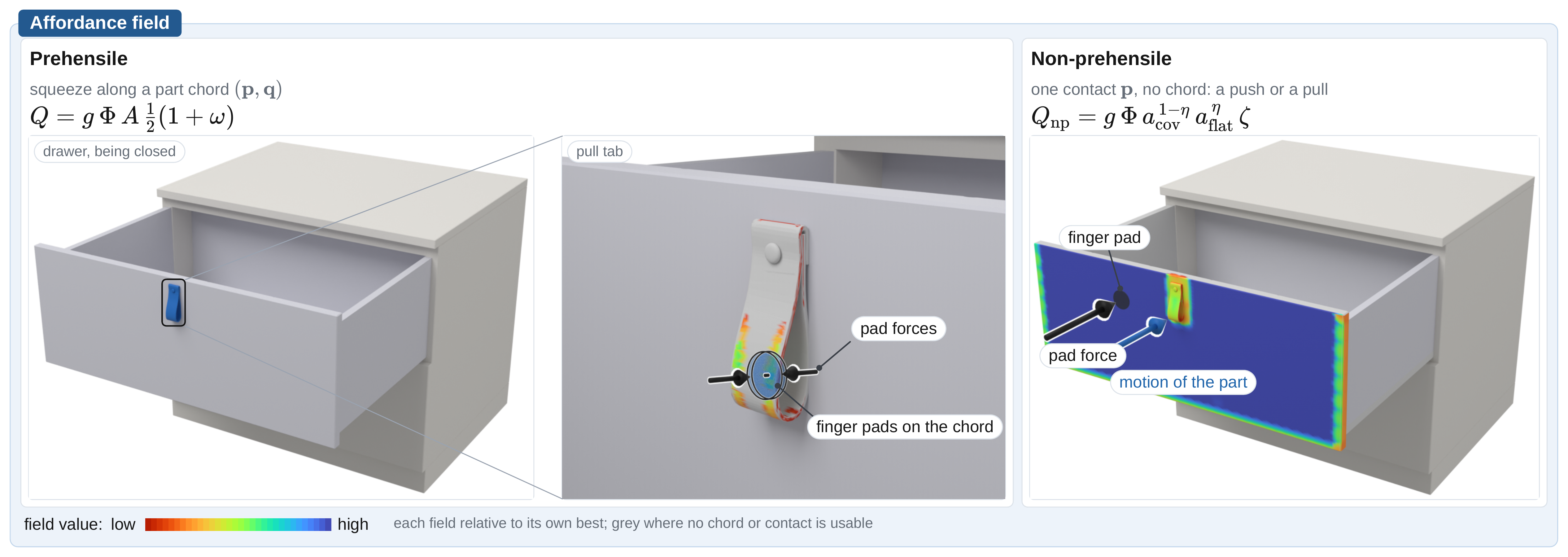}
\caption{\textbf{Prehensile vs non-prehensile affordance fields.} We show the prehensile and the non-prehensile affordance field for closing a drawer.
The prehensile field scores part chords squeezed by two finger pads, here on the pull tab (left).
The non-prehensile field scores a single contact that pushes the part, here on the drawer front (right).
}
\label{fig:nonprehensile_figure}
\end{figure*}

The \emph{affordance field} assigns each point $\mathbf{p}$ on the surface $\mathcal{S}$ a score for the quality of the grasp achievable with one of the contacts at $\mathbf{p}$.  
\Cref{fig:affordance_field_figure} visualizes the affordance field and shows how it is computed.
We define the affordance field separately for prehensile (\cref{supp:sec:method:affordance:prehensile}) and non-prehensile grasps (\cref{supp:sec:method:affordance:non_prehensile}).  See \cref{fig:nonprehensile_figure} for examples of the affordance field for the two types of grasps.
To compute the affordance field, we first introduce some key concepts.

\mypara{Part chords.} Part chords connect two points on the part that are expected to be squeezed (\cref{fig:affordance_field_figure}, top left).
Given a point $\mathbf{p}$ on an object's surface $S$, we use raycasting (within a small cone) to identify candidate part chords $(\mathbf{p}, \mathbf{q}')$ where $\mathbf{q}'$ is endpoint on the other side of the the object.
To identify the candidate part chords, we cast 13 rays for each point $\mathbf{p}$: one along the inward normal, six at $15^\circ$ and six at $30^\circ$ around it. For each ray we find the first point $\mathbf{q}'$ where the ray leaves the part's material into the reachable free space $\mathcal{R}$.
Each candidate part chord is given a geometric score $g(\mathbf{p}, \mathbf{q}')$ (\cref{eq:geometric_score}) and we select the best $\mathbf{q} = \argmax_{\mathbf{q}'} g(\mathbf{p}, \mathbf{q}')$ to obtain a single optimal part chord $(\mathbf{p}, \mathbf{q})$ for each point $\mathbf{p}$.

\mypara{Clearance.} 
We want to ensure that there is sufficient clearance for manipulating the object part.
To do so, we first determine the free space around the object that the hand can reach from outside of the object, and then measure the room for fingerpads at each surface point.
To facilitate quick measurements, we approximate the hand thickness by balls of decreasing size, \ie, the forearm ($30\text{mm}$ radius), the palm ($15\text{mm}$), the fingers ($8\text{mm}$) and the fingertips ($3$--$7\text{mm}$). 
For instance, we begin by finding the space from outside of the object where the forearm ball fits, this determines possible space for the forearm.
We then continue from the space reachable by the forearm to find the space for the palm with the palm ball sweep, limited to up to $100\text{mm}$ away from the forearm space (modeling the length of the plam).
Similarly, for the fingers and the fingertips (within $75\text{mm}$ and $10\text{mm}$ away from the previous space respectfully).
We use $\mathcal{R}$, the reachable space, to denote the space reachable in this way.

At a point $\mathbf{x}$ with an outward normal $\mathbf{n}(\mathbf{x})$, we define the \textit{clearance} as the largest ball $\mathcal{B}(\mathbf{c},r)$ up to a pad size ( $r_{\text{pad}} = 8\text{mm}$) that could touch the surface and lies in $\mathcal{R}$.
We define clearance $r$ around point $\mathbf{x}$ as 
\begin{equation}
r(\mathbf{x})=\max\big\{\,r\le r_{\text{pad}} : \mathcal{B}\big(\mathbf{x}+r\,\mathbf{n}(\mathbf{x}),\,r\big)\subset\mathcal{R}\,\big\}.
\label{eq:clearance}
\end{equation}

\subsection{Prehensile grasps}
\label{supp:sec:method:affordance:prehensile}

\mypara{Prehensile affordance field.} The \emph{affordance field} for a point $\mathbf{p}$ specifies the quality of a grasp that is positioned at that point.  It is computed over the part's geometry, and captures how well the a grasp at that point, can squeeze the part can be squeezed and drive the motion.   
We model it as:
\begin{equation}
\begin{aligned}
Q(\mathbf{p}) = g(\mathbf{p}, \mathbf{q})\,\Phi(\mathbf{p},\mathbf{q})\,A(\mathbf{p},\mathbf{q})\,\tfrac12(1+\omega(\mathbf{p}, \mathbf{q})),
\end{aligned}
\label{eq:chord_quality_supp}
\end{equation}
where $\mathbf{q}$ corresponds to the part chord $(\mathbf{p},\mathbf{q})$ that has the best geometric score $g(\mathbf{p},\mathbf{q}).$
The affordance field combines the geometric score $g$ (\cref{eq:geometric_score}), the physics score $\Phi$ (\cref{eq:task_wrench}), the \emph{pad support} $A$ (\cref{eq:pad_support}) and the \emph{wrap} $\omega$ (\cref{fig:affordance_field_figure}, top right).
We detail how each of these is computed below.

\begin{figure*}[t]
\centering
\includegraphics[width=\textwidth]{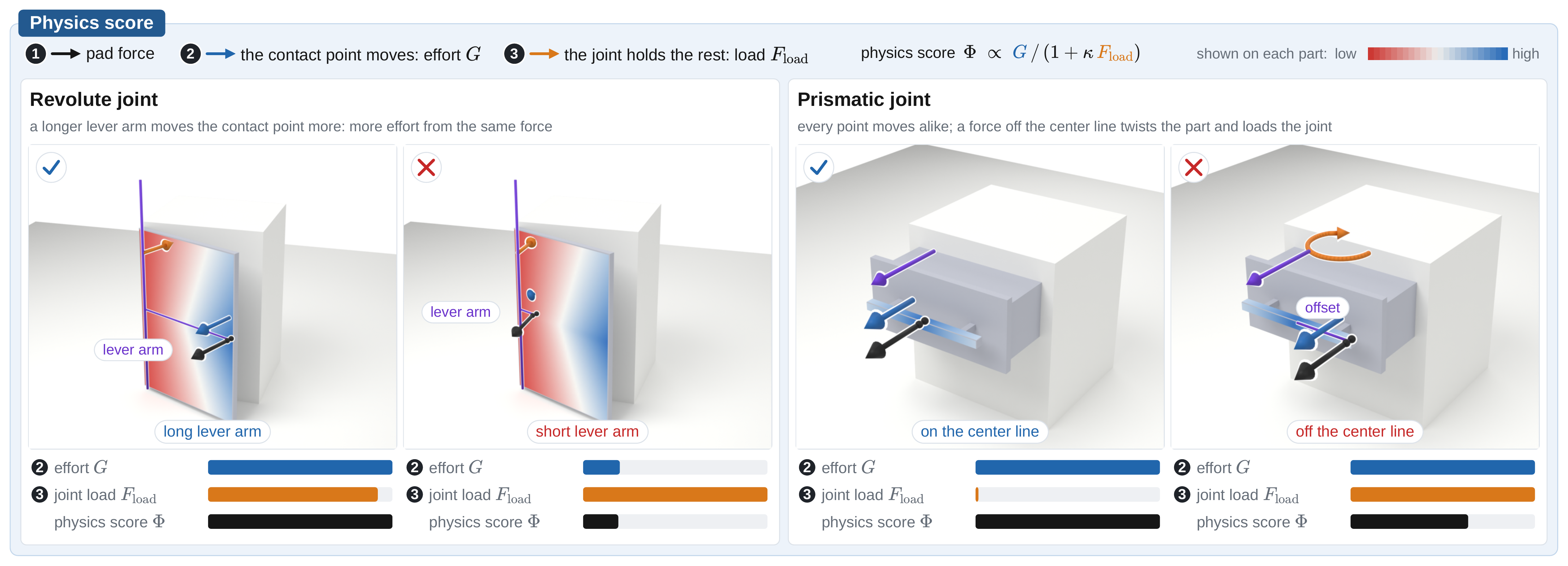}
\caption{\textbf{Physics score for the affordance field.} The physics score $\Phi$ rewards the effort $G$ that the pad force puts into the motion of the part, and penalizes the load $F_{\text{load}}$ that the joint has to hold.
For a revolute joint, a contact far from the joint axis has a longer lever arm and produces more effort from the same force (left).
For a prismatic joint, every point moves alike, and a force off the center line loads the joint with a moment (right).
The parts are colored by the physics score (blue high, red low).}
\label{fig:physics_score_figure}
\end{figure*}

\begin{table*}[t]
    \centering
    \caption{
    Summary of force and torque (moment) terms for revolute and prismatic joints.
    }
    \begin{tabular}{@{\extracolsep{\fill}}lcccc@{}}
    \toprule
    & movement & velocity $\mathbf{v}(\mathbf{x})$ & $F_\text{held}$ & $M_\text{held}$ 
    \\
    \midrule
    revolute & rotation around $\mathbf{a}$, center $\mathbf{c}$ & $\mathbf{a}\times(\mathbf{x}-\mathbf{c})$ & $\lVert\mathbf{F}\rVert$ & $\lVert(\mathbf{I}-\mathbf{a}\mathbf{a}^{\top})\mathbf{M}\rVert$ \\ 
    prismatic & slide along $\mathbf{a}$ & $\mathbf{a}$ & $\lVert(\mathbf{I}-\mathbf{a}\mathbf{a}^{\top})\mathbf{F}\rVert$ & $\lVert\mathbf{M}\rVert$ \\
    \bottomrule
    \end{tabular}
    \label{tab:task_physics}
\end{table*}

\mypara{Geometric score.} We evaluate the geometric score of each chord $(\mathbf{p}, \mathbf{q})$ by checking whether the chord satisfies the following conditions (\cref{fig:affordance_field_figure}, middle):
(i) are within their friction cones of half-angle $\varphi = \arctan\mu$ ($\mu = 0.85$);
(ii) the chord's length is within the comfortable bounds (less than $\ell_0 = 70\text{mm}$) and the maximum hand span ($\ell_1 = 100\text{mm}$; might differ from the achievable grasp chords based on the annotated hand configuration space $\mathcal{Q}$, used for hand-agnostic, quick check);
(iii) both pads have sufficient clearance (more than the smallest usable clearance $r_{\min} = 3\text{mm}$);
(iv) the chord runs through the part's material; and
(v) the chord's midpoint is sufficiently close to the part's free edge ($[\delta_0, \delta_1] = [20\text{mm}, 50\text{mm}]$, chosen to model the thumb's reach).
For each candidate chord from $\mathbf{p}$ to $\mathbf{q}$, let the length of the chord be given by $L=\lVert\mathbf{q}-\mathbf{p}\rVert$ and the direction $\mathbf{u}=(\mathbf{q}-\mathbf{p})/L$.
\begin{equation}
\begin{aligned}
e_{\text{cone}} &= \max\big(\angle(\mathbf{u},-\mathbf{n}_p),\ \angle(\mathbf{u},\mathbf{n}_q)\big)/\varphi,\\
e_{\text{span}} &= (L-\ell_0)/(\ell_1-\ell_0),\\
e_{\text{clear}} &= \max_{\mathbf{x}\in\{\mathbf{p},\mathbf{q}\}}\big(r_{\text{pad}}-r(\mathbf{x})\big)/\big(r_{\text{pad}}-r_{\min}\big),\\
e_{\text{mat}} &= 0 \text{ if the chord runs through material, } 1 \text{ otherwise},\\
e_{\text{edge}} &= (\delta-\delta_0)/(\delta_1-\delta_0).
\end{aligned}
\label{eq:usability}
\end{equation}
Candidate chords are scored by the smallest worst violation of the conditions (i)--(v), and the best one is kept.
The chord's \emph{geometric score} is taken over the five condition:
\begin{equation}
g=1-\max_k e_k.    
\label{eq:geometric_score}
\end{equation} 
It is the score after considering the worst penalty over all five conditions, and the chord is unusable if $g=0$.

\mypara{Physics score.} We model how well the squeeze along the part chord can drive the known motion of the part (see \cref{fig:physics_score_figure}).
To do so, we model the movement of the part and the force that is applied to it (see \cref{tab:task_physics}).
Assume the finger pads apply forces $\mathbf{f}_p$ and $\mathbf{f}_q$ at points $\mathbf{p}$ and $\mathbf{q}$ respectively. Each force lies within the \textit{friction cone} of its contact, \ie, within the angle $\varphi$ of the surface normal, so that the pad does not slip.
Then, for velocity $\mathbf{v}(\cdot)$, the amount of effort put into the motion by the pads is $G=\mathbf{f}_p\cdot\mathbf{v}(\mathbf{p})+\mathbf{f}_q\cdot\mathbf{v}(\mathbf{q})$ per newton of squeeze (either torque around the rotation axis or force along the translation axis).
The net force on the joint is then $F=\lVert\mathbf{f}_p+\mathbf{f}_q\rVert$ with net torque (moment) $\mathbf{M}=\sum_{\mathbf{x}\in\{\mathbf{p},\mathbf{q}\}}(\mathbf{x}-\mathbf{c})\times\mathbf{f}_{\mathbf{x}}$ around the center $\mathbf{c}$ of the moving part (for a revolute joint, the point of the axis at the middle of the part). 

A revolute joint lets the part turn about $\mathbf{a}$, so the joint holds the whole force and the moment orthogonal to the axis, $F_{\text{held}}=\lVert\mathbf{F}\rVert$ and $M_{\text{held}}=\lVert(\mathbf{I}-\mathbf{a}\mathbf{a}^{\top})\mathbf{M}\rVert$ (\cref{fig:physics_score_figure}, left). 
A prismatic joint lets the part move along $\mathbf{a}$, so the joint holds the force across the axis and the whole moment, $F_{\text{held}}=\lVert(\mathbf{I}-\mathbf{a}\mathbf{a}^{\top})\mathbf{F}\rVert$ and $M_{\text{held}}=\lVert\mathbf{M}\rVert$ (\cref{fig:physics_score_figure}, right). We use these terms to define the load on the joint as  $F_{\text{load}}=F_{\text{held}}+M_{\text{held}}/l$, where  $l$ is the moving part's half-extent along the axis.

The physics score $\Phi$ of the chord combines the effort $G$, the load on the joint $F_{\text{load}}$, and two discounts:
\begin{equation}
\begin{aligned}
\Phi=\frac{1}{Z}\;&\frac{G}{1+\kappa\,F_{\text{load}}}\,\big(1-\eta\,(1-1/S)\big)\\
&\cdot\textstyle\prod_{\sigma}\min\big(1,F_{\text{grip}}\,G_\sigma/E_\sigma\big).
\end{aligned}
\label{eq:task_wrench}
\end{equation}
The first factor is a normalization term so that $\Phi\in[0,1]$, where $Z$ is the largest score value over all chords.
The second factor rewards effort $G$ and penalizes the load on the joint, $F_{\text{load}}$, where $\kappa$ is a weight on the load.
The third factor is a frictional discount.  It discounts by a fraction $\eta\in[0,1]$ of the effort that is carried by friction (0 when the pads push the part along the motion, 1 when it is moved only by friction), additionally accounting for a safety multiplier $S=1.5$ so that the hand squeezes with $S$ times the pad force required to maintain the sufficient friction.
The fourth factor accounts for the weight of the part. For instance, the hand may have to counter the weight resisting the motion ($\sigma=1$) or the weight driving the motion ($\sigma=-1$). $E_\sigma$ is the largest effort that the weight requires over the motion, and $G_\sigma$ is the largest effort per newton of squeeze that the pads can apply in that direction, \ie, the largest value of $\sigma G$ over the pad forces within friction cones. 
A comfortable grip force $F_{\text{grip}}=8\text{N}$ thus applies at most an effort of $F_{\text{grip}}G_\sigma$, and $F_{\text{grip}}G_\sigma/E_\sigma$ is the fraction of $E_\sigma$ that a comfortable grip covers.
For the full discount, we take the product of the fraction (capped at 1) over the directions with $E_\sigma>0$.
This allows us to model the preference of grasps positions that provide more leverage to the hand and require less effort to drive the motion, which humans are naturally biased towards.

\mypara{Pad support.}
The pad support $A$ gives a measure of the amount of support provided for the finger pads (\cref{fig:affordance_field_figure}, bottom).  
We approximate each finger pad as a disc, and use the fraction of the disc that is in contact with the part as a proxy for the support provided for that pad.
We define two variants: the coverage $a_{\text{cov}}(\mathbf{x})$ counts all such points of the disk, and the flat support $a_{\text{flat}}(\mathbf{x})$ counts only those where the surface is also nearly coplanar with the pad.  

Coverage $a_{\text{cov}}$ models the cases when the virtual fingers press in the direction opposite to the surface normal, making the area of contact useful for transferring force into motion.
The flat support $a_{\text{flat}}$ models the cases of virtual fingers applying the force while relying on friction, i.e., along the surface, requiring the support region to be sufficiently flat to avoid finger slippage.

The total pad support $A$ is given by the weighted product of the coverage $a_{\text{cov}}$ and flat support $a_{\text{flat}}$ of both pads, with the weight of the flat support controlled by the friction hold fraction $\eta$
\begin{equation}
A(\mathbf{p},\mathbf{q}) = \textstyle\prod_{\mathbf{x}\in\{\mathbf{p},\mathbf{q}\}}\big(a_{\text{cov}}(\mathbf{x})^{1-\eta}\,a_{\text{flat}}(\mathbf{x})^{\eta}\big)^{1/2}.
\label{eq:pad_support}
\end{equation}

\mypara{Wrap term.} The wrap $\omega$ is the fraction of directions around the chord, within the cross-section of the part, that opens into the reachable free space $\mathcal{R}$ (\cref{fig:affordance_field_figure}, bottom right) within $35\text{mm}$.
This term rewards chords that are located on the regions of the part that allow wrap grasps.

\subsection{Non-prehensile hand configurations}
\label{supp:sec:method:affordance:non_prehensile}

From the perspective of our framework, the key distinction of non-prehensile hand configurations is that they do not feature oppositions between virtual fingers and squeezing.
Their counterpart of the affordance field, therefore, scores a single contact region and does not need a chord connecting it with the opposed region (\cref{fig:nonprehensile_figure}).
At a surface point $\mathbf{p}$ with outward normal $\mathbf{n}$, the largest effort that a pad can put into the motion per unit of normal force is $e(\mathbf{p}) = -\mathbf{n}\cdot\mathbf{v} + \mu\lVert\mathbf{v}_t\rVert$, where $\mathbf{v}=\mathbf{v}(\mathbf{p})$ and $\mathbf{v}_t$ is its tangential part.
A contact whose force points away from the person is a \emph{push} and one that points towards the person is a \emph{pull}.

The non-prehensile affordance quality is formulated, akin to the prehensile case (\cref{eq:chord_quality_supp}):
\begin{equation}
Q_{\text{np}}(\mathbf{p}) = g_{\text{np}}(\mathbf{p})\,\Phi_{\text{np}}(\mathbf{p})\,a_{\text{cov}}(\mathbf{p})^{1-\eta}\,a_{\text{flat}}(\mathbf{p})^{\eta}\,\zeta(\mathbf{p}) .
\label{eq:push_quality}
\end{equation}
The geometric score $g_{\text{np}}$ keeps the clearance condition of \cref{eq:usability} for the single pad, and adds a condition on the room for the hand to approach the contact:
\begin{equation}
\begin{aligned}
g_{\text{np}}(\mathbf{p}) &= 1-\max\big(e_{\text{clear}}(\mathbf{p}),\ e_{\text{appr}}(\mathbf{p})\big),\\
e_{\text{appr}}(\mathbf{p}) &= 1-d_{\mathcal{R}}(\mathbf{p})/d_0,
\end{aligned}
\label{eq:push_usability}
\end{equation}
where $d_{\mathcal{R}}(\mathbf{p})$ is the length of the reachable free space $\mathcal{R}$ in from of the contact along the normal $\mathbf{n}$ and $d_0 = 40\text{mm}$.
The physics score $\Phi_{\text{np}}$ is the physics score of \cref{eq:task_wrench} for the single contact force $\mathbf{f}_p$, \ie, with the effort $G=e(\mathbf{p})$ and the load of the single force on the joint, with $Z$ taken over the moving body's usable contacts.
The support under the pad is mixed by the friction share $\eta$ as in \cref{eq:pad_support}.
The factor $\zeta\in(0,1]$ prefers contacts close to torso, modeling the human anatomical bias:
\begin{equation}
\zeta(\mathbf{p})=\exp\big(-(d(\mathbf{p})-d_{\min})/\ell_{\zeta}\big),
\label{eq:torso_factor}
\end{equation}
where $d(\mathbf{p})$ is the distance from the contact to the torso of the body at the stance, $d_{\min}$ is the smallest such distance over the part, and $\ell_{\zeta} = 0.1\text{m}$.

\section{Grasp Synthesis}
\label{supp:sec:method:grasp_synthesis}
\begin{figure*}[t]
\centering
\includegraphics[width=\textwidth]{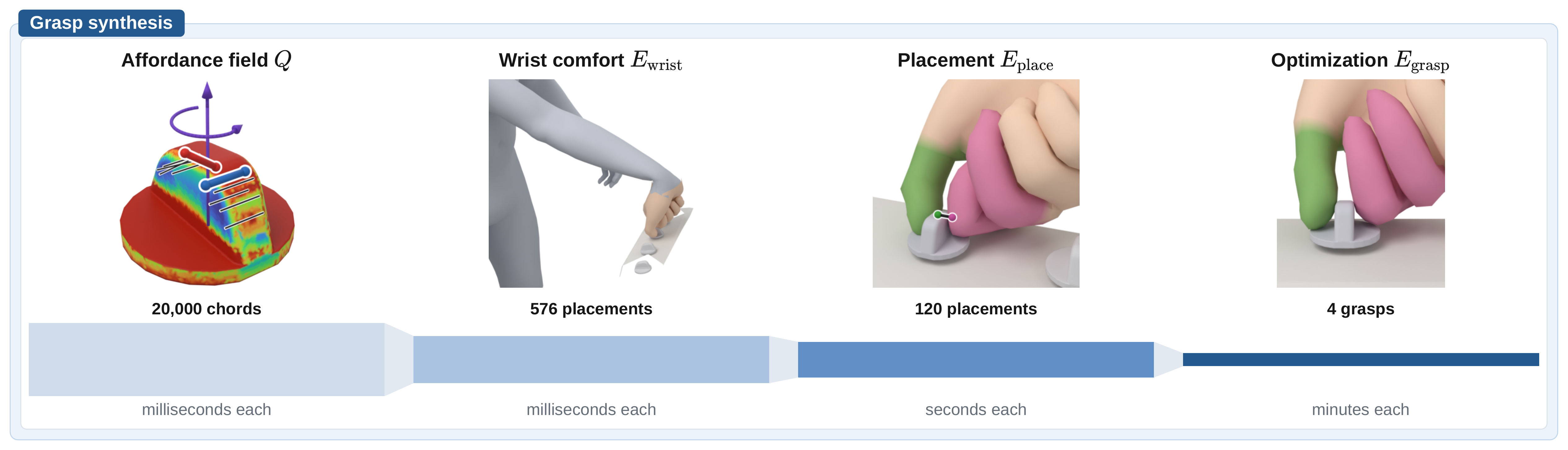}
\caption{\textbf{Grasp synthesis search stages.} We search for grasps in stages, from inexpensive to expensive scores.
The affordance field $Q$ ranks the part chords, the wrist term $E_{\text{wrist}}$ scores the oriented placements of a grasp template at 24 grasp positions, the placement energy $E_{\text{place}}$ scores the placements at 5 seed positions, and the top 4 placements are optimized with $E_{\text{grasp}}$.}
\label{fig:grasp_search_figure}
\end{figure*}

This section provides more details on grasp synthesis (main paper \cref{sec:methodology:grasp_synthesis}).
We describe the wrist comfort model (\cref{supp:sec:method:wrist_cost}), the sampling of grasp positions (\cref{supp:sec:method:grasp_position_sampling}), the scoring of grasp placements (\cref{supp:sec:method:grasp_placement_scoring}), and the grasp optimization (\cref{supp:sec:method:grasp_optimization}).
We show the stages of the search in \cref{fig:grasp_search_figure}.

\subsection{Wrist comfort model}
\label{supp:sec:method:wrist_cost}

The wrist comfort model scores how comfortable a wrist pose is for a body standing at a given stance (\cref{eq:comfort}), which allows us to rank the grasp placements without running IK.
We use a conditional normalizing flow~\cite{durkan2019neural} over wrist positions and rotations, and train it
using maximum likelihood estimation on $143\text{h}$ of motion capture data from SEED~\cite{bonesseed}, AMASS~\cite{mahmood2019amass}, GRAB~\cite{taheri2020grab} and OMOMO~\cite{li2023omomo}.

\mypara{Data and representation. } We use $64684$ clips of $704$ subjects with reliable wrist orientations, processed and split as for the pose prior (\cref{supp:sec:method:pose_prior_details}), and take the frames of both hands.
The model takes the position of the wrist in the frame of the stance, and the orientation of the wrist in the same frame as a rotation vector about the mean orientation of a hanging hand.
Besides the body proportions $\mathbf{b}$, we condition the model on the side of the hand and on whether the feet stand still.

\mypara{Architecture and training. } The flow is composed of 6 autoregressive spline transforms~\cite{papamakarios2017masked,durkan2019neural} with 8 bins each, where each transform is predicted by an MLP with two hidden layers of width 128, for a total of $219\text{k}$ parameters.
During training, we add noise of $1\text{cm}$ to the positions and $2^\circ$ to the rotations.
We minimize the negative log-likelihood of \cref{eq:comfort} using the AdamW~\cite{loshchilov2019decoupled} optimizer with a learning rate of $10^{-3}$ and a batch size of $4096$ for $10000$ steps, and keep the checkpoint with the best validation likelihood.

\mypara{Calibration. } To make the cost interpretable, we convert the cost in nats to a percentile, using the costs of $23900$ validation wrists of standing people as a reference.
Costs of $0$, $5$ and $8$ lie at the 62nd, 95th and 99th percentile.

\mypara{Evaluation. } We evaluate the model on the wrists of the test split (4265 clips of 153 subjects).
The average cost on the test wrists is $-1.34$ nats, close to $-1.39$ on the validation split.
The percentiles, calibrated on the validation split, transfer to the test split where $0.97\%$ of the wrists lie above the 99th percentile.
The cost also grows as the wrist is moved away from its real pose, \ie, moving the test wrists by $20\text{cm}$ forward, outward or up increases the cost by a median of $3.1$, $5.4$, and $3.2$ nats respectively.
Moving the wrist by $40\text{cm}$ outward places $85\%$ of the wrists above the 99th percentile.

\subsection{Grasp position sampling}
\label{supp:sec:method:grasp_position_sampling}

\mypara{Seed ranking.} We sample 24 grasp positions via round robin over families of chords grouped by proximity and orientation.
We then place grasp templates at the candidate positions by aligning the grasp chords with the part chords.
For each template, we consider both ways to align the grasp chord with the part chord.
For each chord, we sample 12 orientations, resulting in a total of $2\times12$ oriented placements.
Each placement is then scored by the wrist term (\cref{eq:wrist}).
We then take the top-scoring candidates (within $\min E_\text{wrist} + 1$), and apply farthest point sampling considering positions and orientation to select 5 diverse seed positions (resulting in $5 \times 2 \times 12$ oriented placements).

\subsection{Grasp placement scoring}
\label{supp:sec:method:grasp_placement_scoring}

For coarse contact, we score the grasp placement (\cref{sec:methodology:grasp_placement}, \cref{eq:place_energy}) using a combination of the following terms:
\begin{equation}
E_{\text{place}} = {} E_{\text{chord}} + E_{\text{wrist}}  
 + E_{\text{gap}} + E_{\text{col}}
 + E_{\text{off}} + E_{\text{size}}
\label{eq:place_energy_supp}
\end{equation}

\mysubpara{Chord term.} $E_\text{chord}$ score the part chord as a function of the articulation field $Q$ (\cref{eq:chord_quality}) and pad support $A$ (\cref{supp:sec:method:affordance_field}, \cref{eq:pad_support}).
$$
E_\text{chord} = \lambda_\text{chord}(1-Q/A) - \log A  
$$

\noindent To convert the affordance field $Q$ into an energy term, we take an area agnostic version of $Q$ (we remove the effect of area by dividing $Q$ by the pad support $A$) and negating it.  
To penalize loss of pad support, we subtract $\log A$.
We control the relative contribution of the two terms with a scaling factor $\lambda_\text{chord}$.
Factoring out $A$ helps to keep the effect of the affordance field $Q$ independent from physics while putting $A$ on log scale allows us to lessen the penalty on the lose of pad support.

\mysubpara{Other terms.} $E_\text{wrist}$ is the wrist energy (\cref{eq:wrist}). The other terms penalize gap in contact and collisions.
\begin{equation}
\begin{aligned}
E_{\text{gap}} &= \lambda_g\,\bar g-\log\Gamma, &
E_{\text{off}} &= \lambda_o\,[\alpha-\alpha_0]_+,\\
E_{\text{col}} &= \textstyle\sum_j\lambda_j\,[h_j-\hat h_j]_+, &
E_{\text{size}} &= z .
\end{aligned}
\label{eq:seat_terms}
\end{equation}

\noindent 
$E_{\text{gap}}$ penalizes the mean gap $\bar g$ between the contact regions annotated in the template and the part, and contact surface that misses the part -- $\Gamma$, the share of the contact surface that lands on the part when cast along its normals.
$E_{\text{col}}$ penalizes the collisions $h_j$ of the hand with the scene, beyond tolerances $\hat h_j$.
As many part meshes are not watertight, we use the generalized winding number~\cite{jacobson2013winding}.
$E_{\text{off}}$ penalizes the drift of the grasp chord from the part chord.
$E_{\text{size}}$ penalizes the violation of the annotated grasp size range, realized through grasp chord length.

\subsection{Grasp optimization}
\label{supp:sec:method:grasp_optimization}

Grasp optimization follows grasp placement and closes the grasp on the part.
We minimize \cref{eq:fit} for the best 4 placements with grasp chords previously aligned and resized to the part chords.

\mypara{Notation. } We denote by $T$ the grasp template (\cref{supp:sec:representation_details}), with oppositions $O$ and contact points $C = \bigcup_f C_f$, where $C_f$ are the contact points on finger $f$, with the palm counted as a finger.
For each contact point $\mathbf{x}$ with hand contact normal $\mathbf{n}_h(\mathbf{x})$, let $\mathbf{x}'$ be the point of the part opposed to $\mathbf{x}$, \ie, with normal $\mathbf{n}_h(\mathbf{x})\cdot\mathbf{n}(\mathbf{x}')<0$, that is both close to $\mathbf{x}$ and well facing $\mathbf{x}$, and let $\rho(\mathbf{x})=\lVert\mathbf{x}-\mathbf{x}'\rVert$ be the contact gap.
For each opposition $o \in O$ we assume that the grasp chord with the ends in $\mathbf{y}_o^1$ and $\mathbf{y}_o^2$ has been matched to a part chord with the ends in $\mathbf{z}_o^1$ and $\mathbf{z}_o^2$.
The contact regions at the two ends of the grasp chord have mean normals $\bar{\mathbf{n}}_o^1$ and $\bar{\mathbf{n}}_o^2$.
All weights and thresholds are listed in \cref{tab:grasp_opt_constants}.

\mypara{Gap term $E_{\text{gap}}$. } This term pulls the contact regions onto the part.
This term is composed of 5 terms -- the first two pull the contact points to the part and the ends of the grasp chord to the ends of the part chord, the next two make the normals of the hand and the part oppose each other, and the last keeps every finger with a contact region in contact:
\begin{equation}
\begin{aligned}
E_{\text{gap}} ={}& \tfrac{\lambda_{\text{gap}}}{|C|}\textstyle\sum_{\mathbf{x}\in C}\rho(\mathbf{x})^2\\
&+\tfrac{\lambda_{\text{gap}}}{2|O|}\textstyle\sum_{o\in O}\sum_{k}\lVert\mathbf{y}_o^k-\mathbf{z}_o^k\rVert^2\\
&+\tfrac{1}{|C|}\textstyle\sum_{\mathbf{x}\in C}\big(1+\mathbf{n}_h(\mathbf{x})\cdot\mathbf{n}(\mathbf{x}')\big)^2\\
&+\tfrac{1}{2|O|}\textstyle\sum_{o\in O}\sum_{k}\big(1+\bar{\mathbf{n}}_o^k\cdot\mathbf{n}(\mathbf{z}_o^k)\big)^2\\
&+\lambda_{\text{touch}}\textstyle\sum_{f}\big[\rho_f-\epsilon_{\text{touch}}\big]_+^2 ,
\end{aligned}
\label{eq:opt_gap}
\end{equation}
where $k\in\{1, 2\}$ denotes both ends of the chords, and
\begin{equation}
\rho_f=\tau\log\tfrac{1}{|C_f|}\textstyle\sum_{\mathbf{x}\in C_f}e^{\rho(\mathbf{x})/\tau}
\label{eq:opt_softmax}
\end{equation}
is a soft maximum of the gaps of finger $f$, so the farthest contact point of each finger is pulled hardest.

\mypara{Collision term $E_{\text{col}}$.} This term penalizes hand-object collisions.
This term is composed of 5 terms -- the first keeps the hand out of the object, the next two keep the hand and the grasped part out of each other, and the last two keep the hand away from the object's other parts:
\begin{equation}
\begin{aligned}
E_{\text{col}} ={}& \lambda_{\text{obj}}\textstyle\sum_{\mathbf{x}\in H}\big[\epsilon_{\text{col}}-\psi(\mathbf{x})\big]_+^2\\
&+\lambda_{\text{part}}\textstyle\sum_{\mathbf{x}\in H}h_P(\mathbf{x})^2\\
&+\lambda_{\text{hand}}\textstyle\sum_{\mathbf{y}\in S_P}h_H(\mathbf{y})^2\\
&+\tfrac{\lambda_{\text{rest}}}{|H|}\textstyle\sum_{\mathbf{x}\in H}c(\mathbf{x})^2\\
&+\lambda_{\text{rest}}\textstyle\max_{\mathbf{x}\in H}c(\mathbf{x})^2 .
\end{aligned}
\label{eq:opt_col}
\end{equation}
In the first term, $H$ are the hand's vertices and face centres, and $\psi(\mathbf{x})$ is the signed distance to the object, positive outside.
In the second term, $h_P(\mathbf{x})$ is the depth of a hand point inside the grasped part, enlarged by the margin $\epsilon_{\text{col}}$, and zero outside.
In the third term, $S_P$ are 4000 points sampled evenly on the part's surface, of which we use those within $15\text{cm}$ of the hand, and $h_H(\mathbf{y})$ is the distance from a sample inside the hand to the nearest point of $H$, and zero outside.
We decide inside and outside by the generalized winding number~\cite{jacobson2013winding}.
The last two terms keep every point of the hand at least $r_{\text{rest}}$ away from the object's other parts.
For a hand point at distance $\psi_{\text{rest}}(\mathbf{x})$ from the other parts, the penalty $c(\mathbf{x}) = [r_{\text{rest}} - \psi_{\text{rest}}(\mathbf{x})]_+$ is zero when the point is far enough and grows as the point comes closer.

\mypara{Offset term $E_{\text{off}}$.} This term keeps the grasp at the placement, by forcing the ends of the grasp chord to stay within the radius $r_{\text{off}}$ of the ends $\mathbf{p}, \mathbf{q}$ of the placement's part chord:
\begin{equation}
E_{\text{off}}=\lambda_{\text{off}}\Big(\big[\lVert\mathbf{y}_1^1-\mathbf{p}\rVert-r_{\text{off}}\big]_+^2+\big[\lVert\mathbf{y}_1^2-\mathbf{q}\rVert-r_{\text{off}}\big]_+^2\Big).
\label{eq:opt_off}
\end{equation}

\mypara{Pose term $E_{\text{pose}}$.} This term keeps the fingers at plausible positions while the fingers are closing on the part.
To do so, we include terms that keeps the overall finger pose natural, the fingers apart from each other, and the opposed contact regions facing each other as at the initial placement:
\begin{equation}
\begin{aligned}
E_{\text{pose}} ={}& \tfrac{\lambda_{\text{tmpl}}}{15}\textstyle\sum_{j}\tfrac12\big\lVert R(\theta_j)-R(\hat\theta_j)\big\rVert_F^2\\
&+\tfrac{\lambda_{\text{pca}}}{45}\big\lVert\Sigma^{-1/2}B^{\top}(\theta-\bar\theta)\big\rVert^2\\
&+\lambda_{\text{self}}\textstyle\sum_{f<g}\sum_{\mathbf{a}\in H_f,\,\mathbf{b}\in H_g}\big[r_{fg}-\lVert\mathbf{a}-\mathbf{b}\rVert\big]_+^2\\
&+\lambda_{\text{pen}}\textstyle\sum_{f\neq g}\max_{\mathbf{x}\in H_f}h_g(\mathbf{x})^2\\
&+\lambda_{\text{pen}}\textstyle\sum_{f\neq g}\tfrac{1}{|H_f|}\sum_{\mathbf{x}\in H_f}h_g(\mathbf{x})^2\\
&+2\textstyle\sum_{o\in O}\big(\nu_o-\nu_o^{0}\big)^2\\
&+0.1\textstyle\sum_{o\in O}\big\lVert\mathbf{g}_o-\mathbf{g}_o^{0}\big\rVert^2\big/\big\lVert\mathbf{g}_o^{0}\big\rVert^2 .
\end{aligned}
\label{eq:opt_pose}
\end{equation}
The first two terms keep the finger pose plausible.
The first keeps the joint rotations $R(\theta_j)$ close to the rotations $R(\hat\theta_j)$ of the template's finger pose $\hat\theta$, and the second penalizes poses that are rare for a human hand.
As MANO parametrizes finger poses by a mean pose $\bar\theta$ and 45 directions of variation $B$ with variances $\Sigma$, the second term measures how many standard deviations the pose lies from the mean along these directions.
The third term encourages the points $H_f$ and $H_g$ of two fingers $f$ and $g$ to stay at least $r_{fg}$ from each other.
The distance $r_{fg}=\min\big(\max(0.95\,d_{fg},\,0.25\,r_{\text{self}}),\,r_{\text{self}}\big)$ follows the template, where $d_{fg}$ is the distance between the two fingers in the template's pose, so fingers that are close in the template can stay close.
The fourth and fifth terms penalize the depth $h_g(\mathbf{x})$ at which a point of one finger lies inside another finger $g$, both at the deepest point and on average.
Finally, the last two terms preserve the geometry of the oppositions, where $\nu_o=\bar{\mathbf{n}}_o^1\cdot\bar{\mathbf{n}}_o^2$ measures how directly the two contact regions of the opposition face each other, and $\mathbf{g}_o=R(\theta_g)^{\top}(\mathbf{y}_o^2-\mathbf{y}_o^1)$ is the opposition's grasp chord in the wrist frame.
We hold both near their values $\nu_o^{0}$ and $\mathbf{g}_o^{0}$ at the start of the optimization, so the fingers keep opposing each other while they move onto the part.
After every step, the flexion, spread and twist of each of the 15 finger joints are clamped to their limits in the joint's frame, which for the hinge joints is given by MANO's principal flexion axes.

\mypara{Task term $E_{\text{task}}$.} This term keeps the grasp suitable for the articulation by keeping the contacts able to drive the part's motion.
Let $\hat{\mathbf{v}}(\mathbf{x})=\mathbf{v}(\mathbf{x})/\lVert\mathbf{v}(\mathbf{x})\rVert$ be the direction in which the part moves at a point $\mathbf{x}$ (\cref{tab:task_physics}).
A finger at a contact point $\mathbf{x}$ pushes the part along the motion if the contact normal $\mathbf{n}_h(\mathbf{x})$ of the hand is aligned with the motion direction $\hat{\mathbf{v}}(\mathbf{x})$ and the contact normal $\mathbf{n}(\mathbf{x}')$ of the part at the opposed point $\mathbf{x}'$ is opposed to the motion direction.
We ask that at least one contact point $\mathbf{x}$ pushes in this way, and that the grasp chord of each opposition, with direction $\mathbf{e}_o$ and midpoint $\mathbf{m}_o$, follows the motion:
\begin{equation}
\begin{aligned}
E_{\text{task}} ={}& \lambda_{\text{task}}\Big(\Big[d_h-a]_+^2\\
&+\tfrac{1}{|O|}\textstyle\sum_{o\in O}\big[d_o- \lvert\mathbf{e}_o\cdot\hat{\mathbf{v}}(\mathbf{m}_o)\rvert\big]_+^2\Big), \\
a ={}& \max_{\mathbf{x}\in C}\min\big(\mathbf{n}_h(\mathbf{x})\cdot\hat{\mathbf{v}}(\mathbf{x}),\,-\mathbf{n}(\mathbf{x}')\cdot\hat{\mathbf{v}}(\mathbf{x})\big)\Big.
\end{aligned}
\label{eq:task_term}
\end{equation}
The threshold $d_h=0.5$ is set so that both normals lie within $60^\circ$ of the motion, and $d_o$ is the corresponding threshold for the grasp chords.
The physics score $\Phi$ (\cref{eq:task_wrench}) rates a part chord before a hand is placed, and $E_{\text{task}}$ plays the same role for the contacts of the placed hand.

\begin{table}[t]
\centering
\caption{Constants of the grasp optimization. Lengths in metres, so a weight of $2\cdot10^{4}$ turns a gap of $1\text{mm}$ into an energy of $0.02$. The terms on normals and rotations have no units.}
\small
\begin{tabular}{@{}llr@{}}
\toprule
Term & Constant & Value \\
\midrule
$E_{\text{gap}}$ & $\lambda_{\text{gap}}$ & $2\cdot10^{4}$ \\
 & $\lambda_{\text{touch}}$ & $2\cdot10^{5}$ \\
 & $\epsilon_{\text{touch}}$, $\tau$ & $0.5\text{mm}$, $0.5\text{mm}$ \\
$E_{\text{col}}$ & $\lambda_{\text{obj}}$, $\lambda_{\text{part}}$ & $3.2\cdot10^{4}$, $3.2\cdot10^{4}$ \\
 & $\lambda_{\text{hand}}$, $\lambda_{\text{rest}}$ & $4\cdot10^{3}$, $2\cdot10^{5}$ \\
 & $\epsilon_{\text{col}}$, $r_{\text{rest}}$ & $0.5\text{mm}$, $4\text{mm}$ \\
$E_{\text{off}}$ & $\lambda_{\text{off}}$, $r_{\text{off}}$ & $2\cdot10^{4}$, $4\text{mm}$ \\
$E_{\text{pose}}$ & $\lambda_{\text{tmpl}}$, $\lambda_{\text{pca}}$ & $1.5$, $0.01$ \\
 & $\lambda_{\text{self}}$, $\lambda_{\text{pen}}$ & $1.5\cdot10^{4}$, $10^{5}$ \\
 & $r_{\text{self}}$ & $0.6\%$ {\small of the hand diagonal} ($\approx1.3\text{mm}$) \\
$E_{\text{task}}$ & $\lambda_{\text{task}}$, $d_h$, $d_o$ & $8$, $0.5$, $0.8$ \\
\bottomrule
\end{tabular}\label{tab:grasp_opt_constants}
\end{table}

\mypara{Wrap grasps. } We consider \textit{wrap grasps} \eg, \texttt{Large Diameter} and \texttt{Small Diameter} (\cref{fig:taxonomy_figure}, top left) as special cases since they enclose the part with the palm and fingers and have no single opposition.
We first find the straight section of the part with a nearly constant cross-section and align the cylinder primitive against which the grasp is defined in the grasp template with the axis of the section of the part.
We then sample placements of the hand along the axis (every $4\text{mm}$), around the axis (every $15^\circ$), in both directions and with a tilt of $0^\circ$ and $15^\circ$.
The placements where the palm penetrates the object are discarded and the remaining ones are ranked by the wrist energy (\cref{eq:wrist}) and the distance to the middle of the section.
To close the hand, starting with the cylinder that is 15\% wider than the section we pull the palmar side of each finger towards a circle around the axis of the section. 
The radius of the circle shrinks over 38 steps until the finger lands on the surface, where step minimizes the distance to the circle together with the penalties for collisions and joint limits.

\mypara{Optimization.} We use the Adam~\cite{kingma2015adam} optimizer with learning rates of $2\cdot10^{-3}$ for the finger pose and wrist orientation and $1.5\cdot10^{-4}$ for the translation, and clip the gradient norm at 10.
We run the optimization for at least 340 and at most 1000 steps, stop if the energy improves by less than $0.5\%$ over 60 steps, and return the state with the lowest energy.

\mypara{Validity.} We keep an optimized grasp if the grasp is in contact, free of penetration and within the joint limits.
For the contact, every finger with contact regions needs a contact point within $1.5\text{mm}$ of the part whose normal faces the surface within $60^\circ$.
For the penetration, the hand may penetrate the object by at most $0.75\text{mm}$, at most $1.5\text{mm}$ of the grasped part and $0.75\text{mm}$ of the other parts may penetrate the hand, and no two fingers may overlap by more than $0.1\text{mm}$.
Valid grasps form the pool from which the stance and grasp are selected (\cref{sec:methodology:planning}).

\begin{figure*}[t]
\centering
\includegraphics[width=\textwidth]{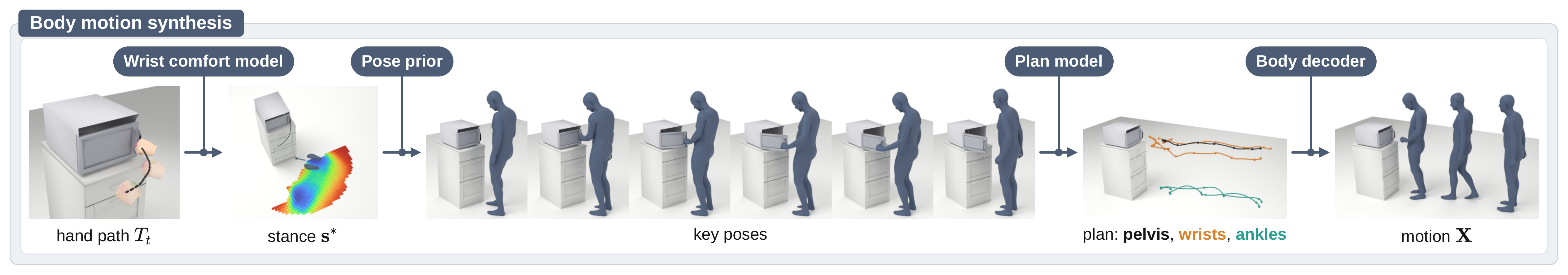}
\caption{\textbf{Body motion synthesis.} Given the hand path $\{T_t\}$, we select the stance $\mathbf{s}^*$ using the wrist comfort model and solve the key body poses using the pose prior.
The motion prior then generates the body motion from the key poses: the plan model generates the trajectories of the pelvis, the wrists and the ankles, and the body decoder generates the full body motion $\mathbf{X}$.}
\label{fig:body_motion_overview_figure}
\end{figure*}

\section{Body motion synthesis}
\label{supp:sec:method:body_motion_synthesis}
This section provides the details about components for body motion synthesis (main paper \cref{sec:methodology:body_motion_synthesis}).
We provide details on the pose prior (\cref{supp:sec:method:pose_prior_details}), generation of the key body poses (\cref{supp:sec:method:key_pose_details}) and the motion prior (\cref{supp:sec:method:motion_prior_details}) used to generate the body motion (\cref{fig:body_motion_overview_figure}).

\begin{figure*}[t]
\centering
\includegraphics[width=\textwidth]{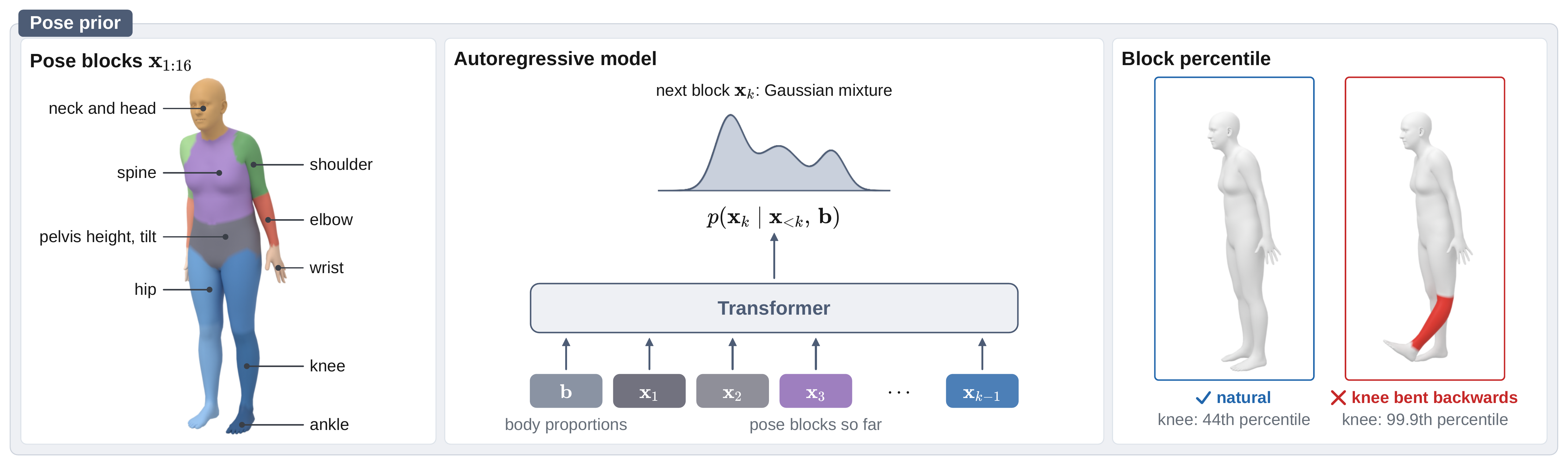}
\caption{\textbf{Pose prior.} The pose prior models the pose $\mathbf{x}$ as 16 blocks of joints (left).
A transformer predicts each block as a mixture of Gaussians given the body proportions $\mathbf{b}$ and the previous blocks (middle).
The percentile of each block identifies unnatural poses, \eg, a knee bent backwards (right).}
\label{fig:pose_prior_figure}
\end{figure*}

\subsection{Pose prior details}
\label{supp:sec:method:pose_prior_details}
The pose prior gives the likelihood of a body pose (\cref{eq:static_prior}), which we use as an objective when solving the key poses and as a score for discarding unnatural poses.
We model the pose as 16 blocks of joints that a transformer predicts one after another (\cref{fig:pose_prior_figure}).
Below we describe the training data, the representation of the pose, the network, and how we calibrate the scores.

\mypara{Data. } We train the pose prior on $194\text{h}$ of motion capture data represented as SMPL-X bodies~\cite{pavlakos2019smplx} ($84915$ clips of $791$ subjects) from SEED~\cite{bonesseed}, AMASS~\cite{mahmood2019amass}, CIRCLE~\cite{araujo2023circle}, OMOMO~\cite{li2023omomo}, GRAB~\cite{taheri2020grab} and ParaHome~\cite{kim2025parahome}.
We convert all clips to SMPL-X~\cite{pavlakos2019smplx} and resample them to $30\text{Hz}$.
We remove the frames with significant body or floor penetration, hovering, sudden jumps, joints beyond their limits, and calibration poses, and keep the remaining segments of at least $0.5\text{s}$.
The trajectories of each dataset are split 90/5/5\% into training, validation and test sets with different subjects.
We sample poses at $10\text{Hz}$, which gives $7.0\text{M}$ training poses, and mirror them left to right with probability $0.5$.
To balance the datasets and the subjects, we sample a pose with a probability that grows with the square root of the hours of the dataset and of the subject of the pose.

\mypara{Pose representation. } We parametrize the pose $\mathbf{x}$ with 60 values.  Specifically, we model the height of the pelvis above the floor, the tilt of the pelvis, and the rotations $R_j$ of 19 body joints (\ie ankles, knees, hips, three joints of the spine, collarbones, neck, head, shoulders, elbows, wrists).
For the pose prior, we do not include the heading of the body, so that the prior is independent of the direction that the body faces.
We represent the rotation $R_j$ of joint $j$ as the rotation vector $\log(\bar R_j^{\top}R_j)$ about the mean rotation $\bar R_j$ of the joint in the training data.
The body proportions $\mathbf{b}$ are the stature and, relative to the stature, the lengths of the upper arm, forearm, thigh, shin and torso and the widths of the shoulders and hips.
The 16 blocks of \cref{eq:static_prior} are, in order, the pelvis height, the pelvis tilt, the spine, the hips, knees and ankles, the neck and head, the shoulders, the elbows and the wrists.

\mypara{Architecture and training. } We embed the proportions $\mathbf{b}$ with a two-layer MLP into the first token, which is followed by one token per pose block.
A causal transformer~\cite{vaswani2017attention} with 6 layers of width 256 and 8 heads predicts, for the next block, a mixture of 16 Gaussians with full covariances, for a total of $5.85\text{M}$ parameters.
During training, each batch uses one random order of the blocks, which lets the trained network score any block given any subset of the other blocks.
We minimize the negative log-likelihood of \cref{eq:static_prior} using the AdamW~\cite{loshchilov2019decoupled} optimizer with a learning rate of $3\cdot10^{-4}$ and a batch size of $4096$ for $20000$ steps, and keep the checkpoint with the best validation likelihood.
Training takes $76$ minutes on one H100 GPU.

\mypara{Calibration. } To make the scores interpretable, we convert each score to a percentile (\cref{fig:pose_prior_figure}, right), using the scores of $20000$ validation poses as a reference.
The percentile of a pose is the share of the reference poses with a lower score, so a pose at the 99th percentile is less likely than $99\%$ of the real poses.
We convert in this way the score of the full pose and, for each block, the score of the block alone and the score of the block given the rest of the pose.

\mypara{Evaluation. } On the test split, the average score is $-73.7$ nats per pose, close to $-76.2$ on the validation split.
The percentiles transfer to the test poses, of which $45\%$, $87\%$, $93\%$ and $98.6\%$ lie below the 50th, 90th, 95th and 99th percentile.
We also test whether the score separates real poses from implausible ones, by bending the elbows, knees and wrists of the test poses beyond their anatomical range by $20^\circ$ to $50^\circ$.
The score separates the two sets with an AUROC of $0.96$.

\subsection{Key body pose details}
\label{supp:sec:method:key_pose_details}
\begin{figure*}[t]
\centering
\includegraphics[width=\textwidth]{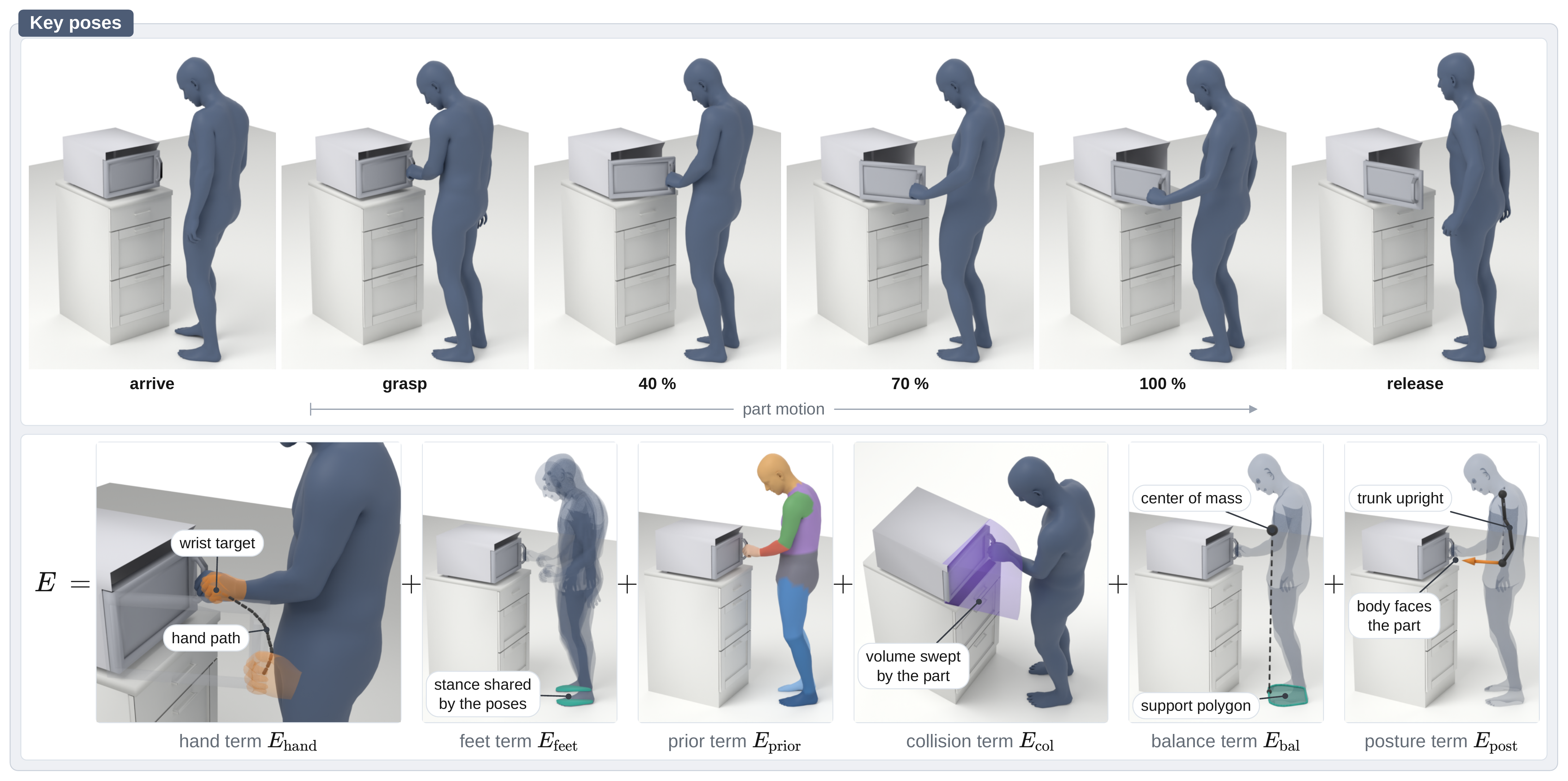}
\caption{\textbf{Key body poses.} We solve for six key body poses (shown here for opening a microwave door): arrival, initial grasp, 40\%, 70\% and 100\% of the part motion, and release (top).
The key poses minimize an energy composed of the hand, feet, prior, collision, balance and posture terms (bottom).}
\label{fig:key_poses_figure}
\end{figure*}

We identify a set of key whole-body poses that specifies the collision-free body configurations to condition the generation of the full body motion (main paper \cref{sec:methodology:key_poses}).
Specifically, we solve for six key body poses corresponding to: arrival, initial grasping, at 40\%, 70\%, 100\% of the part motion (when interacting and grasping the part), and standing still after releasing the part (\cref{fig:key_poses_figure}, top).

\mypara{Use of key poses. } The first and last grasp poses are always used to condition the motion prior.
The 40\% and 70\% poses are used if the poses lie at least 20 frames after the previous key pose, so short manipulations are conditioned on fewer poses.

\mypara{Identifying key poses.} We solve the six key poses jointly by minimizing the energy of \cref{sec:methodology:key_poses}:
\begin{equation}
E = E_{\text{hand}} + E_{\text{feet}} + E_{\text{prior}} + E_{\text{col}} + E_{\text{bal}} + E_{\text{post}} .
\label{eq:kp_energy}
\end{equation}
Solving the poses jointly lets the poses share their feet, avoid the scene and the articulated part at a particular state, and change between the poses as little as the task requires.
We describe each energy term in \cref{supp:sec:method:key_pose_energy} (\cref{fig:key_poses_figure}, bottom) and how they are optimized in \cref{supp:sec:method:key_pose_optimization}.

\subsubsection{Energy terms for key poses}
\label{supp:sec:method:key_pose_energy}

\mypara{Notation. } Let $\mathcal{K}$ be the six key poses, with the arrival $k_{\text{arr}}$ and the pose after the release $k_{\text{end}}$, and let $\mathcal{G}\subset\mathcal{K}$ be the four \emph{grasp poses} in between, at the initial grasp and at 40\%, 70\% and 100\% of the part's motion.
A grasp pose $\mathbf{x}^k$ is parametrized by the root position, the root rotation $\mathbf{r}_0^k$ and the body joint rotations $\mathbf{r}_j^k$.
The arrival and the pose after the release keep a relaxed standing posture and have the position and heading of the body as free variables.
When determining the key poses, we consider two sets of feet positions, so that the body can take a step during the manipulation.  
The key poses for the arrival, the initial grasp and the 40\% pose share the first set of feet positions, and the remaining three poses share the second set.
We provide all weights and thresholds used to formulate the energy terms in \cref{tab:key_pose_constants}.

\mypara{Hand term $E_{\text{hand}}$. } This term pulls the wrist of each grasp pose to the wrist of the hand path planned for the grasp (\cref{sec:methodology:planning}), taken at the state of the part at the pose.
This term is composed of 2 terms -- the first for the wrist position $\mathbf{x}_w^k$ and the second for the wrist orientation $R_w^k$, with targets $\hat{\mathbf{x}}_w^k$ and $\hat R_w^k$ respectively:
\begin{equation}
\begin{aligned}
E_{\text{hand}} ={}& \lambda_{\text{pos}}\textstyle\sum_{k\in\mathcal{G}}\lVert\mathbf{x}_w^k-\hat{\mathbf{x}}_w^k\rVert^2\\
&+\lambda_{\text{rot}}\textstyle\sum_{k\in\mathcal{G}}\lVert R_w^k-\hat R_w^k\rVert_F^2 .
\end{aligned}
\label{eq:kp_hand}
\end{equation}

\mypara{Feet term $E_{\text{feet}}$. } This term keeps the soles on the floor and close to their stance location, which is the location shared by the poses that stand on the same set of feet.
Each pose has six \emph{sole points} $\mathbf{f}_i^k$ on the soles of the feet, at height $z(\mathbf{f}_i^k)$ above the floor, and $\bar{\mathbf{f}}_i^k$ is the mean of sole point $i$ over the poses that share the feet of pose $k$:
\begin{equation}
\begin{aligned}
E_{\text{feet}} ={}& \lambda_{\text{floor}}\textstyle\sum_{k\in\mathcal{K}}\sum_{i}z(\mathbf{f}_i^k)^2\\
&+\lambda_{\text{feet}}\textstyle\sum_{k\in\mathcal{K}}\sum_{i}\lVert\mathbf{f}_i^k-\bar{\mathbf{f}}_i^k\rVert^2 .
\end{aligned}
\label{eq:kp_feet}
\end{equation}

\mypara{Prior term $E_{\text{prior}}$. } This term keeps the grasp poses natural, using the pose prior (\cref{eq:static_prior}) with the body proportions $\mathbf{b}$:
\begin{equation}
E_{\text{prior}}=\lambda_{\text{prior}}\textstyle\sum_{k\in\mathcal{G}}-\log p(\mathbf{x}^k\mid\mathbf{b}).
\label{eq:kp_prior}
\end{equation}

\mypara{Collision term $E_{\text{col}}$. } This term is composed of 3 terms -- the first penalizes the collisions of the body with the scene, the second the intersections with the volume swept by the articulated part, and the third the self-penetrations of the body:
\begin{equation}
\begin{aligned}
E_{\text{col}} ={}& \lambda_{\text{col}}\textstyle\sum_{k\in\mathcal{K}}\sum_{\mathbf{v}\in\mathcal{V}^k}\big[\epsilon_{\text{col}}-\psi^k(\mathbf{v})\big]_+^2\\
&+\lambda_{\text{col}}\textstyle\sum_{k\in\mathcal{K}\setminus\{k_{\text{end}}\}}\sum_{\mathbf{v}\in\mathcal{V}^k_{\text{sweep}}}\big[\epsilon_{\text{col}}-\psi^k_{\text{sweep}}(\mathbf{v})\big]_+^2\\
&+\lambda_{\text{self}}\textstyle\sum_{k\in\mathcal{G}}\sum_{(A,B)}\tfrac18\sum_{\mathbf{v}\in D_8^k(A,B)}h(\mathbf{v})^2 .
\end{aligned}
\label{eq:kp_col}
\end{equation}
As the articulated part moves between the key poses, the first term checks each key pose $k$ against the scene with the part at the state of pose $k$, where $\psi^k(\mathbf{v})$ is the signed distance from a point $\mathbf{v}$ to this scene.
We also count the path of the part over the next 20\% of the part's motion as solid, so that the body avoids the collisions in the near future.
We evaluate the term on the vertices $\mathcal{V}^k$ of the body that are expected to stay clear of the scene, \ie, all vertices except those less than $8\text{cm}$ above the floor, which belong to the feet, and those of the forearm and hand of the grasping arm, which are in contact with the part.

The second term keeps each pose out of the volume that the part sweeps while the feet of the pose are planted, where $\psi^k_{\text{sweep}}$ is the signed distance to the volume swept by the part from 0 to 70\% of the motion for the poses on the first set of feet, and from 40\% to 100\% for the poses on the second set.
The vertices $\mathcal{V}^k_{\text{sweep}}$ exclude the grasping arm, which has to move with the part.

The third term keeps the arms out of the body.
For each pair of an arm segment $A$ (upper arm, forearm, hand, of both arms) and a body segment $B$ (torso, thighs), we penalize the eight surface points $D_8^k(A,B)$ of $A$ and $B$ that lie deepest inside the other segment, where $h(\mathbf{v})$ is the depth of a point.

\mypara{Balance term $E_{\text{bal}}$. } This term keeps the body in balance by keeping the center of mass over the feet:
\begin{equation}
E_{\text{bal}}=\lambda_{\text{bal}}\textstyle\sum_{k\in\mathcal{K}}\operatorname{dist}\big(\mathbf{c}^k,\mathcal{S}^k\big)^2 ,
\label{eq:kp_bal}
\end{equation}
where $\mathbf{c}^k$ is the center of mass of pose $k$ projected on the floor, computed with the body segment masses of~\cite{deleva1996adjustments}, $\mathcal{S}^k$ is the support polygon of pose $k$, and $\operatorname{dist}$ is the distance by which $\mathbf{c}^k$ lies outside $\mathcal{S}^k$.
We build the support polygon as the convex hull of the sole points, shrunk by $2\text{cm}$.
For the grasp poses, we add the points of the trunk within $1.5\text{cm}$ of the scene to the convex hull, so that a body leaning on a surface is supported by the surface.
We rebuild the support polygon every 25 iterations.

\mypara{Posture term $E_{\text{post}}$. } This term encodes the limits of the human body and how people prefer to stand when manipulating an object.
This term is composed of 3 groups of terms -- the limits of the joints, the preferences of posture, and the continuity of the poses:
\begin{equation}
E_{\text{post}}=E_{\text{limit}}+E_{\text{pref}}+E_{\text{cont}} .
\label{eq:kp_post}
\end{equation}

\mysubpara{Joint limits group term $E_{\textnormal{limit}}$.} The joint limits term keeps the joints of the body within human limits and preferences:
\begin{equation}
\begin{aligned}
E_{\text{limit}} ={}& \lambda_{\text{elbow}}\textstyle\sum_{k\in\mathcal{G}}\big[-\alpha^k_{\text{elbow}}-5^\circ\big]_+^2\\
&+\lambda_{\text{wrist}}\textstyle\sum_{k\in\mathcal{G}}\big(\sum_{i=1}^{3}e_i^k\big)^2\\
&+\lambda_{\text{effort}}\textstyle\sum_{k\in\mathcal{K}}\sum_{j}\big(M_j^k/M_{\max}\big)^2 .
\end{aligned}
\label{eq:kp_limit}
\end{equation}
The first term stops the elbow of the grasping arm, with flexion angle $\alpha^k_{\text{elbow}}$, from bending backwards by more than $5^\circ$.
The second term keeps the wrist of the grasping arm within the range of real wrists, where $e_i^k$ is how far the twist and the two swing angles of the hand relative to the forearm lie outside the 0.1 and 99.9 percentiles of the motion capture data.
The third term discourages postures that are tiring to hold (\eg, an unneeded squat), where $M_j^k$ is the forward torque that gravity exerts on a $75\text{kg}$ body at the lower back, the hips and the knees, with each knee carrying half of the load.

\mysubpara{Posture preference group term $E_{\textnormal{pref}}$.} The posture preference term describes how a person stands at an object:
\begin{equation}
\begin{aligned}
E_{\text{pref}} ={}& \lambda_{\text{face}}\textstyle\sum_{k\in\mathcal{K}}\big[\gamma^k-\gamma_{\max}\big]_+^2\\
&+\lambda_{\text{free}}\textstyle\sum_{k\in\mathcal{G}}\big(2+\hat{\mathbf{u}}^k_{\text{ua}}\cdot\hat{\mathbf{z}}+\hat{\mathbf{u}}^k_{\text{fa}}\cdot\hat{\mathbf{z}}\big)\\
&+\lambda_{\text{side}}\textstyle\sum_{k\in\mathcal{G}}\big[\lvert\beta^k_{\text{side}}\rvert-\beta_0\big]_+^2\\
&+\lambda_{\text{back}}\textstyle\sum_{k\in\mathcal{G}}\big[-\beta^k_{\text{fwd}}-2^\circ\big]_+^2\\
&+\lambda_{\text{back}}\textstyle\sum_{k\in\mathcal{G}}\big[-o^k_{\text{fwd}}-o_{\max}\big]_+^2\\
&+\lambda_{\text{reach}}\textstyle\sum_{k\in\mathcal{G}}\big[\ell^k_{\text{reach}}-\ell_{\max}\big]_+^2\\
&+\lambda_{\text{ext}}\textstyle\sum_{k\in\mathcal{G}}\big[e^k_{\text{arm}}-e_{\max}\big]_+^2\\
&+\lambda_{\text{drop}}\textstyle\sum_{k\in\mathcal{G}}\big[z^{k_{\text{arr}}}_{\text{pel}}-z^k_{\text{pel}}\big]_+^2 .
\end{aligned}
\label{eq:kp_pref}
\end{equation}

The first term  encourages  the body to face the part, where $\gamma^k$ is the angle between the facing of the hips and the direction from the pelvis to the part at the state of pose $k$.
This allows the body to follow the motion of the part, \ie the body turns with the movement of a door as it swings open / close.
The second term lets the free arm hang, where $\hat{\mathbf{u}}^k_{\text{ua}}$ and $\hat{\mathbf{u}}^k_{\text{fa}}$ are the directions of the upper arm and the forearm of the free arm, and $\hat{\mathbf{z}}$ points upwards.
The next three terms keep the trunk upright or leaning forward over the feet, where $\beta^k_{\text{side}}$ and $\beta^k_{\text{fwd}}$ are the sideways and forward lean of the trunk, and $o^k_{\text{fwd}}$ is how far the pelvis is ahead of the midpoint of the ankles.
The following two terms keep the body close to the part by penalizing a stretched arm, where $\ell^k_{\text{reach}}$ is the horizontal distance from the pelvis to the wrist, and $e^k_{\text{arm}}$ is the distance from the shoulder to the wrist as a fraction of the arm's length.
The last term keeps the body as tall as the grasp allows, where $z^k_{\text{pel}}$ is the height of the pelvis.

\mysubpara{Pose continuity group term $E_{\textnormal{cont}}$.} The pose continuity term keeps the body similar between the consecutive grasp poses:
\begin{equation}
\begin{aligned}
E_{\text{cont}} ={}& \lambda_{\text{cont}}\textstyle\sum_{k\in\mathcal{G}}\Delta^k\\
&+\lambda_{\text{step}}\big[\ell_{\text{step}}-\ell_0\big]_+^2\\
&+\lambda_{\text{init}}\textstyle\sum_{k\in\mathcal{G}}\sum_{j}\lVert\mathbf{r}_j^k-\mathbf{r}_j^{k,0}\rVert^2 ,\\
\Delta^k ={}& \textstyle\sum_{j\in\mathcal{J}}\lVert\mathbf{r}_j^k-\mathbf{r}_j^{k-1}\rVert^2
+\lVert\mathbf{r}_0^k-\mathbf{r}_0^{k-1}\rVert^2\\
&+\tfrac14\big(z^k_{\text{pel}}-z^{k-1}_{\text{pel}}\big)^2\big/\ell_c^2\\
&+4\,\lVert\mathbf{o}^k-\mathbf{o}^{k-1}\rVert^2\big/\ell_c^2 .
\end{aligned}
\label{eq:kp_cont}
\end{equation}
The first term penalizes the change $\Delta^k$ of the body posture compared to the previous grasp pose $k-1$.
We compare the rotations of the joints $\mathcal{J}$ of the trunk, legs, neck and head, the root rotation, the height of the pelvis, and the position $\mathbf{o}^k$ of the pelvis relative to the ankles.
The last two are lengths, which we divide by $\ell_c=0.2\text{m}$ to be comparable with the rotations.
The second term keeps a step short, where $\ell_{\text{step}}$ is the horizontal distance between the two sets of feet.
The third term holds the joints near their initial values $\mathbf{r}_j^{k,0}$.
We exclude the joints of the free arm from this term, so that the free arm can be kept collision-free and guided by the free arm's own term.

\begin{table}[t]
\centering
\caption{Constants of the key pose optimization. Lengths are in centimetres and angles in degrees. $e_{\text{arm}}$ is in percents. The pelvis drop is normalized by $0.2\text{m}$, and rotations in radians.}
\small
\begin{tabular}{@{}llr@{}}
\toprule
Term & Constant & Value \\
\midrule
$E_{\text{hand}}$ & $\lambda_{\text{pos}}$, $\lambda_{\text{rot}}$ & $50$, $200$ \\
$E_{\text{feet}}$ & $\lambda_{\text{floor}}$, $\lambda_{\text{feet}}$ & $20$, $20$ \\
$E_{\text{prior}}$ & $\lambda_{\text{prior}}$ & $1$ \\
$E_{\text{col}}$ & $\lambda_{\text{col}}$, $\lambda_{\text{self}}$ & $1$, $50$ \\
 & $\epsilon_{\text{col}}$ & $1\text{cm}$ \\
$E_{\text{bal}}$ & $\lambda_{\text{bal}}$ & $10$ \\
$E_{\text{limit}}$ & $\lambda_{\text{elbow}}$, $\lambda_{\text{wrist}}$ & $1000$, $200$ \\
 & $\lambda_{\text{effort}}$, $M_{\max}$ & $50$, $200\text{N\,m}$ \\
$E_{\text{pref}}$ & $\lambda_{\text{face}}$, $\gamma_{\max}$ & $1$, $35^\circ$ \\
 & $\lambda_{\text{free}}$ & $20$ \\
 & $\lambda_{\text{side}}$, $\beta_0$ & $0.05$, $10^\circ$ \\
 & $\lambda_{\text{back}}$, $o_{\max}$ & $1$, $12\text{cm}$ \\
 & $\lambda_{\text{reach}}$, $\ell_{\max}$ & $1$, $0.6\text{m}$ \\
 & $\lambda_{\text{ext}}$, $e_{\max}$ & $3$, $0.85$ \\
 & $\lambda_{\text{drop}}$ & $5$ \\
$E_{\text{cont}}$ & $\lambda_{\text{cont}}$, $\lambda_{\text{init}}$ & $20$, $2$ \\
 & $\lambda_{\text{step}}$, $\ell_0$ & $2$, $2\text{cm}$ \\
\bottomrule
\end{tabular}\label{tab:key_pose_constants}
\end{table}

\subsubsection{Optimization for key poses}
\label{supp:sec:method:key_pose_optimization}

\mypara{Initialization. } The optimization landscape has many local minima, so we run the optimization from 46 initial sets of poses and keep the best run.
One initial set is the body placed at the stance $\mathbf{s}^*$ selected during planning (\cref{sec:methodology:planning}).
Eight initial sets are seeded from motions that the motion prior (\cref{supp:sec:method:motion_prior_details}) generates in a first pass without key poses, at the start and end of the manipulation.
Each of the eight also gives an upright set, with the body at $\mathbf{s}^*$ moved rigidly onto the stance of the generated motion.
Six more initial sets are postures of real people with the hand at the height of the grasp.
For a grasp at least $52\text{cm}$ above the ankles, the six postures are taken from ParaHome~\cite{kim2025parahome} (excluding our test set), choosing the moments with the nearest hand height.
For a lower grasp, the six postures are taken from low reaches in ParaHome, CIRCLE~\cite{araujo2023circle}, OMOMO~\cite{li2023omomo} and AMASS~\cite{mahmood2019amass}, choosing reaches at that hand height that cover the range from leaning to squatting.
Each posture is mirrored to the grasping hand, turned to the heading of the body at $\mathbf{s}^*$, and placed with the wrist above the grasp and the feet on the floor.
Initial sets that face more than $35^\circ$ away from the part are turned to face the part, and the free arm of every initial set starts at rest.
Each of the 23 initial sets provides the first and the last grasp pose, and we derive the poses at 40\% and 70\% from these two in two ways, which gives the 46 runs.
In the first way, the pose at 40\% copies the first grasp pose and the pose at 70\% copies the last.
In the second way, both poses interpolate between the first and the last grasp pose.

\mypara{Optimization. } We use the Adam~\cite{kingma2015adam} optimizer with a learning rate of $0.008$ for 1200 iterations.
We scale the collision terms up linearly from zero over the first 30\% of the iterations, so that the body first reaches the grasp and is then made collision-free.
From the remaining iterations, each run returns the one with the lowest energy.

\mypara{Selection. } We select one run in three steps, \ie, validity, filtering, and ranking.
A run is valid if, in all six poses, the body is at most $1\text{cm}$ inside the scene and the swept volume, the wrist of each grasp pose is within $1\text{cm}$ of the target position, and the sole points are within $2\text{cm}$ of their shared locations.
If no run is valid, all runs are kept.

We then discard the runs with unnatural poses.
We discard a run if one of the grasp poses of the run is outside the limits of the human body, \ie, has a knee bent backwards by more than $20.6^\circ$, which fewer than one in 1000 poses in motion capture data has, a forearm twisted more than $10^\circ$ beyond the range of the forearm, or a center of mass more than $5\text{cm}$ outside the support polygon.
We also discard a run if a grasp pose has a pose prior value above $27.4$ ($99.9$ percentile) or the head or trunk more than $2\text{cm}$ inside the scene, or if the forearm twist changes by more than $45^\circ$ between two consecutive grasp poses.
The last filter applies to grasps with the hand less than $52\text{cm}$ above the ankles, and discards a run whose body leans in a way that people rarely use to reach that low.
We describe how people lean by a Gaussian model of the pelvis position, trunk lean, knee flexion and spine flexion given the height and reach of the hand, fitted on $12347$ low reaches from ParaHome~\cite{kim2025parahome}, CIRCLE~\cite{araujo2023circle}, OMOMO~\cite{li2023omomo} and AMASS~\cite{mahmood2019amass}.
We discard a run with a grasp pose that is farther from the typical posture than 95\% of the postures under the model.
A filter that would discard every run is skipped.

Among the remaining runs, we select the run with the lowest score
\begin{equation}
E' + 1.5\textstyle\sum_{k\in\mathcal{G}}\big[(1-\pi^k)\,E^k_{\text{prior}} + \pi^k E^k_{\text{data}}\big],
\label{eq:kp_select}
\end{equation}
where $E'$ is $E$ without $E_{\text{prior}}$ and without the last term of \cref{eq:kp_cont}.
The pose prior value $E^k_{\text{prior}}$ measures whether pose $k$ is plausible for a human body.
As the pose prior is trained on motion of all kinds, the pose prior does not tell which of several plausible postures people choose for a given hand position, \eg, with the hand at counter height, the pose prior prefers a half squat.
In the selection, we therefore combine the pose prior with a task-specific posture model fitted on people opening parts in ParaHome.
$E^k_{\text{data}}$ is the negative log-likelihood of the pelvis position, trunk lean and knee flexion of pose $k$ under this model, a Gaussian over these three measures given the height and reach of the hand.
The weight $\pi^k=\sigma\big((z^k_{\text{hand}}-52.3\text{cm})/2.2\text{cm}\big)$ is the probability that people lean and do not squat with the hand at height $z^k_{\text{hand}}$ above the ankles, fitted on the same episodes.
As nearly all of these episodes have the hand above this height, the score follows $E^k_{\text{data}}$ for a high hand and the pose prior for a low hand.

\begin{figure*}[t]
\centering
\includegraphics[width=\textwidth]{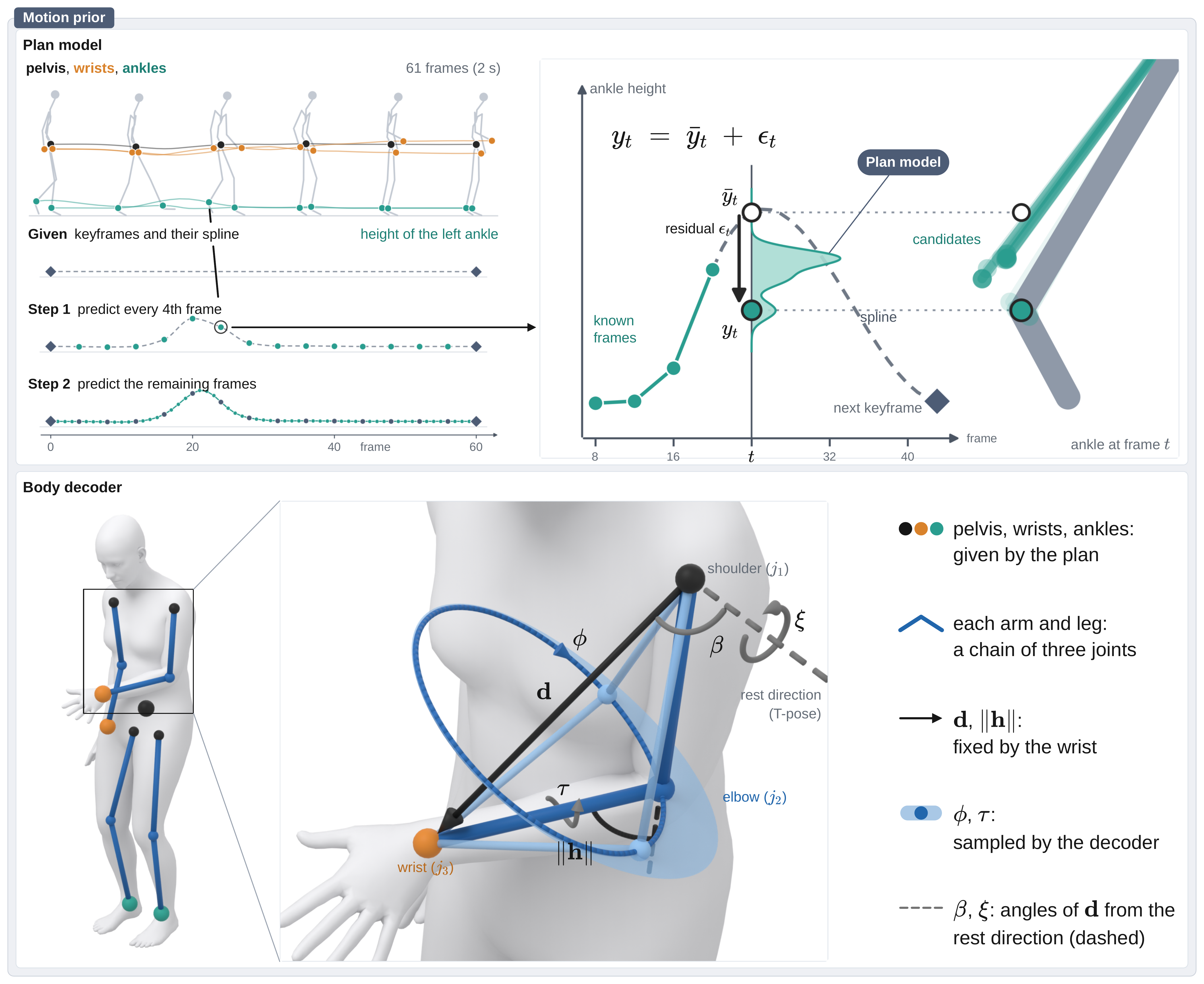}
\caption{\textbf{Motion priors.} The \textit{plan model} generates the trajectories of the pelvis, the wrists and the ankles over a window of 61 frames (top).
Given the keyframes, we first predict every 4th frame and then the remaining frames, where each value $y_t$ is the value $\bar{y}_t$ of the spline plus a residual $\epsilon_t$ predicted by the plan model.
The \textit{body decoder} then generates the full body pose given the plan (bottom).
Each arm and leg forms a chain of three joints, where the given wrist position determines the direction from the shoulder ($\mathbf{d}$) and angle to the elbow  ($\lVert\mathbf{h}\rVert$). The direction of $\mathbf{h}$ is sampled on the circle.}
\label{fig:motion_prior_figure}
\end{figure*}

\mypara{Stepping. } If the ankles move less than $6\text{cm}$ between the first and the last grasp pose, we solve all six poses again on one shared set of feet, so that a small shift of the feet does not turn into a shuffle in the generated motion.

\subsection{Motion prior details}
\label{supp:sec:method:motion_prior_details}

The motion prior generates the body motion between given keyframes in two stages.
First, the plan model generates the trajectories of the key joints, \ie, the pelvis, the wrists and the ankles (\cref{fig:motion_prior_figure}, top).
Next, the decoder generates the full body pose of every frame given the plan (\cref{fig:motion_prior_figure}, bottom).

\mypara{Plan model.}
The plan model operates on windows of 61 frames ($2\text{s}$) between two given keyframes.
To allow for smooth motion, we model each channel of the plan at timestep $t$ as $y_t=\bar y_t+\epsilon_t$, where $\bar y_t$ is the value of a cubic Hermite spline between the closest known keyframes before and after $t$, and $\epsilon_t$ is the residual predicted by the plan model.
We predict in two stages given the initial and final keyframes.
First, we predict every 4th frame.
Then, we predict the remaining frames.
We re-fit the splines after each new prediction.
This parametrization achieves two goals, \ie, smooth motion along the spline towards the next known value, and allowing injection of conditions into the sequence while preserving motion smoothness.
The plan model is instantiated with a transformer and is also conditioned on the body proportions.

\mypara{Decoder model. }
The decoder generates the frames of a window in any order, which allows the given frames and conditions to be placed anywhere in the window.
For an ordering $o$ of the frames, the decoder factors a window $\mathbf{X}$ of up to 97 frames as:
\begin{equation}
p(\mathbf{X}\mid\mathcal{C})=\prod_{i,j}p\big(\mathbf{x}_{o_i,j}\bigm|\mathbf{x}_{o_i,<j},\,\mathbf{X}_{o_{<i}},\,\mathcal{C}\big),
\label{eq:decoder}
\end{equation}
which is a product of the distributions of the body blocks $\mathbf{x}_{o_i,j}$ at each frame $o_i$ given the previous blocks in the same frame $\mathbf{x}_{o_i,<j}$, all blocks in the previous frames $\mathbf{X}_{o_{<i}}$, and the conditions $\mathcal{C}$ which hold the plan, the wrist and key poses, and the body proportions.
As in the plan model, the decoder predicts each block as a residual, here from the linear interpolation of the nearest generated frames before and after the frame.
We draw several candidates per frame and reject those having limbs that cannot reach their targets (\ie, the triangle inequality for the elbow is violated), joints leaving their range of motion, or where the body penetrates the scene.
Both stages are trained by maximum likelihood on the same 88,476 motion-capture clips ($194\text{h}$) as the pose prior, after filtering the data.

\mypara{Parameterization for the body decoder model.} 
Body parametrization follows the pose prior (\cref{supp:sec:method:pose_prior_details}) with two differences.
First, we now include with each pose the position and heading of the pelvis so that we can capture the movement of the body within the scene.
Second, the limbs are parametrized so that the position of the ankles and wrists can be specified directly, instead of indirectly via the combined joint rotations $R_j$ in the pose prior.
In the body pose, we use a chain of three joints, with rotations $(R_{j_1},R_{j_2},R_{j_3})$, is used to represent each arm, leg, and the group of the upper spine with the neck and head (for a total of five such chains).  As an example, for the arm, it is modeled with joints for the shoulder, elbow and wrist, and the corresponding rotations $R_{j_1}$ for the first joint (the shoulder), $R_{j_2}$ for the second joint (the elbow), and $R_{j_3}$ for the third joint (the wrist).

For the body decoder model, we re-parameterize each $R_{j_1}$ and $R_{j_2}$ so that we can sample the rotation of the first and second joints (\eg shoulder and elbow) given the position of the last joint (\eg wrist).   
Specifically, we re-parameterize $R_{j_1}$ and $R_{j_2}$ as $(\mathbf{d},\mathbf{h},\tau,\phi)$ where the reach $\mathbf{d}$ specifies the direction from the first joint (\eg shoulder) to the last (\eg wrist), the bend $\mathbf{h}$ specifies the angle between the first and the second bone, the twist $\tau$ specifies the rotation of the second joint about the second bone, and the swivel $\phi$ specifies the angle of the middle joint about the reach direction (\cref{fig:motion_prior_figure}, bottom).
To avoid rotation discontinuities, we parameterize each of the reach and bend directions as two dimensional vectors of the form $(a_1, a_2)=(\beta\cos\xi,\beta\sin\xi)\in\mathbb{R}^2$ with the angle $\beta\in[0,\pi]$ from a canonical direction and the azimuth $\xi$.
For the reach $\mathbf{d}$, $\beta=0$ gives the `rest' direction from the first joint to the last of the chain in the canonical state (\ie the T-pose of SMPL-X).
The cosine and sine avoid the discontinuity (jump) of $\xi$ from $2\pi$ to $0$, while $\beta=0$ specifies $\mathbf{d}=(0,0)$ at the rest direction, where $\xi$ can be any value.
The bend $\mathbf{h}$ is parametrized similarly with respect to the direction of the first bone.

The parameterization allows us to set the position of the wrist and ankle exactly based on an input trajectory, and for the rest of the body pose to be generated conditioned on these.  
For instance, we can compute the reach direction $\mathbf{d}$ and angle to the elbow $\lVert\mathbf{h}\rVert$, set them in the token sequence and the decoder samples the other values.

\mypara{Implementation details. }
Each of the two stages of the plan model is a transformer with 8 layers of width 384 ($23.4\text{M}$ parameters), predicting each block with a mixture of 8 Gaussians.
The decoder is a transformer with 8 layers of width 512 ($43.0\text{M}$ parameters), with the same mixture output.
During training, we give a random subset of the channels and frames as conditions, so that the trained models accept any combination of conditions.
We train all models with the AdamW~\cite{loshchilov2019decoupled} optimizer with a learning rate of $3\cdot10^{-4}$.
We train the two stages of the plan model for $60000$ and $40000$ steps with a batch size of 256, and the decoder for $40000$ steps with a batch size of 128.

\mypara{Evaluation. } We evaluate the motion prior on 144 test windows of 2 seconds with hand-object interactions, where the first and the last pose, the wrists and the pelvis are given, and compare to Kimodo~\cite{rempe2026kimodo} with the same poses and wrist inputs.
Our motion prior follows the wrists with an error of $0.3\text{mm}$ and reconstructs the body with a mean per-joint error of $1.6\text{cm}$, compared to $44\text{mm}$ and $6.6\text{cm}$ for Kimodo.
The sub-millimeter error of wrist following is attributed to a smoothing post-processing pass, otherwise the conditions are followed exactly by design.
When only the first and the last pose are given, on 256 windows of the Kimodo benchmark, the mean per-joint error is $6.3\text{cm}$, compared to $9.6\text{cm}$ for Kimodo.

\mypara{Head direction. } When we render the egocentric views directly from the prior, we find the prior rarely produces a suitable head direction.
Thus we post-process the trajectories so the head direction is suitable for the task by providing an appropriate target gaze point.
While walking, the person looks at a point on the path $2.5\text{m}$ ahead, and while reaching and manipulating, the gaze target is the grasp position on the part.
The targets are blended over 45 frames as the person arrives at the part.

In natural human motion, the eyes move separately from the head, with the head turning less than the gaze. 
To model the head motion correctly, we measure the correlation between the head and the gaze on 234 sequences from Nymeria~\cite{ma2024nymeria} which provides eye and head tracking.
We find that the eyes look down relative to the head by $10^\circ$ to $30^\circ$.
When the person looks to the side, the eyes cover 25\% of the turn and the head covers the remaining 75\%. 
Hence, we remove the rotation of the eyes from the gaze to obtain the direction of the head.
We apply the resulting rotation to the neck and head joints, limited such that the pose stays within the 99th percentile of the pose prior.

\section{Deformable Hand Simulation}
\label{supp:sec:method:hand_simulation}

To make the manipulation physically consistent and to produce realistic contacts, we simulate the hand and the part with a \textit{deformable hand model} (main paper \cref{sec:methodology:hand_simulation}).

Our pipeline requires a hand model that is driven by the MANO poses, provides the contact forces for each finger, and is fast enough to be evaluated.
Existing deformable hand models satisfy these requirements only partially.
Some deform the surface with the pose but do not provide the contact forces~\cite{li2022nimble,moon2020deephandmesh}. Others provide finite-element models of the hand anatomy and the contact forces, but are built from the MRI scans of individual subjects and are not driven by MANO poses~\cite{wang2019hand,zheng2022simulation}.
Hence, we build our own model.

We first describe the hand tissue model, a finite-element model of the hand (\cref{supp:sec:method:hand_tissue}).
As solving this model is expensive, we train a learned contact model on its solutions (\cref{supp:sec:method:contact_model}).
Finally, we describe how the learned contact model is used to simulate the manipulation (\cref{supp:sec:method:simulation_details}).

\subsection{Hand tissue model}
\label{supp:sec:method:hand_tissue}
\begin{figure*}[t]
\centering
\includegraphics[width=\textwidth]{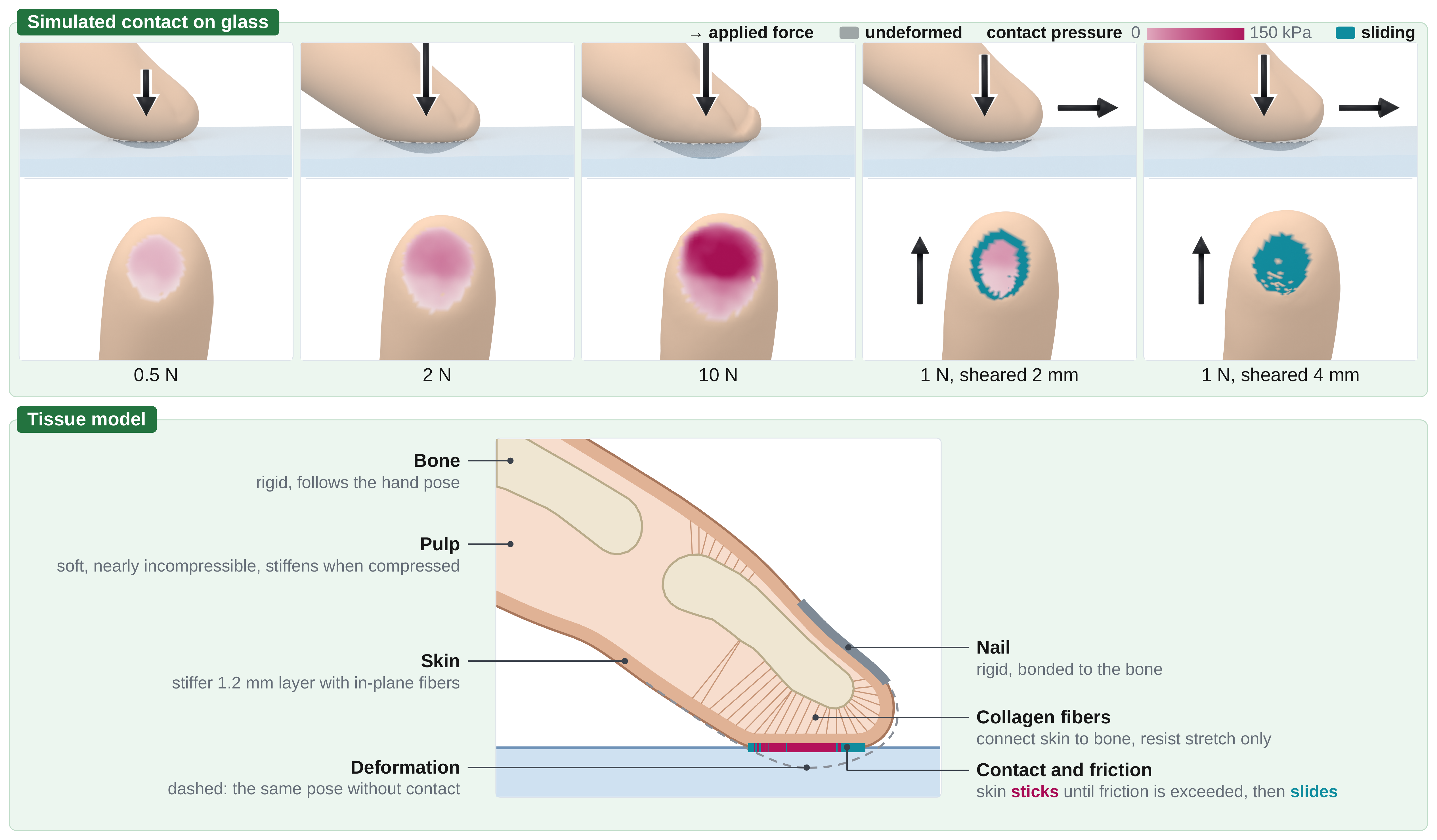}
\caption{\textbf{Deformable hand model.} We use a \emph{deformable hand model} to simulate how hand deformations influence the applied forces during grasping. At the top, a series of views shows the contact pressure during pressing of the fingertip and sliding against the surface. The underlying tissue model incorporates several anatomical features (bone, skin, nail, etc.) to compute the deformation and resulting contact and friction forces.
}
\label{fig:deformable_hand_figure}
\end{figure*}

The hand tissue model specifies how the hand deforms in contact and which forces the hand exerts on the object.
The model has four components (\cref{fig:deformable_hand_figure}, bottom): rigid bones and nails, a soft pulp, a stiffer skin, and collagen fibers that connect the skin to the bones.
We provide all constants used in our hand model in \cref{tab:hand_tissue_constants}.

\mypara{Geometry. } We use the subdivided MANO mesh with $26367$ vertices as the skin.
Under the skin we place 20 rigid bones, \ie, the 14 bones of the fingers, the 5 bones of the palm, and one block for the wrist bones.
We set the height of the bone in each fingertip from MRI measurements~\cite{dallard2018}, and attach a rigid nail to this bone.
We fill the volume between the skin and the bones with $381829$ tetrahedra~\cite{si2015tetgen}, where the outer layer of this volume is the skin, and the rest is the pulp.
For a hand pose $(\theta_g,\theta)$, the bones and nails move rigidly with their joints, and the tissue deforms from the pose given by linear blend skinning.

\mypara{Material. } The tissue is an elastic material, which stores energy when deformed.
Given the deformation gradient of a tetrahedron $\mathbf{F}$, the energy density of the tetrahedron $\Psi$ is composed of two terms -- $\Psi_{\text{tissue}}$ for the tissue itself and $\Psi_{\text{fiber}}$ for the collagen fibers:
\begin{equation}
\begin{aligned}
\Psi ={}& \Psi_{\text{tissue}} + \Psi_{\text{fiber}},\\
\Psi_{\text{tissue}} ={}& \tfrac{\mu_t}{2}\,(I_1-3) + \mu_t c_2\,(I_1-3)^2\\
&-\mu_t\,(J-1),\\
\Psi_{\text{fiber}} ={}& \tfrac{k_1}{2k_2}\Big(\exp\big(k_2\,[I_4-1]_+^2\big)-1\Big),
\end{aligned}
\label{eq:tissue_energy}
\end{equation}
where $I_1=\operatorname{tr}(\mathbf{F}^{\top}\mathbf{F})$ measures the change in shape, $J=\det\mathbf{F}$ the change in volume, and $I_4=\lVert\mathbf{F}\mathbf{d}\rVert^2$ the stretch along the fiber direction $\mathbf{d}$.
The first term of $\Psi_{\text{tissue}}$ resists the change in shape~\cite{smith2018stable}, and the second term makes the tissue stiffer the more it is deformed.
$\Psi_{\text{fiber}}$ resists the stretch along the fibers and is zero when the fibers are compressed.
In the pulp of the fingers, the fibers run from the skin to the nearest bone, and make the pad soft at a light touch and stiff once the fibers are stretched.
In the skin, the fibers lie in the plane of the skin and make the pad stiff against shear.

The tissue is nearly incompressible, which we model with an energy to capture the change in volume at each vertex of the tetrahedra:
\begin{equation}
\Psi_{\text{vol}} = \tfrac{\kappa_t}{2}\,\big(\bar J-1\big)^2 ,
\label{eq:tissue_volume}
\end{equation}
where $\bar J$ is the change in volume averaged over the tetrahedra around the vertex~\cite{bonet1998simple}.
Measuring the change in volume per vertex keeps the tetrahedra from becoming artificially stiff.
The stiffness $\mu_t$ and $\kappa_t=\lambda_t+\mu_t$ follow from the Young's modulus $E$ and the Poisson's ratio $\nu$ of each layer.

\mypara{Contact. } A barrier energy~\cite{li2020incremental} keeps the skin outside the object.
Friction follows Coulomb's law with coefficient $\mu$, \ie, a skin vertex sticks to the object until the friction limit is exceeded, and then slides (\cref{fig:deformable_hand_figure}, top right).

\mypara{Calibration. } We set the constants within the ranges reported for human fingers.
We calibrate the fibers and the Poisson's ratio of the pulp on two in-vivo measurements of a fingertip pressed on a surface, \ie, the indentation of the pad as a function of the force~\cite{serina1997force,wu2003}, and the shape of the pressure distribution~\cite{pawluk1999}.
After calibration, the pad is indented by $1.88\text{mm}$ at $1\text{N}$ and $2.25\text{mm}$ at $2\text{N}$, against $1.83\text{mm}$ and $2.31\text{mm}$ in the measurements.

\mypara{Validation. } We check the model against measurements that were not used for the calibration.
The indentation of the pad at $2\text{N}$ matches the MRI measurements ($1.76\text{mm}$ against $1.8\pm0.3\text{mm}$~\cite{dallard2018}).
The contact area is $20$--$50\%$ smaller than measured on glass~\cite{delhaye2014dynamics,dzidek2017}.
Under shear, the pad is softer than measured ($0.34\text{N/mm}$ against $0.5$--$2\text{N/mm}$) and slides fully after $3$--$3.5\text{mm}$, against $2$--$3\text{mm}$~\cite{delhaye2014dynamics,barrea2018}.
Above $2\text{N}$ the pad stiffens faster than measured.
Overall, the model reproduces the indentation of the pad under load, which determines the forces of a grasp, and is softer than a real finger under shear.
Improving the model under shear requires more complex tissue modeling and calibration, which is left for future work.

\begin{table}[t]
\centering
\caption{Constants of the hand tissue model. The pulp of the palm has no fibers.}
\small
\begin{tabular}{@{}llr@{}}
\toprule
Component & Constant & Value \\
\midrule
Pulp & $E$, $\nu$ & $5\text{kPa}$, $0.4995$ \\
 & $c_2$ & $1$ \\
 & $k_1$, $k_2$ (fingers) & $18.75\text{kPa}$, $5$ \\
Skin & thickness & $1.2\text{mm}$ (palm $2.2\text{mm}$) \\
 & $E$, $\nu$ & $30\text{kPa}$, $0.4999$ \\
 & $k_1$, $k_2$ & $30\text{kPa}$, $4$ \\
Contact & barrier distance & $20\mu\text{m}$ \\
 & $\mu$ & $1$ \\
\bottomrule
\end{tabular}\label{tab:hand_tissue_constants}
\end{table}

\subsection{Learned contact model}
\label{supp:sec:method:contact_model}
Solving the hand tissue model takes from seconds to minutes per hand pose, which is too slow for simulating every frame of a motion.
The learned contact model predicts the same deformation and forces with one evaluation of a graph network, in about $3\text{ms}$.

\mypara{Graph and inputs. } The network operates on the part of the skin near the contact, \ie, the skin vertices within $12\text{mm}$ of a vertex that is closer than $1\text{mm}$ to the object.
We connect each vertex to the 12 nearest vertices on the surface of the hand at rest.
As input, each vertex is given three kinds of features.
The location of the vertex on the hand is given by the position and normal at rest, the finger segment, and the thickness of the tissue over the bone.
The relation of the vertex to the object is given by the signed distance from the vertex of the posed, undeformed hand to the object, and by the normal of the object.
The sliding of the vertex is given by the displacement of the vertex along the surface of the object since the vertex came within $0.5\text{mm}$ of the object.
We also provide the friction coefficient $\mu$.

\mypara{Outputs. } For each vertex $i$ with area $a_i$, the network predicts the displacement $\Delta\mathbf{x}_i$ of the skin, the pressure $p_i$, the direction $\hat{\mathbf{n}}_i$ along which the pressure acts, and the friction $\boldsymbol{\tau}_i$ per unit area.
The force of vertex $i$ on the object is
\begin{equation}
\mathbf{f}_i=\big(p_i\,\hat{\mathbf{n}}_i+\boldsymbol{\tau}_i\big)\,a_i ,
\label{eq:contact_force}
\end{equation}
and the force and the moment of the hand on the object are the sums of the forces $\mathbf{f}_i$ and of their moments.

\mypara{Training data. } We train the network on solutions of the hand tissue model.
Each training sample is a contact, \ie, a short sequence of states in which the hand presses on an object and then moves.
We use $26857$ samples with $733\text{k}$ states, in four contact regimes.
In the first ($24734$ samples), the hand in a random pose is pressed against a plane, sphere, capsule, box or torus with a force of $0.2$--$8\text{N}$ for the fingers and $0.5$--$25\text{N}$ for the palm, and is then slid by $1$--$5\text{mm}$, rolled by $5$--$20^\circ$ or twisted by $5$--$25^\circ$, with $\mu$ between $0.3$ and $1.5$.
In the second ($1877$ samples), the hand closes on objects in grasps from OakInk~\cite{yang2022oakink} and GRAB~\cite{taheri2020grab} with $0.5$--$6\text{N}$ per finger.
In the third ($185$ samples), the hand closes on articulated parts in grasps produced by our grasp synthesis with $4\text{N}$ per finger.
In the fourth ($3063$ samples), the fingers pinch an object and pull.
We hold out 10\% of the samples for evaluation.

\mypara{Architecture and losses. } The network is a MeshGraphNet~\cite{pfaff2021learning} with 10 message-passing layers of width 128 ($1.26\text{M}$ parameters).
The loss compares the prediction with the solution of the hand tissue model, marked by $\star$, per vertex and for the total force $\mathbf{F}=\sum_i\mathbf{f}_i$:
\begin{equation}
\begin{aligned}
\mathcal{L} ={}& \textstyle\sum_i w_i\,\lVert\Delta\mathbf{x}_i-\Delta\mathbf{x}_i^\star\rVert^2/\ell_x^2\\
&+4\textstyle\sum_i w_i\,\big(\rho(p_i)-\rho(p_i^\star)\big)^2\\
&+\textstyle\sum_i w_i\,H\big(\lVert\boldsymbol{\tau}_i-\boldsymbol{\tau}_i^\star\rVert/\tau_0\big)\\
&+4\textstyle\sum_i \rho(p_i^\star)\,\big(1-\hat{\mathbf{n}}_i\cdot\hat{\mathbf{n}}_i^\star\big)\\
&+10\,\lVert\mathbf{F}-\mathbf{F}^\star\rVert^2\big/\big(F_{\text{peak}}^2+F_0^2\big),
\end{aligned}
\label{eq:contact_loss}
\end{equation}
where $\rho(p)=\log(1+p/p_0)$ compresses the range of the pressures, $H$ is the Huber loss, and $F_{\text{peak}}$ is the largest force of the contact.
The weight $w_i$ is $10$ for the vertices that carry pressure or lie within $2\text{mm}$ of the object, and $1$ otherwise.
The scales are $\ell_x=0.5\text{mm}$, $p_0=10\text{kPa}$, $\tau_0=3\text{kPa}$ and $F_0=0.05\text{N}$.
One more term, with weight $20$, penalizes a predicted skin that lies more than $0.05\text{mm}$ deeper in the object than the skin of the hand tissue model.

\mypara{Training.} We use the AdamW~\cite{loshchilov2019decoupled} optimizer with a batch size of 32.
We train the network in six stages for 26 epochs in total, with the peak learning rate decreasing from $10^{-3}$ to $10^{-4}$, where each stage adds a contact regime or a term of the loss.
One epoch takes $52$ minutes on one L40S GPU.

\mypara{Evaluation. } We measure the error of the total force on the held-out contacts, relative to the largest force of the contact (\cref{tab:contact_model_eval}).
The error is $3.2$--$5.0\%$, including on object shapes that were never used for training.

\begin{table}[t]
\centering
\caption{Error of the total force predicted by the learned contact model on held-out contacts. The error of a state is the difference between the predicted and the true force, as a fraction of the largest force of the contact. We average this error over the states of each contact and report the median over the contacts.}
\small
\begin{tabular}{@{}lrr@{}}
\toprule
Contacts & Number & Force error \\
\midrule
Presses on primitives & $2463$ & $4.8\%$ \\
Presses on unseen shapes & $393$ & $4.7\%$ \\
OakInk grasps & $80$ & $4.8\%$ \\
GRAB grasps & $82$ & $3.2\%$ \\
Grasps on articulated parts & $19$ & $5.0\%$ \\
Pinch and pull & $306$ & $5.0\%$ \\
\bottomrule
\end{tabular}\label{tab:contact_model_eval}
\end{table}

\begin{table}[t]
\centering
\caption{Constants of the simulation. $m$ is the mass of the part and $r_g$ the radius of gyration of the part about the joint axis.}
\small
\begin{tabular}{@{}llr@{}}
\toprule
Component & Constant & Value \\
\midrule
Part & $M_f$ & $r_g\max(2\text{N},\,0.05\,mg)$ \\
 & $\dot q_0$ & $2^\circ/\text{s}$ \\
 & $c_v$ & $M_f/(2\,\text{rad/s})$ \\
 & counterbalance & mass above $1\text{kg}$ \\
Wrist & $k_t$ & $2000\text{N/m}$ \\
 & $k_r$, $k_c$, $k_h$ & $10$, $6$, $60\,\text{N\,m/rad}$ \\
 & $t_d$ & $0.15\text{s}$ \\
Fingers & $\mu$, $\eta$ & $1$, $0.3$ \\
 & $N_{\min}$, $T_{\min}$ & $1.25\text{N}$, $2.5\text{N}$ \\
 & $T_{\max}$ & $8\text{N}$ \\
 & $F_{\max}$ thumb & $25\text{N}$ \\
 & $F_{\max}$ fingers, palm & $15\text{N}$, $40\text{N}$ \\
\bottomrule
\end{tabular}\label{tab:simulation_constants}
\end{table}

\subsection{Simulation details}
\label{supp:sec:method:simulation_details}
The simulation replaces the kinematic motion of the hand and the part with a motion driven by the contact forces.
The input is the hand path planned for the grasp (\cref{sec:methodology:planning}), \ie, the hand moved rigidly with the part.
We simulate three phases, \ie, the last 16 frames of the reach, in which the fingers close on the part, the manipulation, and the first 24 frames after the release, in which the hand leaves the part.
On each frame of the manipulation, we first solve for the state of the part under the forces of the hand, then for the displacement of the hand from the hand path, and finally for the pose of the fingers with which each finger presses with a target force set from the load of the part.
All constants are listed in \cref{tab:simulation_constants}.

\mypara{Part model. } The part resists the hand with inertia, friction and weight.
For a part with joint state $q$, the moment that the hand has to apply about the joint axis is composed of 5 terms:
\begin{equation}
\begin{aligned}
M_{\text{part}} ={}& I\,\ddot q
+M_f\tanh(\dot q/\dot q_0)
+c_v\,\dot q\\
&-M_g(q)
+M_{\text{cb}}(q).
\end{aligned}
\label{eq:part_model}
\end{equation}
The first term is the inertia of the part, with the moment of inertia $I$ computed from the mass and the geometry of the part.
The second and third terms are the friction of the joint, \ie, a constant friction $M_f$ that opposes the motion, and a friction that grows with the speed.
The fourth term is the moment of gravity $M_g$.
The last term is a counterbalance $M_{\text{cb}}=M_g$, applied to heavy parts on a horizontal hinge such as an oven door, which stay where the hand leaves them.
The state of the part on each frame is the state $q$ at which the moment of the contact forces $\mathbf{f}_i$ (\cref{eq:contact_force}) about the joint axis equals $M_{\text{part}}$, with $\dot q$ and $\ddot q$ computed from the previous frames.
Prismatic joints use the same model with forces along the joint axis.

\mypara{Wrist. } The wrist is modeled as a spring that ties the hand to the hand path, and is additionally penalized for deviating from the comfortable wrist orientation.
Let $\Delta\mathbf{t}$ and $\Delta\mathbf{r}$ be the translation and the rotation of the hand away from the hand path.
The arm acts on the hand with the force and the moment
\begin{equation}
\begin{aligned}
\mathbf{F}_{\text{arm}} ={}& -k_t\,\Delta\mathbf{t} - k_t t_d\,\Delta\dot{\mathbf{t}} - \hat{\mathbf{F}},\\
\mathbf{M}_{\text{arm}} ={}& -k_r\,\Delta\mathbf{r} - k_r t_d\,\Delta\dot{\mathbf{r}} - \hat{\mathbf{M}}\\
&-k_c\,G^{\top}\big(s_c(\Delta\mathbf{r})-s_c(\mathbf{0})\big)\\
&-k_h\,G^{\top}s_h(\Delta\mathbf{r}).
\end{aligned}
\label{eq:wrist_spring}
\end{equation}
The first two terms of each line are a spring that pulls the hand back to the hand path, and a damper that keeps the hand from oscillating.
$\hat{\mathbf{F}}$ and $\hat{\mathbf{M}}$ are the force and the moment that the part requires (\cref{eq:part_model}), so that the arm carries the load of the part with the hand on the hand path.
The last two lines keep the wrist natural, where $s_c$ is how far the wrist angles lie outside the comfortable range of the wrist, $s_h$ is how far the wrist angles lie outside the range of real wrists, and $G$ maps both to a moment on the hand.
The displacement of the hand on each frame is the displacement at which the force and the moment of the arm balance the force and the moment of the part on the hand.

\mypara{Finger forces. } The target forces of the fingers follow how people regulate their grip -- the fingers squeeze just enough for friction to carry the load, with a safety margin.
The grasp holds the part between the two contact regions of an opposition (\eg, the thumb against the other fingers), which we call the \emph{sides} of the grasp.
With $\mathbf{F}$ the force of the hand on the part on the current frame, each of the $n$ sides carries the load $\mathbf{F}/n$, with the component $a_s$ along the contact normal of side $s$ and the component $t_s$ along the surface.
The normal force of side $s$ is
\begin{equation}
\begin{aligned}
N_s ={}& N_0 + a_s,\\
N_0 ={}& \max_{s'}\Big[\max\big(N_{\min},\,(1+\eta)\,t_{s'}/\mu\big)-a_{s'}\Big].
\end{aligned}
\label{eq:grip_law}
\end{equation}
$N_0$ is the squeeze shared by all sides, \ie, the smallest squeeze with which every side presses with at least $N_{\min}$ and carries the load $t_s$ by friction with the margin $\eta$.
The target force of each finger of side $s$ is the total force $\sqrt{N_s^2+t_s^2}$ of the side divided by the number of fingers on the side, and at least $T_{\min}$.
The target force rises by at most $1\text{N}$ and falls by at most $0.25\text{N}$ per frame, and stays below $T_{\max}$, the largest force in the training data of the learned contact model.
To stay within human bounds, a finger whose force exceeds $F_{\max}$ opens until the force is within the bound.

\mypara{Closing the fingers. } On each frame, the fingers move until each finger carries the target force, with the learned contact model evaluated after every move.
A finger with a force below the target closes, \ie, the contact points of the finger move along the inward normal of the part by up to $0.15\text{mm}$, with each joint rotating by at most $2^\circ$.
A finger with a force above $1.3$ times the target opens by $0.3\text{mm}$, and a finger in between holds.
The closing stops when no finger moves.

\mypara{Approach and release. } During the approach, the fingers close along the normals of their contacts as the palm nears the part, each finger as far as the finger can close without pressing on the part.
During the release, the hand moves away from the part along a collision-free direction, chosen close to the direction in which the body moves the hand, while the fingers relax.

\mypara{Output. } The simulated state of the part and the simulated hand replace the kinematic ones.
On each frame, the arm of the body is corrected by inverse kinematics to follow the palm of the simulated hand.

\begin{figure*}[tp]
\centering
\includegraphics[width=0.95\textwidth]{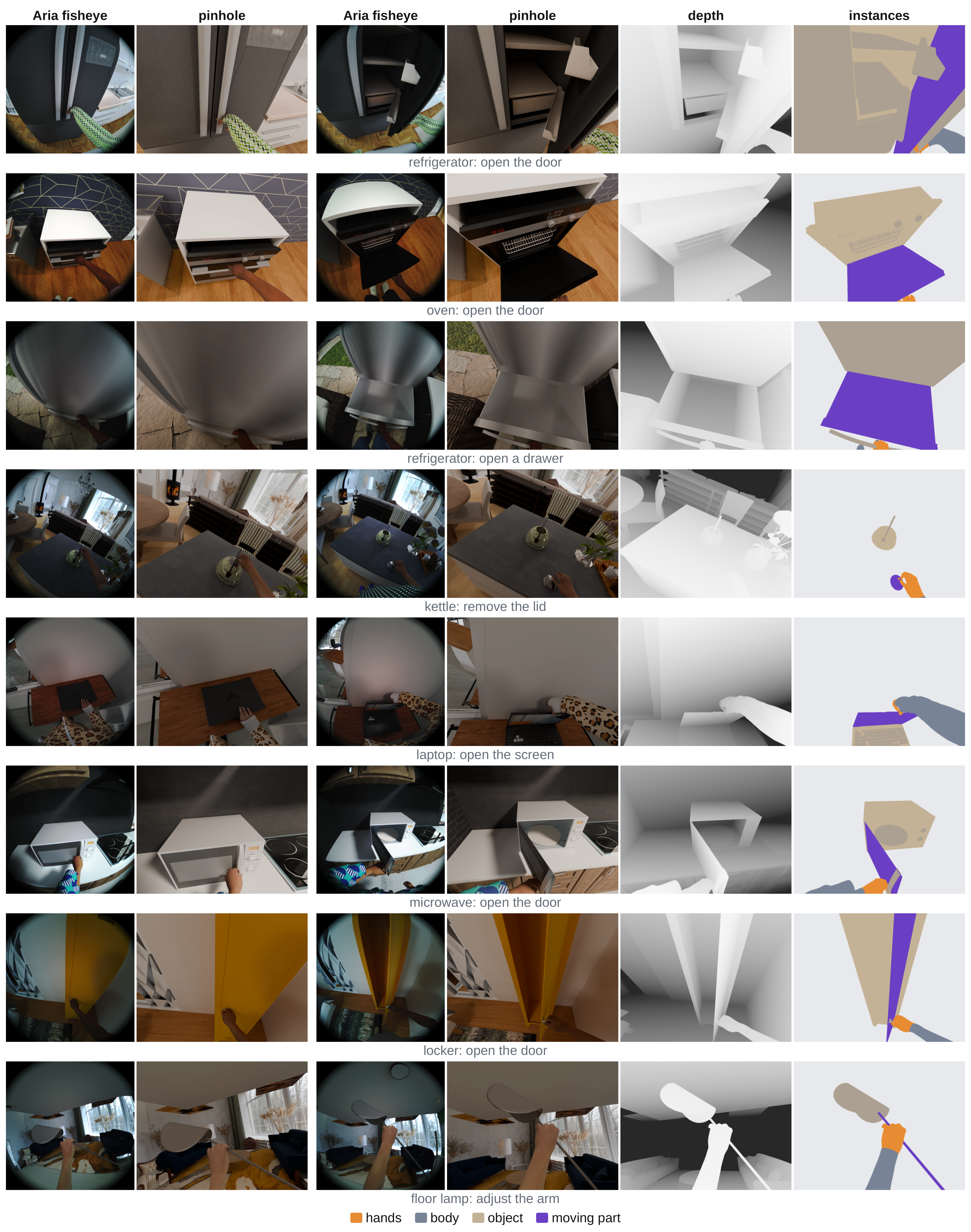}
\caption{\textbf{Examples from \dataset.} For each generated interaction sequence, we provide renderings with different camera configuration (Aria fisheye, pinhole), different modalities (RGB, depth, instance masks).
We provide additional samples with 3D visualizations and rendered videos with egocentric and exocentric views on our website.
} \label{fig:dataset_samples_figure}
\end{figure*}

\begin{figure*}[t]
\centering
\includegraphics[width=\textwidth]{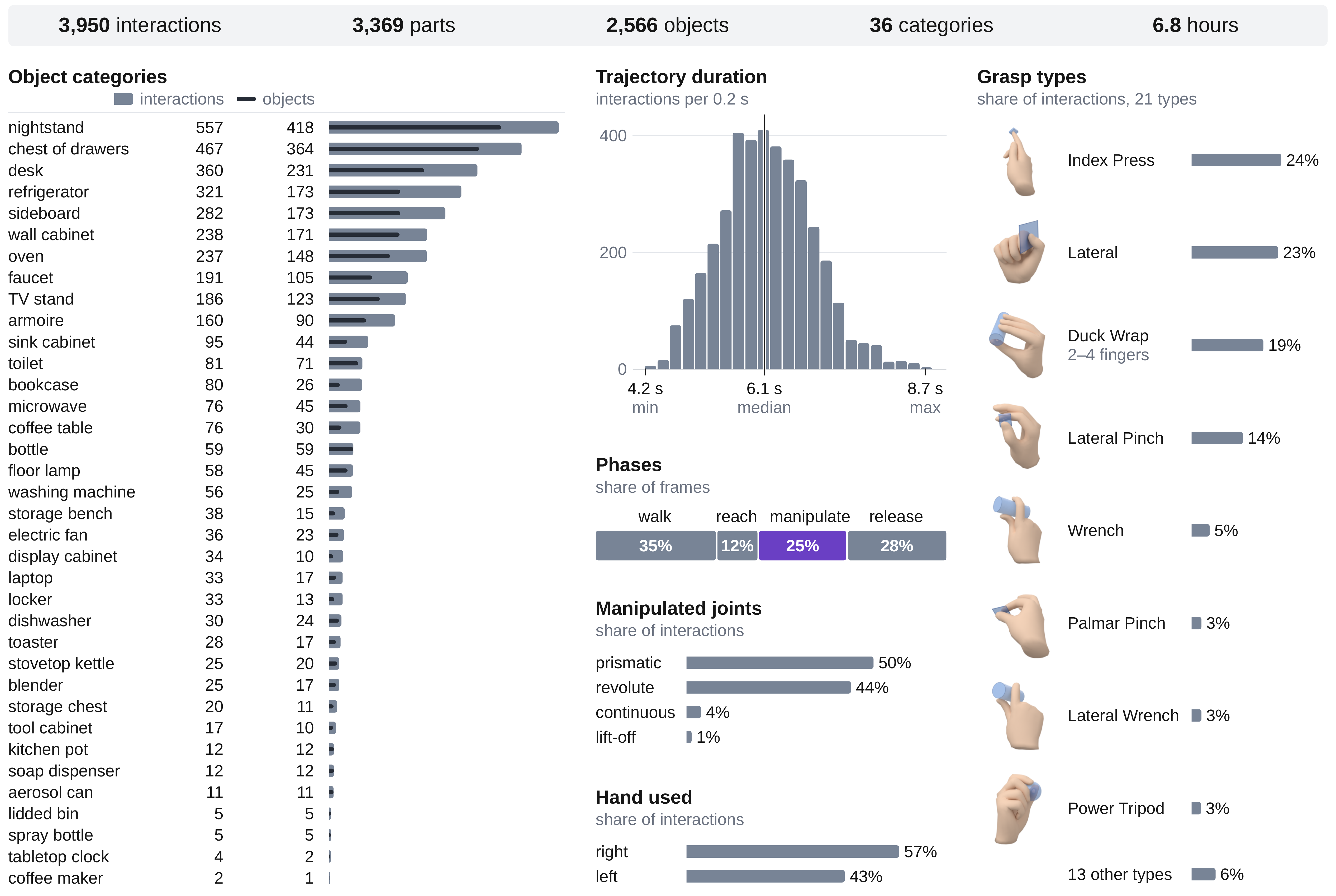}
\caption{\textbf{\dataset statistics.} We generate 3,950 human-object interactions with 3,369 parts over 2,566 different objects from 36 categories, comprising 6.8 hours of interaction data.}
\label{fig:dataset_statistics_figure}
\end{figure*}

\section{\dataset details}
\label{supp:sec:dataset_details}
This section describes the construction of \dataset (\cref{supp:sec:dataset_construction_details}) and provides statistics and examples (\cref{supp:sec:dataset_statistics_and_examples}).

\subsection{Dataset construction details}
\label{supp:sec:dataset_construction_details}
We begin by placing the articulated objects into the scenes, and generating the interaction trajectories. Finally, we render the trajectories.
Having the full body allows us to render egocentric videos in addition to exocentric videos.

\mypara{Scene construction. } Starting with 211 HSSD scenes~\cite{khanna2024hssd}, we search for placement of the Artiverse objects~\cite{iliash2026artiverse}.
We keep the original placements of the HSSD objects that are in Artiverse and use GPT-6.1 agent for inserting the objects into the scene.
The agent is prompted to begin with producing the heuristics for inserting the objects into the scenes and then validates and refines each placement if needed. 
The agent is free to add geometry to the scene (\eg, adding compartments for built-in ovens) or modify the existing geometries by moving or removing them.  
We keep all proposed placements if they do not break the requirements on collisions and support, otherwise they are sent back to the agent to iterate.
The resulting dataset uses 209 scenes with \ourdatarooms rooms.

\mypara{Human bodies. } We use BEDLAM2~\cite{tesch2025bedlam2} to seed the human body shapes, skin textures, clothes, shoes and hair.
We end up with 49 body shapes in total (17 male, 32 female) with the height in the $1.60\text{m}$ to $1.84\text{m}$ range.

\mypara{Rendering. } We render using the Cycles engine in Blender~\cite{blender}.
We use 64 samples for rendering and denoise using DLSS ray reconstruction~\cite{dlss4}, at 30 frames per second.
We add an environment map and the ceiling lights to each scene.
The egocentric camera is placed between the eyes and moves rigidly with the head.
We render using two camera models -- a regular pinhole camera (fov $90^\circ$, resolution $1280\times960$) and the Aria fisheye~\cite{engel2023aria} (resolution $1408\times1408$).

\mypara{Aria camera simulation. } We simulate the lens and the sensor of the Aria RGB camera.
We take the pose of the camera on the head and the fisheye lens model from the calibration to the real device.
We render a fisheye image with a field of view of $136^\circ$ and warp the image to the lens model.
We then simulate the effects of the sensor, \ie, motion blur, rolling shutter, automatic exposure and white balance, lens blur and chromatic aberration, vignetting, sensor noise, and the tone curve of the camera. 
We fit the parameters of these effects based on 48 recordings from EgoExo4D~\cite{grauman2024egoexo4d}.
We also provide a clean version of each Aria video without blur and noise.

\mypara{Modalities. } For each frame, beyond RGB, we render metric depth map and the instance map.
For the instance map we separate the body, two hands, base part of the object and an articulated part.

\mypara{Simulation replayability. } To achieve high replayability success, we verify the initial trajectories.
Initially, we achieve 79\% physics-based replay success.
For the remaining 21\%, we attempt re-generating the trajectories with alternative grasps.
The final replay success is 95\%.

\subsection{Dataset statistics and examples}
\label{supp:sec:dataset_statistics_and_examples}

\dataset contains \ourdatainteractions interactions with \ourdataparts parts of \ourdataobjects objects from \ourdatacategories categories, for a total of \ourdatahours hours.
We show samples in \cref{fig:dataset_samples_figure} and in the supplementary video, the statistics in \cref{fig:dataset_statistics_figure}.

\mypara{Trajectories. } A trajectory has a median length of $6.1\text{s}$ and lasts between $4.2\text{s}$ to $8.7\text{s}$. 
Walking to the object takes 35\% of the frames, reaching 12\%, manipulating the part 25\%, and releasing the part 28\%.
Half of the manipulated joints are prismatic (50\%), followed by the revolute (44\%) and continuous (4\%) joint, with 1\% of interactions featuring lift-off parts (\eg, kettle lids).

\mypara{Grasps. } The interactions use 21 grasp types from our taxonomy.
The most frequent ones are pushing with the index finger (24\%), the lateral grasp (23\%), the wraps (19\%), and the lateral pinch (14\%).
The left hand is used in 43\% of the interactions and the right hand in 57\%.

\section{Experiment Details}
\label{supp:sec:experiment_details}

\subsection{Pipeline Evaluation Details}
\label{supp:sec:experiments:pipeline_details}

We compare interaction trajectories generated by our pipeline (\pipeline) with that of CoDA and GPT-6 Astra. Both CoDA and GPT-6 Astra receive the pose from the first frame of the ground truth (GT) trajectory.  For \pipeline, we provide only the start and end state of the object part, together with an interaction schema as input. 

\mypara{ParaHome data details.} We use a subset of ParaHome~\cite{kim2025parahome} trajectories for evaluation.  Out of 12 parts and 24 corresponding interactions (e.g. opening/closing, rotating clockwise/counterclockwise), we sample 3 trajectories per interaction from the held-out set, for a total of 72 trajectories.
Trajectories with multiple parts being articulated or including the base part motion are excluded.
The quality of ParaHome meshes is low, missing important geometric details such as handles.
Hence, we use Opus 5.5 to create high-quality posed digital twins, achieving $<2 \text{mm}$ average reconstruction error, as well as reducing object self-collisions.
We find that agentic remeshing does not influence the metrics significantly, including replay in simulation (\cref{tab:datasets}).

Another artifact of ParaHome is a significant jitter of the objects that are being interacted with.
This is particularly bad for smaller objects such as the laptop and the trash bin, where the base part tilts by up to $36^\circ$ and penetrates the table a few centimeters when sitting flat on the table.
Hence, we further repair the motion trajectories by fixing the base part.

\mypara{SuperDex setup.} We use SuperDex~\cite{metasuperdex} for computing simulation-based metrics. To simplify evaluation, we modify simulation to cancel out the effects of gravity on the part joints. 
Otherwise some parts in the ground truth scenes can move without any force from the end effector.
We also ensure that objects are assigned realistic part weights and friction parameters.
We simulate at 30 frames per second with 4 substeps per frame and 16 solver iterations per substep.
The friction coefficient between the hand and the part is 1.
The joint of each part resists the motion with a friction force of 5\% of the part weight, and at least $2\text{N}$.
The wrist follows the given pose with a stiffness of $2000\text{N/m}$ and a force limit of $100\text{N}$.

\mysubpara{Finger forces.}
We consider three cases for evaluation:
1) kinematics, no post-processing (no pressing);
2) kinematics with pressing force post-processing (pressing);
3) dynamic forces (own forces) generated by each method (only applicable for our \pipeline). 
In our pipeline, the hand follows the given poses through spring-models for each finger. We limit the force at the fingertips to $25\text{N}$ for the thumb, $15\text{N}$ for the index and the middle finger and $10\text{N}$ for the ring and the little finger.
As our method outputs finger forces, we apply the forces directly during simulation.
However, since the baselines are kinematic, we post-process the kinematic outputs to press the fingers within $5\text{mm}$ of the part and apply force equal to 25\% of the limits (parameters set based on performance on the validation split).
We evaluate each method (including ours) with both the post-processing pressing rule applied and without.

\mysubpara{Results.}
\cref{tab:equal_setting} reports the comparisons under these three cases, with physics simulation success rate in the main paper \cref{tab:pipeline_results} corresponding to the best results for each method (pressing for the baselines, and own forces for \pipeline).
We find that the pressing rule we adopted is beneficial for all the baselines and the ground truth, as well as our method when own forces are not used.
Overall, the relative ranking of the methods is not affected by how the finger forces are applied.

\begin{table}[h]
\caption{Physics-based simulation success (\%) on the 72 test ParaHome trajectories under different rules for the finger forces.}
\label{tab:equal_setting}
\centering
\small
\setlength{\tabcolsep}{4pt}
\begin{tabular}{@{}lrrr@{}}
\toprule
Method & No pressing & Pressing & Own forces \\
\midrule
Ground truth & 33 & 38 & -- \\
CoDA & 18 & 19 & -- \\
GPT-6 Astra (low) & 14 & 14 & -- \\
GPT-6 Astra (high) & 28 & 30 & -- \\
\pipeline (ours) & 74 & 79 & 87 \\
\bottomrule
\end{tabular}
\end{table}

\mypara{Trajectory Error.}
Commonly-adopted metric for measuring articulated object states, RMSE, is computed separately for translational and rotational motions, as they come in different units.
Moreover, using absolute units blurs the errors in manipulating the parts with small motion ranges.
We propose a unified formulation of relative object state error.
Given the simulated joint state $\hat q_t$ (an angle of the revolute joint or displacement of prismatic) at timestep $t$ and the ground truth state $q_t$, we compute normalized state errors $e_t = \frac{|\hat q_t - q_t|}{|q^\mathrm{ext} - q_1|}$, where $q^{\mathrm{ext}}$ is the state furthest from the initial.
We aggregate these errors into \emph{trajectory error} as $\mathrm{TE}=\tfrac{1}{F}\sum_{t=1}^{F}e_t$.
As our method decides the timing of the motion, we align the start of our part motion with the start of the ground truth part motion.

\subsection{Pipeline Compute Analysis}
\label{supp:sec:experiments:pipeline_compute_cost}

The median runtime  (per interaction) of GPT-6 Astra is $3.7$ and $13.6$ minutes for low and high reasoning efforts correspondingly.
CoDA takes $15$ minutes.
Our pipeline runs for $70$ minutes: $14$ minutes for grasp synthesis, $34$ minutes for body motion generation and $19$ for hand simulation, and $3$ for data preparation and loading.
The sequences produced by our pipeline are also longer, with a median of $137$ frames compared to $90$ of each of the baselines.
Our pipeline is, therefore, considerably slower.

\mypara{Grasp synthesis. } The cost of grasp synthesis is dominated by grasp optimization, which takes about $160\text{s}$ per placement.
It is therefore crucial for earlier stages to find the best placements.
For a typical part, the affordance field scores about 18k surface points and 240k candidate chords, of which about 4k are usable.
For each grasp template and hand we sample up to 24 grasp positions, a median of 480 placements over the two directions and 12 rotations. 
The wrist comfort model scores each of these placements in about $0.1\text{s}$, after which 5 positions remain.
Placement scoring then runs on 220 placements in about $0.5\text{s}$ each and the best 4 are optimized.

\mypara{Body motion synthesis. } Body motion synthesis takes a median of 34 minutes, spent in three steps.
First, we optimize the key body poses, which takes about 9 minutes.
As the optimization depends on the initial pose, we start from 46 initial poses and optimize all of them together in a single batch, where one batch takes about 3 minutes.
Second, the motion prior generates the body motion between the key poses, which takes about 19 minutes.
Finally, the motion prior generates 8 candidate motions.

\mypara{Hand simulation. } The hand simulation takes about $10\text{s}$ per frame for about 90 frames.
In each frame of contact, the simulation evaluates the learned contact model for about 160 candidate hand poses, which takes 42\% of the time for the frame. 
One step of the finite element model of our deformable hand takes $4\text{s}$, compared to about $30\text{ms}$ of the learned model.

\subsection{Qualitative Results}
\label{supp:sec:experiments:qualitative_results}
\begin{figure*}[tp]
\centering
\includegraphics[width=\textwidth]{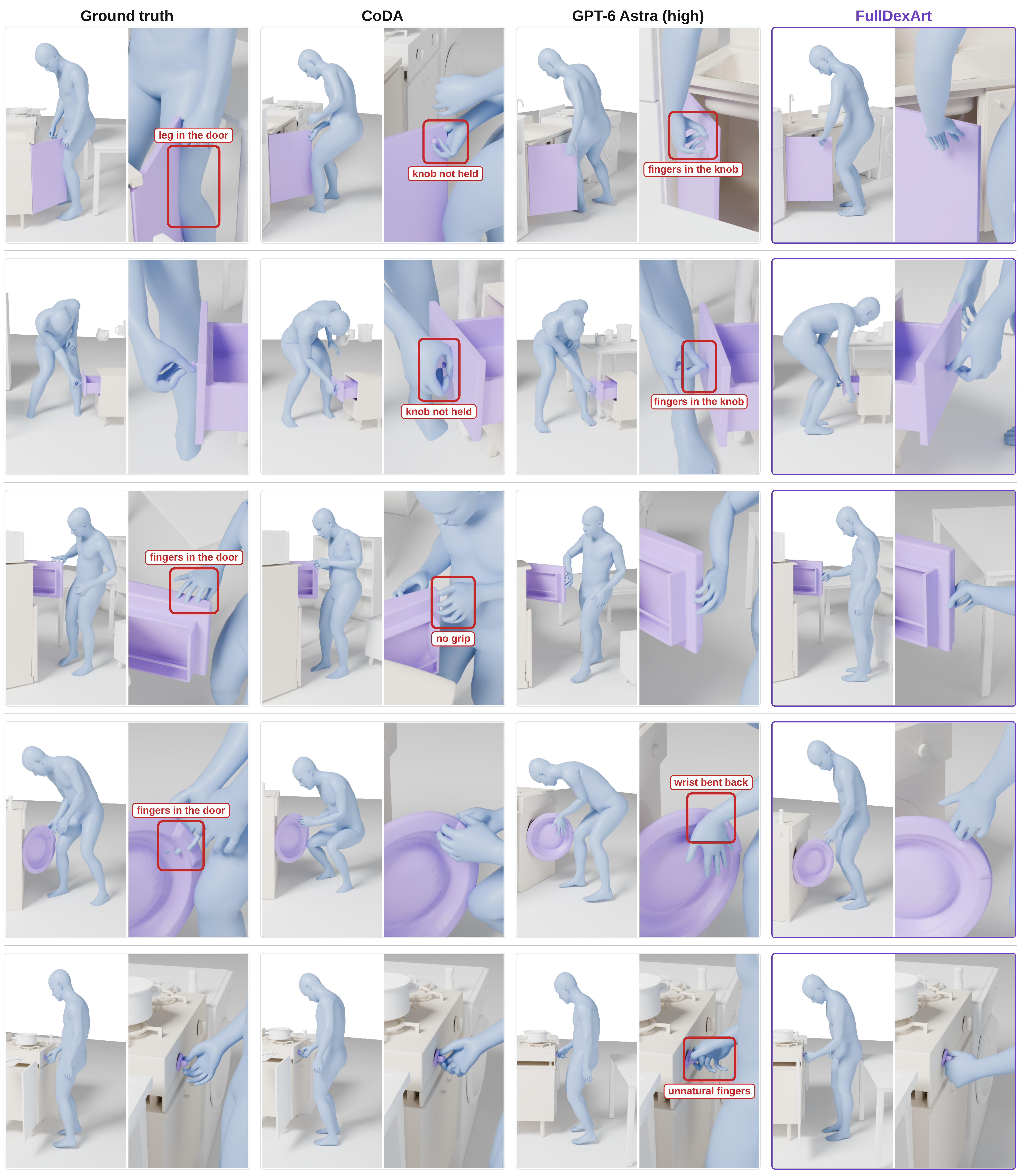}
\caption{\textbf{Comparison of interaction generation.} We compare the ground truth, CoDA, GPT-6 Astra and \pipeline on interactions from ParaHome.
For each method, we show the full body and a close-up of the hand at the same state of the part.
Red boxes highlight the errors.
Due to noise during capture and inaccuracies in the mesh reconstruction, the ground-truth trajectory (column 1) contains intersections between the human and the object.
CoDA (column 2) tend to produce cases where the hand is not contacting with the part during interaction.
Even with high reasoning, GPT-6 Astra (column 3) produces unnatural hand poses and have intersections. 
In comparison, \pipeline (column 4) has better contact, less intersections, and more natural hand and body poses.
}
\label{fig:parahome_comparison_figure}
\end{figure*}

We show qualitative comparisons on ParaHome in \cref{fig:parahome_comparison_figure}.
Compared to the baselines (CoDA~\cite{pi2026coda} and GPT-6 Astra), our interaction trajectories have better contact of the hand with the part being interacted with, less interpenetrations, and more natural hand and body poses.  

\subsection{User Study Details}
\label{supp:sec:experiments:user_study_details}
\begin{figure*}[t]
\centering
\includegraphics[width=\textwidth]{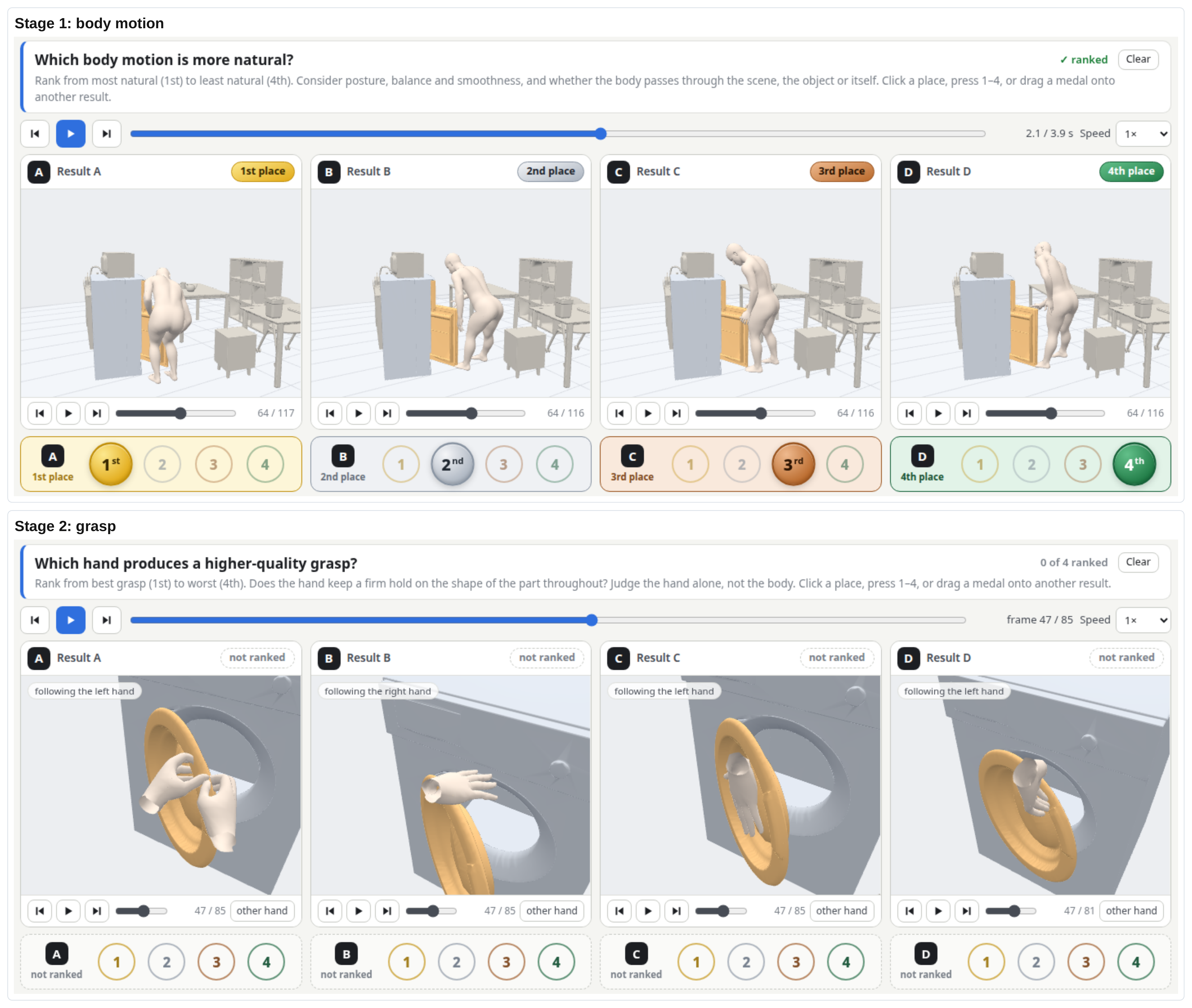}
\caption{\textbf{User study interface.} The user study runs in two stages.
In the first stage, users rank the methods by the realism of the body motion (top).
In the second stage, users rank the methods by the grasp quality (bottom).}
\label{fig:user_study_figure}
\end{figure*}

The study runs in two stages (\cref{fig:user_study_figure}). (1) Users are shown the animated GLBs of full-body trajectories side-by-side and are asked to rank the methods 1-4 based on the realism of the body motion and accounting for the scene context (i.e., penetrations). The motion of the part is kinematic so the simulation-replayability does not affect it. (2) Users are shown the animated GLBs of hands only and are asked to rank the methods by the grasp quality, motion of the parts is once again kinematic.
The two stages are independent and are completed one after another by all the participants. 

\subsection{Ablation details}
\label{supp:sec:ablation_details}
\begin{figure*}[tp]
\vspace{-2em}
\centering
\includegraphics[width=0.95\textwidth]{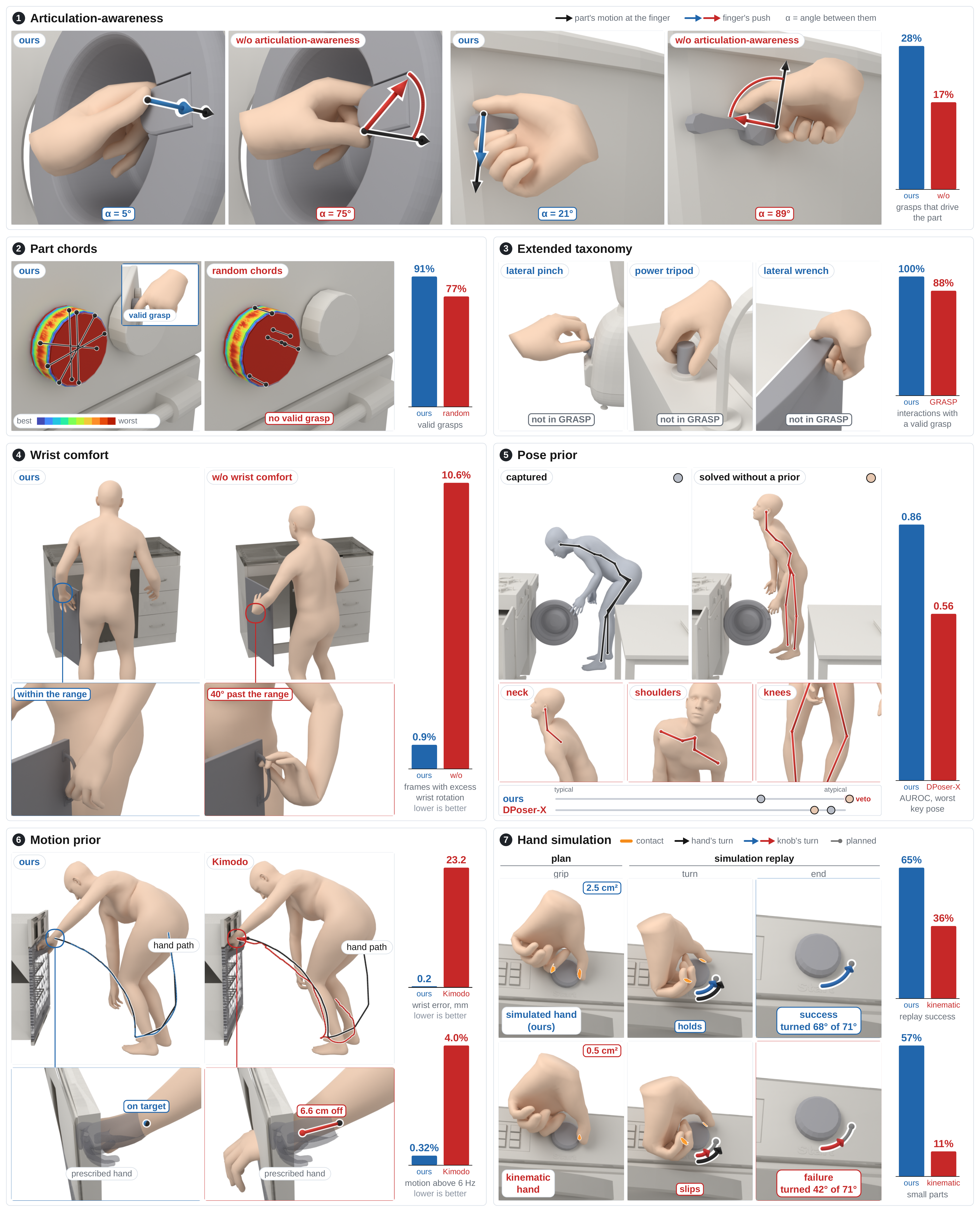}
\caption{\textbf{Ablations examples.} (1) Articulation-awareness improves the grasp placement by making fingers more aligned to the push/pull directions (left) or maximizing the lever arm (right). (2) Part chords over the affordance field, as compared to sampling random squeeze directions, maximize the number of valid grasp placements and make them more optimal cheaply. (3) Extended taxonomy of grasps allows producing more valid interactions. (4) Wrist comfort model helps to filter our anatomically-implausible and less comfortable wrist orientations. (5) Using pose prior as an optimization term helps improving pose plausibility; moreover, our pose prior discriminates implausible poses more effectively than off-the-shelf alternatives. (6) Our motion prior allows following the conditions exactly as compared to off-the-shelf alternatives. (7) Deformable hand simulation allows maintaining more realistic contact areas and finger forces, increasing the simulation replay success.}
\label{fig:ablations_figure}
\end{figure*}

We consider only the interactions requiring prehensile grasps and no lift-off parts.
Out of 10 part types across 15 categories (once furniture is merged into one) and 18 corresponding interactions (e.g., opening/closing, switching on/off, turning), we sample up to 3 tasks per combination of object category and part type, each on a different asset, for 92 tasks in total.
See \cref{fig:ablations_figure} for comparisons for each of the ablations.

\mypara{Articulation-awareness.} We ablate removing articulation-awareness from our pipeline: the affordance field physics score $\Phi$ (\cref{eq:chord_quality}) is set to 1 and $E_\text{task}$ removed during grasp optimization, as well as whenever the knowledge of the end state is expected. We measure the quality of the grasps in terms of their force transfer optimality (\ie, whether the manipulation is achieved by pushing the part or relying on friction and simulation replay success).
For optimality, we measure the share of grasps where the angle $\alpha$ between the finger's push direction and the part's motion at the contact is within the friction cone and therefore cannot slip under load: $\alpha \le \arctan \mu$, where $\mu$ is the friction coefficient.  
We find that articulation-aware formulation results in 28\% driving the motion, compared to 17\% without it.
A subset of the grasps in the pool have no other solution than relying on friction (\eg, knobs), affecting the absolute numbers. 
On representative cases, we find that the solutions that drive the part are lost.

\mypara{Part chords.} We ablate placing the hands on part chords or randomly initializing around the part. Our pipeline scores the chord and picks top 5 ranking families -- diversity is prioritized, hence the selection is not necessarily optimal in terms of the quality as scored. 
Ablated version draws 5 chords at random on the part. 
We measure grasp validity -- grasps are invalidated if they collide with neighboring parts or have fingers not in contact with geometry after optimization. 
Using part chords, 91\% of the grasps are valid, compared to 77\% with random initialization.

\mypara{Extended taxonomy. } We ablate the presence of the grasps from our extended taxonomy, compared to the grasps only from GRASP taxonomy. We measure the number of interactions receiving a valid grasp, validity measurement is same as in the prior ablation.
All interactions receive a valid grasp with our taxonomy as compared to 88\% with GRASP only. 

\mypara{Wrist comfort.} We ablate the effect of using our wrist comfort prior on searching for the wrist's orientation. 
We measure the excess rotation of the wrist: the amount of manipulation frames going more than $10^\circ$ over the $99.9$ percentile of wrist rotations observed in the MoCap data. 
Our wrist comfort prior lowers the percentage of such frames from 10.6\% to 0.9\%, and the share of grasps that reach such a pose at some point of the manipulation from 19.8\% to 4.4\%.

\mypara{Pose prior.} Our pipeline uses the pose prior both as a regularizing energy during the key pose optimization and as a plausibility check on the solutions.
We compare how well our prior can discriminate unregularized solutions against the captured human poses compared to DPoser-X~\cite{lu2025dposer}.
We train a version of DPoser-X on the same training data as our prior and use 177 grasp poses from held-out ParaHome subjects.
For each grasp, we run a key pose optimization given the person's hand pose without the $E_{prior}$ (\cref{sec:methodology:key_poses}) and produce 6 key poses, out of which we score only 4 that involve grasping (\ie, excluding the initial standing still and standing still after letting go).
Our prior discriminates the unregularized solutions from real captures effectively, achieving AUROC of $0.79$ compared to DPoser-X scoring $0.58$.
In the pipeline, we use the worst score out of keyframes to filter out the unnatural solutions, in this setting our prior scores $0.86$ compared to $0.56$ of DPoser-X (\ie, close to chance).
This implies that our scores have higher interpretability and, therefore, are more suitable for calibration. 
 
\mypara{Motion prior.} We compare against using Kimodo~\cite{rempe2026kimodo} instead of our motion prior.
We set it up with the same conditioning.
During manipulation, Kimodo deviates from the wrist condition by $23.2\text{mm}$ and $7.8^\circ$ compared to $0.2\text{mm}$ and $0.2^\circ$ for our prior.
Moreover, we find that the motion Kimodo outputs to be more uneven and feature more high-frequency motion.
In particular, it features $4.0\%$ of frames where joints' movement speed oscillates faster than $6\text{Hz}$, compared to $0.32\%$ for our prior and $0.25\%$ reference from the ParaHome captures.

\mypara{Hand simulation.} We compare simulating the deformable hand with the learned contact model, compared to purely kinematic hand with human-like forces assigned during evaluation.
We find that with the learned contact model simulation, the simulation replay success reaches 65\%, up from 36\% with the kinematic hand.
The gap is largest (57\% vs 11\%) on the small parts (e.g., knobs, dials), which require a precise and firm grip to be actuated. 
Other failures include not moving the part at all (39\%), stopping short (34\%) or overshooting (27\%).

\subsection{Robotic Grasping Deployment Details}
\label{supp:sec:experiments:robotics_grasping_details}

\mypara{Scene reconstruction. } We capture the tabletop scene with Polycam~\cite{polycam}, which provides posed photos, depth maps and a mesh of the scene. 
Given the capture, we run Claude Opus 5.5 agent to reconstruct the high quality meshes.
The agent calibrates the cameras via COLMAP~\cite{schoenberger2016sfm} and sets the metric scale from a single measured length of the cabinet.

\mypara{End effector. } We adopt our pipeline to the robot's parallel gripper.
The gripper admits a single grasp (excluding non-prehensile configuration) with a single opposition defining its grasp chord.
Therefore grasp templates are not required and grasp optimization is done when resizing the grasp chord to a part chord.
We compute the affordance field with modified reach radii and the span range set to the dimensions of the gripper (\cref{tab:gripper_constants}).
For each sampled chord, we select 24 rotations about the chord, in both directions, and consider 3 depths of the pads.

\begin{table}[h]
\caption{Constants of the affordance field for the human hand and for the parallel gripper.}
\label{tab:gripper_constants}
\centering
\small
\begin{tabular}{@{}lrr@{}}
\toprule
Constant & Hand & Gripper \\
\midrule
Pad radius & $8\text{mm}$ & $10.5\text{mm}$ \\
Palm radius & $15\text{mm}$ & $20\text{mm}$ \\
Forearm radius & $30\text{mm}$ & $50\text{mm}$ \\
Finger length & $75\text{mm}$ & $73.5\text{mm}$ \\
Palm length & $100\text{mm}$ & $74\text{mm}$ \\
Largest span & $100\text{mm}$ & $93.9\text{mm}$ \\
\bottomrule
\end{tabular}
\end{table}

\mypara{Execution. } We follow the robot setup from GLIDE~\cite{song2026glide}. We register the reconstructed scene to the robot with a calibrated head-mounted depth camera.
Before the executions begins, the camera measures the angle of the door and the position of the bottle, and the free-space motion of the arms is planned for the measured scene.
The arms track the joint trajectories with a PD controller at $250\text{Hz}$, within $4\text{mm}$ of the commanded gripper position.

\section{Additional Experiments}
\label{supp:sec:additional_experiments}
\begin{figure*}[t]
\centering
\includegraphics[width=\textwidth]{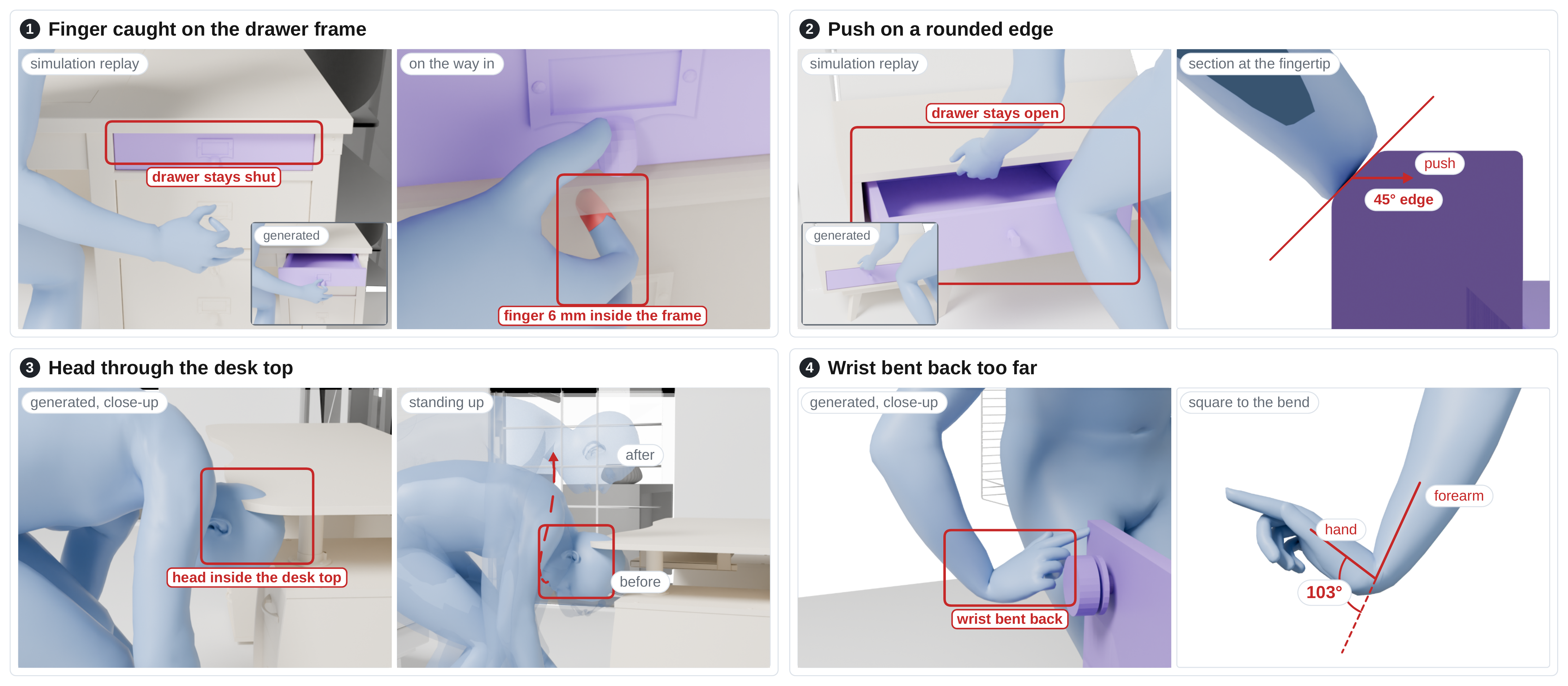}
\caption{\textbf{Failure cases of the pipeline. } (1) A finger passes through the drawer frame during the approach; in the simulation replay the finger collides with neighboring geometry and the drawer stays shut. (2) A push on a $45^\circ$ edge slides off in the simulation replay and the drawer stays open. (3) The head passes through the desk top as the person stands up. (4) The wrist is bent back by $103^\circ$, beyond the range of the human wrist. See \cref{supp:sec:failure_cases} for discussion.}
\label{fig:failure_cases_figure}
\end{figure*}

\subsection{VLA for robot manipulation}
We conduct experiments on robot manipulation using the vision-language action model (VLA) paradigm.
Given images and language instruction, VLAs outputs robot actions.
In particular GR00T N1.7~\cite{nvidia2026gr00tn17}, already includes egocentric human videos and wrist and finger motion in pretraining.
We continue pretraining on \dataset and then post-train on 50 teleoperation demonstrations per task in RoboCasa~\cite{nasiriany2026robocasa}.
We evaluate on the subset of RoboCasa tasks featuring articulated objects in kitchens with styles unseen in demonstrations.
We find that continuing pretraining on our synthetic data, compared to immediately post-training from the released checkpoint, increases the success rate from $56.4\%$ to $61.6\%$.

\subsection{Failure cases}
\label{supp:sec:failure_cases}

\Cref{supp:sec:failure_cases} presents some failure cases of the pipeline encountered during synthesis of \dataset.
Panel 1 shows a failure of collision-free approach planning when the part to be grasped (\eg, the pull tab on the drawer) is very close to the neighboring parts.
The grasp itself is collision-free, but a finger passes $6\text{mm}$ inside the drawer frame as the fingers close during the approach.
In the simulation replay, the finger is caught on the frame and the drawer stays shut.
Panel 2 is an example of a challenging contact geometry: a drawer edge slanted by $45^\circ$, where the non-prehensile push slides off the edge in the simulation replay.
The affordance field allows such a placement, as friction can hold a push on a slanted surface (\cref{eq:push_quality}), while our hand simulation barely adapts the hand orientation to maintain the contact.
Panel 3 shows the head passing through the desk top as the person stands up.
The key poses can place the head right below the desk top so that it is collision-free, but the filled-in motion is not guaranteed to remain collision-free.
Moreover, the head direction post-processing (\cref{supp:sec:method:motion_prior_details}) is applied after the collision checks.
Panel 4 shows a wrist bent back by $103^\circ$, beyond the range of the human wrist.
The wrist comfort model scores the wrist relative to the pelvis and is only a proxy for the arm pose, so a selected grasp can still require an implausible wrist once the arm is solved.

\section{Annotation Interfaces}
\label{supp:sec:annotation_interfaces}
This section describes the interfaces used for annotating grasp templates (\cref{supp:sec:grasp_templates_annotation}) and egocentric video keyframes (\cref{supp:sec:video_annotation}).

\subsection{Grasp templates annotation}
\label{supp:sec:grasp_templates_annotation}
\begin{figure*}[t]
\centering
\includegraphics[width=\textwidth]{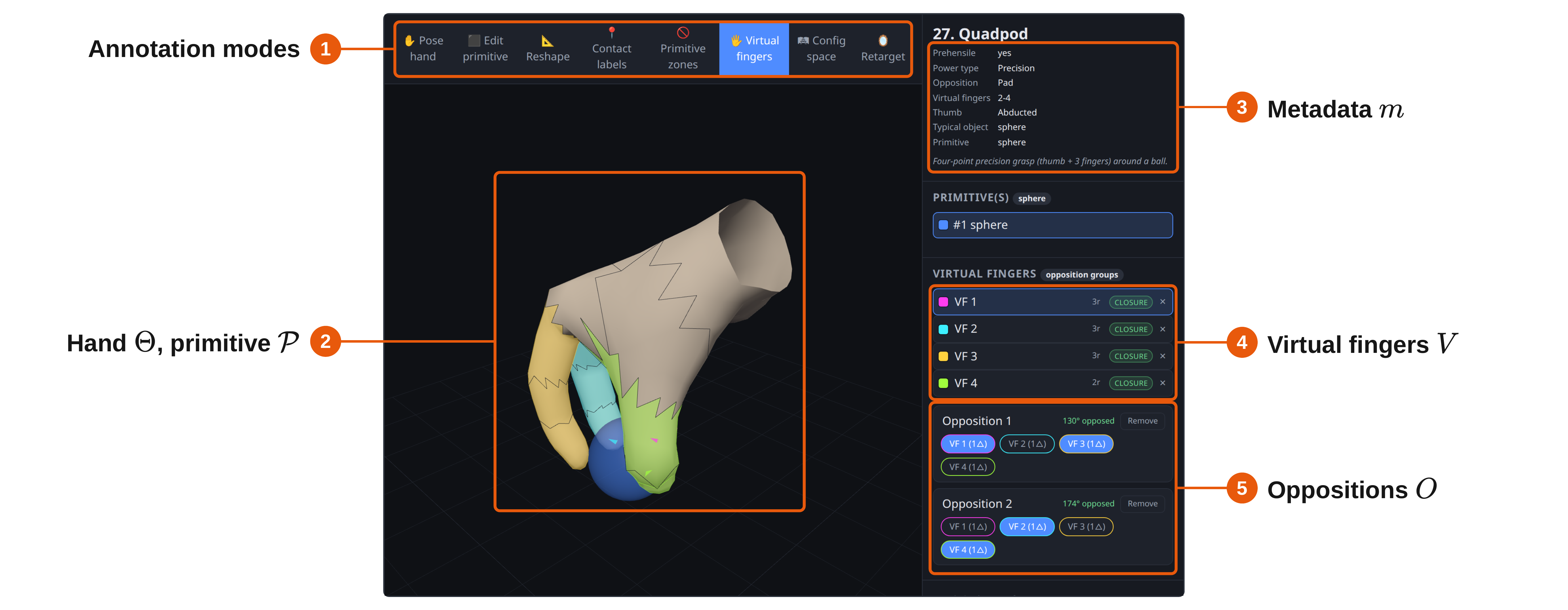}
\caption{\textbf{Grasp template annotation UI.} We use a dedicated UI to annotate grasp templates with primitives that are being grasped, metadata describing the grasp, and the virtual fingers and oppositions that characterize the structure of the grasp.}
\label{fig:grasp_studio_figure}
\end{figure*}

Grasp templates annotation interface (\cref{fig:grasp_studio_figure}) is used for creating grasp templates for our taxonomy.
We create the grasp templates for both the grasps seeded from the GRASP taxonomy~\cite{feix2015grasp} and the new ones we add.
This interface allows for: (1) correcting the shape of the hand and (2) placement of the hand relative to the primitive, (3) annotating virtual fingers over predefined hand segmentation as well as (4) grouping the virtual fingers into oppositions, (5) annotating contact regions, and (6) defining the configuration space of the grasp.
During configuration space specification (\ie, the size of the primitive) the hand is interactively adjusted to the new primitive, preserving the contacts, so the user can preview the resulting hand configuration. 

\subsection{Egocentric keyframes annotation}
\label{supp:sec:video_annotation}
\begin{figure*}[t]
\centering
\includegraphics[width=\textwidth]{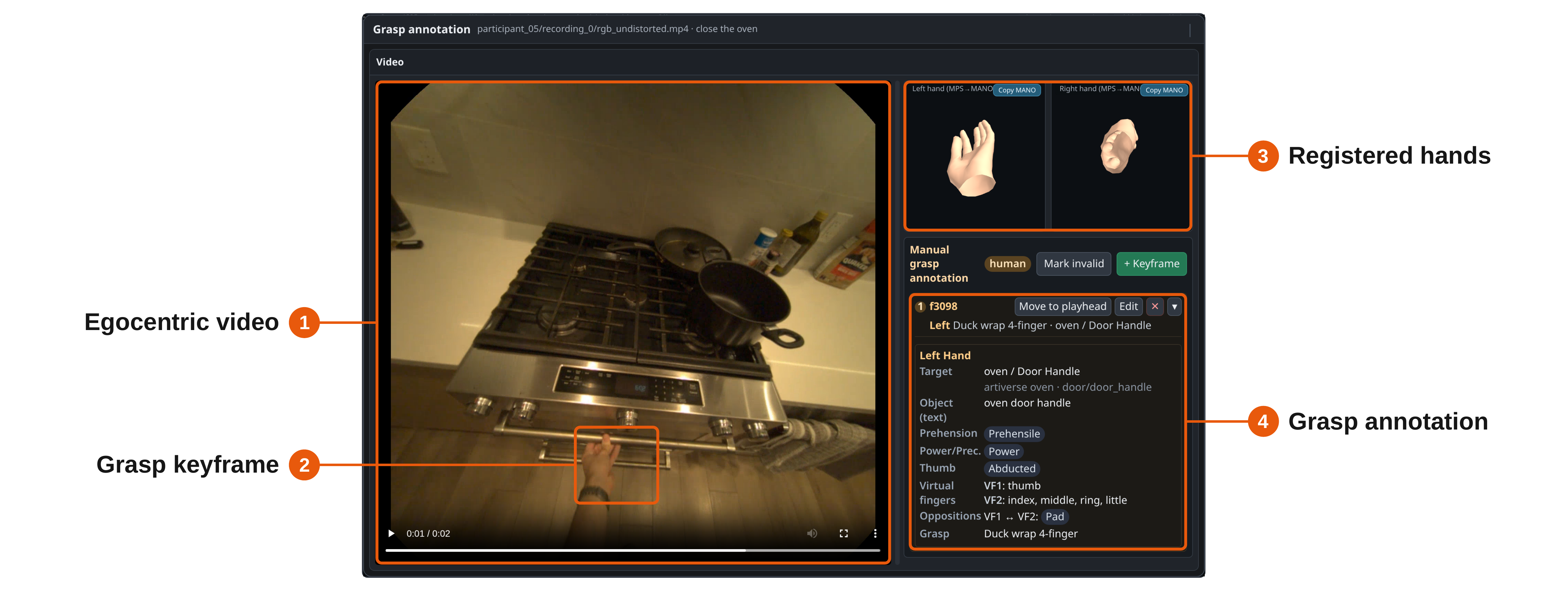}
\caption{\textbf{Egocentric keyframes annotation UI.} Our annotation of egocentric keyframes is done with the shown UI. The user sees the egocentric video and annotates registered hands for the particular observed grasp in the keyframe.}
\label{fig:video_annotation_figure}
\end{figure*}

Our egocentric keyframes annotation interface is used for sourcing new grasp types for taxonomy as well as admissible grasps for interaction schemas.
This interface allows searching for the segments of EgoFun3D~\cite{peng2026egofun3d} and EgoExo4D~\cite{grauman2024egoexo4d} using the text queries against the available text descriptions.
Once the segment of interest is found, the interface allows annotating the keyframe (\cref{fig:video_annotation_figure}).
The user selects a keyframe and annotates the grasp information, such as which grasp type is being performed, what is the object category and the part type (including the subtype, see \cref{supp:sec:interaction_schema_details}), and the interaction schema associated with the demonstration.
In case the grasp is not yet in the taxonomy, user can copy the registered MANO parameters of the keyframe and paste them into the grasp template annotation interface (\cref{supp:sec:grasp_templates_annotation}) for faster modeling of the template.

\onecolumn
\makeatletter\global\@colroom\textheight\global\vsize\textheight\makeatother
\raggedbottom
\section{LLM/VLM prompts}
\label{supp:sec:prompts}

\tcbset{prompt/.style={listing only, breakable, enhanced,
  colback=gray!4, colframe=gray!55!black, colbacktitle=gray!15, coltitle=black, fonttitle=\small\bfseries,
  boxrule=0.5pt, arc=1.5pt, left=4pt, right=4pt, top=4pt, bottom=4pt, toptitle=3pt, bottomtitle=3pt,
  listing options={basicstyle=\ttfamily\footnotesize, columns=fullflexible, keepspaces=true, showstringspaces=false, upquote=true,
    breaklines=true, breakindent=1.5em, postbreak=\mbox{\textcolor{gray}{$\hookrightarrow$}\space},
    literate={←}{{$\leftarrow$}}1 {…}{{\ldots}}1 {×}{{$\times$}}1 {−}{{$-$}}1 {"}{{\char34}}1}}}

For the GPT-6 Astra baseline (\cref{supp:sec:experiments:pipeline_details}), we run the model in the Codex harness, with one session per ParaHome clip and with low or high reasoning effort.
Each session runs in its own workspace, which contains the task brief \texttt{TASK.md}, the clip's input files (\texttt{input/}), helper scripts (\texttt{tools/}), the object meshes and the SMPL-X body model (\texttt{assets/}), and an empty \texttt{output/} folder.
The model is given the instruction ``Read TASK.md in this directory and do the task.''
\texttt{TASK.md} is reproduced below.

\ifdefined\nolinenumbers\nolinenumbers\fi
\tcbinputlisting{prompt, title={GPT-6 Astra baseline: task brief (\texttt{TASK.md})}, listing file=sec/supplement/prompts/gpt6_astra_parahome_task.md}

\clearpage
\clearpage

\end{document}